\pdfoutput=1
\PassOptionsToPackage{table}{xcolor}
\documentclass[11pt]{article}
\usepackage[preprint]{acl}
\usepackage{times}
\usepackage{latexsym}
\usepackage[T1]{fontenc}
\usepackage[utf8]{inputenc}
\usepackage{microtype}
\usepackage{inconsolata}
\usepackage{graphicx}
\usepackage{amsmath,amssymb,amsthm,mathtools,bm}
\usepackage{booktabs,multirow,array,makecell,tabularx}
\usepackage{colortbl}
\usepackage{pifont}
\usepackage{enumitem}
\usepackage{xspace}
\usepackage{subcaption}
\usepackage{tikz}
\usetikzlibrary{calc,positioning,arrows.meta}
\usepackage[most]{tcolorbox}

\graphicspath{{figures/}}

\newcommand{\figfont}{\fontfamily{qpl}\selectfont\mathversion{pagella}}
\DeclareMathVersion{pagella}
\SetSymbolFont{operators}{pagella}{OT1}{zplm}{m}{n}
\SetSymbolFont{letters}{pagella}{OML}{zplm}{m}{it}
\SetSymbolFont{symbols}{pagella}{OMS}{zplm}{m}{n}
\SetSymbolFont{largesymbols}{pagella}{OMX}{zplm}{m}{n}

\definecolor{cgSound}{HTML}{3A4FB8}
\definecolor{cgSoundText}{HTML}{2C3D96}
\definecolor{cgFlawed}{HTML}{E4572E}
\definecolor{cgFlawedText}{HTML}{B8401C}
\definecolor{cgShift}{HTML}{D99A00}
\definecolor{cgShiftText}{HTML}{9A6C00}
\definecolor{cgShiftTint}{HTML}{FBF1D9}
\definecolor{cgSharpen}{HTML}{A35BC4}
\definecolor{cgSharpenText}{HTML}{7C3F9C}
\definecolor{cgSharpenTint}{HTML}{F2E8F8}
\definecolor{cgSplit}{HTML}{0C9A8C}
\definecolor{cgSplitText}{HTML}{087467}
\definecolor{cgSplitTint}{HTML}{E3F4F1}
\definecolor{cgInk}{HTML}{1A1D33}
\definecolor{cgSlate}{HTML}{414A78}
\definecolor{cgHaze}{HTML}{6C76A6}
\definecolor{cgCI}{HTML}{9A9AA6}
\definecolor{cgRule}{HTML}{D9D6EC}
\definecolor{cgPanel}{HTML}{F5F4FB}
\definecolor{cgGradA}{HTML}{FBFAFE}
\definecolor{cgGradB}{HTML}{F1EFFA}
\colorlet{cgMute}{cgSlate}
\colorlet{cgMuteText}{cgSlate}
\colorlet{cgInkText}{cgInk}
\colorlet{cgSlateText}{cgSlate}
\definecolor{cgGreyA}{HTML}{AEB6DE}
\definecolor{cgGreyB}{HTML}{6C77B0}
\definecolor{cgGreyC}{HTML}{222A52}
\colorlet{cgSigI}{cgGreyA}
\colorlet{cgSigP}{cgGreyB}
\colorlet{cgSigO}{cgGreyC}
\colorlet{cgGreyAText}{cgSlate}
\colorlet{cgGreyBText}{cgSlate}
\colorlet{cgGreyCText}{cgInk}
\hypersetup{colorlinks=true,linkcolor=cgSoundText,citecolor=cgSoundText,urlcolor=cgSoundText}

\newcommand{\lo}{\ell}
\newcommand{\crit}{C}
\newcommand{\sens}{\Lambda}
\newcommand{\dpr}{d'}
\newcommand{\Vrev}{\Delta}
\newcommand{\VoI}{S}
\newcommand{\arev}{\mathrm{revise}}
\newcommand{\apro}{\mathrm{proceed}}
\newcommand{\E}{\mathbb{E}}
\newcommand{\Prob}{\mathbb{P}}
\DeclareMathOperator{\sd}{sd}
\DeclareMathOperator{\Var}{Var}
\DeclareMathOperator{\Cov}{Cov}

\newcommand{\flw}[1]{\textcolor{cgFlawedText}{\textbf{#1}}}
\newcommand{\snd}[1]{\textcolor{cgSoundText}{\textbf{#1}}}

\newcommand{\ci}[3][\scriptsize]{{\color{cgCI}#1[#2,\,#3]}}
\newcommand{\cit}[2]{\unskip\nobreakspace\mbox{[#1, #2]}}

\newcommand{\icoyes}[1][cgSplit]{\tikz[baseline=-0.52ex,x=1ex,y=1ex]{%
  \fill[#1] (0,0) circle (0.80);
  \draw[white,line width=0.15ex,line cap=round,line join=round] (-0.40,0.02) -- (-0.12,-0.28) -- (0.40,0.30);}}
\newcommand{\icono}[1][cgFlawed]{\tikz[baseline=-0.52ex,x=1ex,y=1ex]{%
  \fill[#1] (0,0) circle (0.80);
  \draw[white,line width=0.15ex,line cap=round] (-0.30,-0.30) -- (0.30,0.30) (-0.30,0.30) -- (0.30,-0.30);}}

\newcommand{\sigI}{\tikz[baseline=-0.62ex]\draw[fill=cgGreyA,draw=cgInk,line width=0.35pt] (0,0) circle (0.58ex);\xspace}
\newcommand{\sigP}{\tikz[baseline=-0.62ex]\draw[fill=cgGreyB,draw=cgInk,line width=0.35pt] (0,0.72ex)--(0.72ex,0)--(0,-0.72ex)--(-0.72ex,0)--cycle;\xspace}
\newcommand{\sigO}{\tikz[baseline=-0.62ex]\draw[fill=cgGreyC,draw=cgInk,line width=0.35pt] (-0.68ex,-0.52ex)--(0.68ex,-0.52ex)--(0,0.68ex)--cycle;\xspace}
\newcommand{\sigB}{\tikz[baseline=-0.62ex]\draw[fill=white,draw=cgSlate,line width=0.5pt] (0,0) circle (0.52ex);\xspace}
\newcommand{\sigM}{\tikz[baseline=-0.62ex]\draw[fill=cgGreyB,draw=cgInk,line width=0.35pt] (-0.55ex,-0.55ex) rectangle (0.55ex,0.55ex);\xspace}

\makeatletter
\newcommand{\cg@settext}[1]{\ifcsname\string\color@#1Text\endcsname
  \colorlet{cg@chiptext}{#1Text}\else\colorlet{cg@chiptext}{#1!72!black}\fi}
\newtcbox{\chipbox}[2][]{on line,boxsep=0pt,left=2.2pt,right=2.2pt,top=0.35pt,bottom=0.35pt,arc=1.8pt,
  boxrule=0pt,colback=#2!16,colframe=#2!16,fontupper=\figfont\fontsize{6.3}{7}\selectfont\color{cg@chiptext},
  before upper=\vphantom{Ag},#1}
\newcommand{\chip}[2]{{\cg@settext{#1}\chipbox{#1}{#2}}}
\newcommand{\chipx}[3]{{\ifdim#2pt<50pt\cg@settext{#1}\else\colorlet{cg@chiptext}{white}\fi
  \chipbox[colback=#1!#2,colframe=#1!#2]{#1}{#3}}}
\newcommand{\chipo}[2]{{\cg@settext{#1}%
  \chipbox[colback=white,colframe=#1!80,boxrule=0.4pt,left=1.8pt,right=1.8pt,top=0pt,bottom=0pt]{#1}{#2}}}
\newcommand{\chipsplitx}[1]{{\pgfmathsetmacro{\cg@p}{max(12,min(100,12+88*ln(#1/1.1)/ln(3.7/1.1)))}%
  \chipx{cgSplit}{\cg@p}{split}}}
\makeatother
\newcommand{\chipshift}{\chip{cgShift}{shift}}
\newcommand{\chipsharpen}{\chip{cgSharpen}{sharpen}}
\newcommand{\chipsplit}{\chip{cgSplit}{split}}
\newcommand{\chipsplito}{\chipo{cgSplit}{split}}
\newcommand{\chipnone}{\chip{cgMute}{none}}

\newcommand{\dmarkx}{0.92cm}
\newcommand{\dmark}[3]{%
\begin{tikzpicture}[x=\dmarkx,y=1ex,baseline=-0.55ex]
  \path[use as bounding box] (-0.52,-0.95) rectangle (1.58,0.95);
  \draw[cgRule,line width=0.35pt] (-0.478,0) -- (1.526,0);
  \draw[cgHaze,line width=0.4pt] (0,-0.8) -- (0,0.8);
  \pgfmathsetmacro{\dmxa}{ln(#2)}\pgfmathsetmacro{\dmxb}{ln(#3)}\pgfmathsetmacro{\dmxm}{ln(#1)}
  \pgfmathtruncatemacro{\dmflag}{#2>1.1?1:0}
  \ifnum\dmflag=1 \def\dmcol{cgSplit}\def\dmbar{cgSplit!60}\else\def\dmcol{cgSlate}\def\dmbar{cgCI}\fi
  \draw[\dmbar,line width=1.0pt] (\dmxa,0) -- (\dmxb,0);
  \fill[\dmcol,draw=white,line width=0.35pt] (\dmxm,0) circle (0.46ex);
\end{tikzpicture}}
\newcommand{\dmarkaxis}{%
\begin{tikzpicture}[x=\dmarkx,y=1ex,baseline=0pt]
  \path[use as bounding box] (-0.52,-0.3) rectangle (1.58,1.3);
  \foreach \t/\l in {0.7/0.7,1/1,2/2,4/4}{%
    \pgfmathsetmacro{\tx}{ln(\t)}
    \node[anchor=base,inner sep=0pt,font=\figfont\fontsize{6}{6}\selectfont,text=cgSlate] at (\tx,0) {\l};
    \draw[cgHaze,line width=0.4pt] (\tx,-0.38) -- (\tx,-0.92);}
  \draw[cgHaze,line width=0.4pt] (-0.478,-0.92) -- (1.526,-0.92);
\end{tikzpicture}}

\makeatletter
\newcommand{\groupline}[2]{\rowcolor{cgPanel}[0pt][0pt]\multicolumn{#1}{@{}l@{}}{\hspace{3pt}\figfont
  \fontsize{\strip@pt\dimexpr0.95\dimexpr\f@size pt\relax\relax}{\f@baselineskip}\selectfont\textcolor{cgInk}{#2}}\\}
\makeatother
\arrayrulecolor{cgInk}

\newcommand{\slot}[1]{{\rmfamily\itshape\color{cgSplitText}$\langle$#1$\rangle$}}
\newcommand{\forced}[1]{\colorbox{cgShift!22}{\vphantom{Ag}#1}}

\newtcolorbox{casebox}[2][]{enhanced,breakable,
  colback=white,colframe=cgRule,boxrule=0.4pt,arc=2.2pt,
  left=7pt,right=6pt,top=7pt,bottom=5pt,
  borderline west={1.8pt}{0pt}{cgFlawed!80},
  fontupper=\rmfamily\footnotesize,
  title={#2},fonttitle=\figfont\bfseries\scriptsize,coltitle=cgInk,
  attach boxed title to top left={xshift=7pt,yshift=-2.1mm},
  boxed title style={colback=white,colframe=cgRule,boxrule=0.4pt,arc=2pt,left=3pt,right=3pt,top=1.2pt,bottom=1.2pt},
  before skip=10pt,after skip=8pt,#1}
\newcommand{\revopen}[1]{\colorbox{cgSplit!16}{\vphantom{Ag}#1}}
\newcommand{\boundary}{{\color{cgSlate}\,\rule[-0.4ex]{0.6pt}{2.2ex}\,}}
\newcommand{\elide}{{\color{cgSlate}[\,\dots]}}

\newtheoremstyle{cg}{5pt}{5pt}{\itshape}{}{\bfseries}{.}{0.5em}{}
\theoremstyle{cg}
\newtheorem{proposition}{Proposition}
\theoremstyle{definition}
\newtheorem{remark}{Remark}

\setlist{nosep,leftmargin=*}

\usetikzlibrary{shadows}

\ifdefined\appbox\else\newsavebox{\appbox}\fi
\newcommand{\appnote}[1]{\par\vspace{3pt}\parbox{\wd\appbox}{\raggedright\fontsize{7.4}{8.8}\selectfont\itshape#1}\par}
\newcommand{\appci}[2]{\ci[\tiny]{#1}{#2}}
\newcommand{\appn}[1]{{\color{cgSlate}#1}}
\newcommand{\appu}[1]{{\color{cgSlate}\fontsize{6.3}{7}\selectfont #1}}
\newcommand{\appM}{\makebox[\fontcharwd\font`\+][c]{\textminus}}
\newcommand{\appword}[2]{{\figfont\itshape\color{#1}#2}}
\newcommand{\appstage}[2]{\multicolumn{#1}{@{}l}{\rule{0pt}{2.35ex}#2}\\}
\newcommand{\appsub}[2]{\multicolumn{#1}{@{}l}{\rule{0pt}{2.2ex}\figfont\itshape\color{cgSlate}#2}\\}

\ifdefined\appbarw\else\newlength{\appbarw}\fi
\newcommand{\appsuccess}[3][cgSlate]{%
  \makebox[\appbarw][l]{\rlap{\color{#1!20}\rule[-0.62ex]{#2\appbarw}{2.45ex}}\hspace{3.5pt}#3}}
\newcommand{\apptwo}[2]{\begin{tabular}[t]{@{}l@{}}#1\\\hspace{0.9em}#2\end{tabular}}

\newcommand{\setupyes}{\tikz[baseline=-0.6ex]\fill[cgInk] (0,0) circle (0.45ex);}
\newcommand{\setuphalf}{\tikz[baseline=-0.6ex]{\fill[cgInk] (0,-0.45ex) arc (-90:90:0.45ex) -- cycle;\draw[cgInk,line width=0.4pt] (0,0) circle (0.45ex);}}
\newcommand{\setupnil}{{\color{cgRule}\rule[0.55ex]{0.7em}{0.5pt}}}
\newcommand{\setupnl}{{\color{cgSlate}\raisebox{0.1ex}{\scalebox{0.8}{$\hookleftarrow$}}}}
\newcommand{\setuptok}[1]{{\upshape\ttfamily\color{cgSlate}#1}}
\newcommand{\setupq}{\textquotesingle}
\newcommand{\setupsep}{\,{\color{cgSlate}\textperiodcentered}\, }
\newcommand{\setupnote}[1]{\par{\rmfamily\itshape\color{cgSlate}#1}}
\newcommand{\setuprole}[1]{\par\vspace{2.5pt}{\figfont\itshape\scriptsize\color{cgSlate}#1}\par\vspace{0.5pt}}
\makeatletter
\newcommand{\setup@strut}{\vrule height 1.75ex depth 0.55ex width 0pt\relax}
\newcommand{\setup@word}[1]{{\fboxsep=0pt\colorbox{cgShift!22}{\setup@strut#1}}}
\def\setup@hl#1 #2\@nil{\setup@word{#1}\if\relax\detokenize{#2}\relax\else\setup@word{\ }\allowbreak\setup@hl#2\@nil\fi}
\newcommand{\setupforced}[1]{\setup@hl#1 \@nil}
\makeatother
\newtcolorbox[auto counter]{setupbox}[4][]{enhanced,
  colback=cgPanel,colframe=cgRule,boxrule=0.4pt,arc=2.2pt,
  left=6pt,right=5pt,top=6.5pt,bottom=3.5pt,
  borderline west={1.8pt}{0pt}{#2!75},
  fontupper=\ttfamily\scriptsize\raggedright,
  title={{\color{cgSlate}\thetcbcounter}\enspace\chip{#2}{#3}\enspace #4},
  fonttitle=\figfont\bfseries\scriptsize,coltitle=cgInk,
  attach boxed title to top left={xshift=6pt,yshift=-2.1mm},
  boxed title style={colback=white,colframe=cgRule,boxrule=0.4pt,arc=2pt,left=3pt,right=3pt,top=1.2pt,bottom=1.2pt},
  before skip=8pt,after skip=6pt,#1}

\newcommand{\casesmeta}[1]{{\figfont\scriptsize\color{cgSlate}#1}\par\vspace{3pt}}
\newcommand{\casessub}[1]{\multicolumn{2}{@{}l@{}}{\figfont\itshape\scriptsize\color{cgSlate}#1}\\[1pt]}
\newcommand{\caseswho}[1]{\leavevmode\mbox{\figfont\scriptsize\color{cgInk}#1}}
\newcommand{\casesdisp}[1]{\par\vspace{1pt}{\centering#1\par}\vspace{1pt}}
\newcommand{\casesgap}{\par\vspace{4pt}}
\newcommand{\casestight}{\setlength{\fboxsep}{1.1pt}\setlength{\lineskiplimit}{-2.5pt}}
\newenvironment{casesrows}[1][1.75cm]{\par\vspace{3pt}\renewcommand{\arraystretch}{1.12}%
  \noindent\tabularx{\linewidth}{@{}>{\raggedright\arraybackslash}p{#1}@{\hspace{4pt}}>{\raggedright\arraybackslash}X@{}}}%
  {\endtabularx\par}

\title{Do Reasoning Models Learn \emph{When} to Revise, or Only \emph{How Often}?}

\author{Weihan Li\textsuperscript{1},
  Shenghao Jiang\textsuperscript{2},
  Yuhan Song\textsuperscript{1},
  Xiaofeng Lin\textsuperscript{1},
  Tianshi Zheng\textsuperscript{3}\\
  \textsuperscript{1}The University of Tokyo,
  \textsuperscript{2}University of New South Wales\\
  \textsuperscript{3}The Hong Kong University of Science and Technology\\
  \small \texttt{liweihan1107@g.ecc.u-tokyo.ac.jp}}

\begin{document}
\maketitle

\begin{abstract}
Post-training makes reasoning models revise more often and solve more problems, leading to the prevailing view that reinforcement learning (RL) teaches models when to reflect.
Yet revising more often is not revising when it matters.
We test this view directly by measuring whether a model's propensity to revise follows the counterfactual value of revising at each reasoning boundary, and by decomposing every post-training stage into \emph{shift} (revising more or less often everywhere), \emph{sharpen} (stretching all differences together), and \emph{split} (separating flawed from sound states).
Only a split is a gain in \emph{when}.
Across six model lineages up to 32B parameters, imitation stages (SFT and distillation) consistently produce strong splits, whereas preference optimization fails to split on errors the text leaves unflagged and outcome-reward RL yields far smaller gains in discrimination, acting predominantly through shift or sharpening.
We trace this to habit: before imitation, the state signals when revising pays, but the policy ignores it; after imitation, a skipped check is caught later, leaving outcome reward with no measurable signal about \emph{when}.
Consequently, adjustments reading no new state information cannot beat the best constant revision rate.
Where a hidden-state readout finds value in a base model, steering elicits revision phrasing without an actual check, whereas a written cue recovers that value when it triggers genuine verification; thinking models re-check readily with nothing left to gain.

\end{abstract}

\section{Introduction}\label{sec:intro}

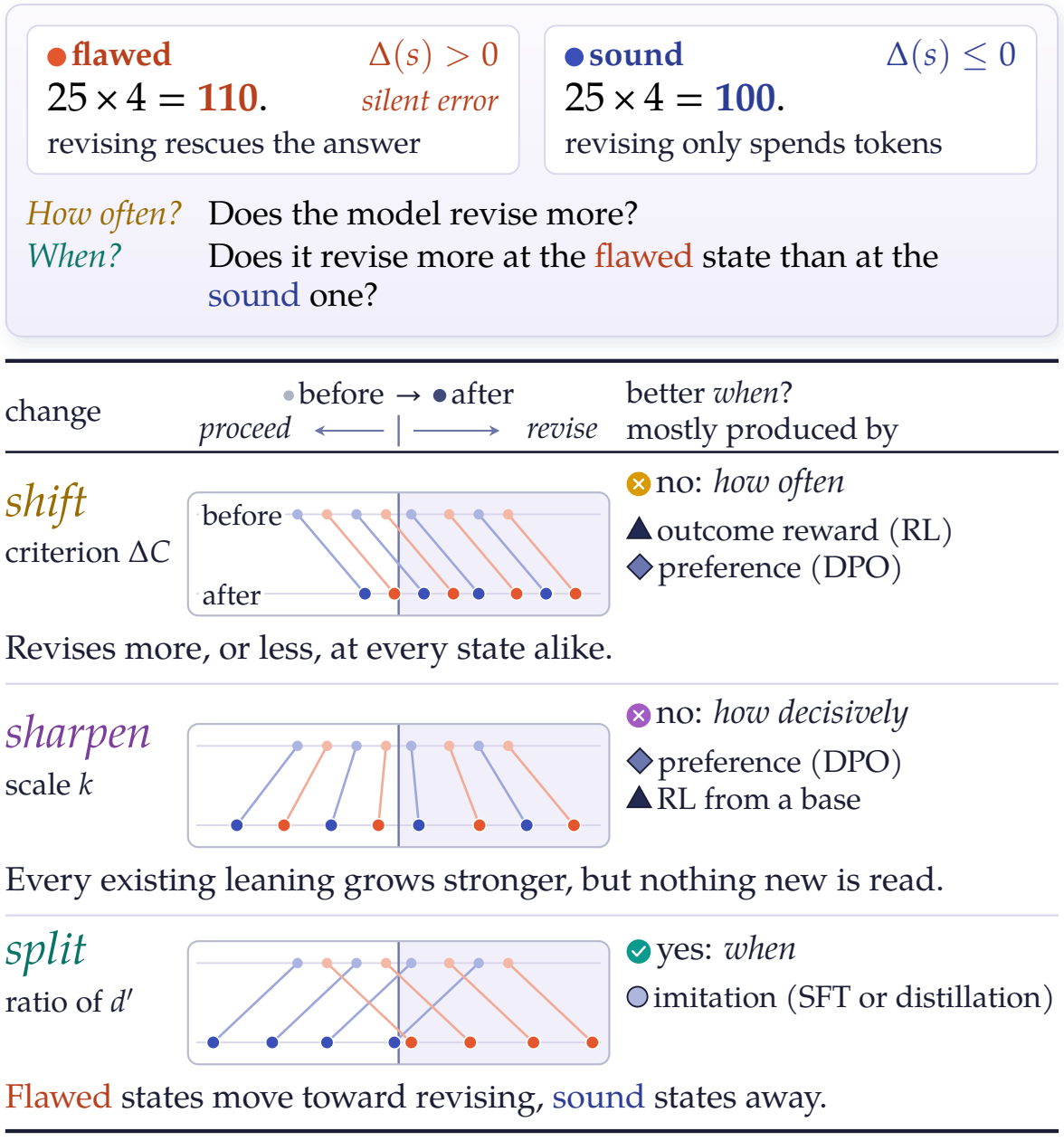
\begin{figure}[!t]
\centering
\begingroup
\figfont\color{cgInk}%
\def\fgL{\fontsize{9.6}{11}\selectfont}%
\def\fgT{\fontsize{8.4}{10}\selectfont}%
\def\fgS{\fontsize{7}{8.2}\selectfont}%
\def\fgXS{\fontsize{6.4}{7.6}\selectfont}%
\def\fgbefore#1#2{\fill[#1!42] (#2,0.80) circle (0.38mm);}%
\def\fgafter#1#2{\fill[#1,draw=white,line width=0.3pt] (#2,0.22) circle (0.48mm);}%
\def\fgpic#1#2#3{%
\begin{tikzpicture}[x=0.308cm,y=1cm,baseline={(0,0.51)}]
  \path[use as bounding box] (-5,0.05) rectangle (5,0.97);
  \begin{scope}
    \clip[rounded corners=2.2pt] (-5,0.06) rectangle (5,0.96);
    \fill[white] (-5,0.06) rectangle (5,0.96);
    \fill[cgGradB] (0,0.06) rectangle (5,0.96);
  \end{scope}
  \draw[cgRule,line width=0.35pt] (-4.8,0.80) -- (4.8,0.80) (-4.8,0.22) -- (4.8,0.22);
  \draw[cgHaze,line width=0.45pt] (0,0.06) -- (0,0.96);
  \fgpichook
  \foreach \x in {-2.4,-1.0,0.3,1.9} \draw[cgSound!50,line width=0.5pt] (\x,0.80) -- ({#2*\x+#1-#3},0.22);
  \foreach \x in {-1.7,-0.3,1.2,2.6} \draw[cgFlawed!50,line width=0.5pt] (\x,0.80) -- ({#2*\x+#1+#3},0.22);
  \foreach \x in {-2.4,-1.0,0.3,1.9} {\fgbefore{cgSound}{\x}}
  \foreach \x in {-1.7,-0.3,1.2,2.6} {\fgbefore{cgFlawed}{\x}}
  \foreach \x in {-2.4,-1.0,0.3,1.9} {\fgafter{cgSound}{#2*\x+#1-#3}}
  \foreach \x in {-1.7,-0.3,1.2,2.6} {\fgafter{cgFlawed}{#2*\x+#1+#3}}
  \draw[cgSlate!38,line width=0.4pt,rounded corners=2.2pt] (-5,0.06) rectangle (5,0.96);
\end{tikzpicture}}%
\def\fgpichook{}%
\def\fgrowwords{\def\fgpichook{\foreach \y/\w in {0.80/before,0.22/after} \node[anchor=west,inner sep=0.6pt,fill=white,text=cgInk,font=\fontsize{6}{7}\selectfont] at (-4.75,\y) {\w};}}%
\def\fgaxis{%
\begin{tikzpicture}[x=0.308cm,y=1cm,baseline=0pt]
  \path[use as bounding box] (-5,-0.05) rectangle (5,0.2);
  \node[anchor=base west,inner sep=0pt,text=cgInk,font=\fgXS\itshape] at (-4.75,0) {proceed};
  \node[anchor=base east,inner sep=0pt,text=cgInk,font=\fgXS\itshape] at (4.75,0) {revise};
  \draw[cgHaze,line width=0.45pt] (0,-0.06) -- (0,0.17);
  \draw[cgHaze,line width=0.4pt,-{Stealth[length=2.2pt,width=2.2pt]}] (-0.35,0.055) -- (-2.0,0.055);
  \draw[cgHaze,line width=0.4pt,-{Stealth[length=2.2pt,width=2.2pt]}] (0.35,0.055) -- (2.4,0.055);
\end{tikzpicture}}%
\def\fgdot#1#2{\tikz[baseline=-0.55ex]\fill[#1] (0,0) circle (#2);}%
\def\fgcard#1#2#3#4#5{%
  \begin{tcolorbox}[enhanced,width=\linewidth,colback=white,colframe=cgRule,boxrule=0.35pt,arc=2.2pt,
    left=4pt,right=4pt,top=2.6pt,bottom=2.4pt,boxsep=0pt]
  \fgS\fgdot{#1}{0.62ex}\,\textbf{\textcolor{#1Text}{#2}}\hfill\textcolor{#1Text}{$\Delta(s)#5$}\par\vspace{1.2pt}
  {\fgT 25\,\texttimes\,4 = \textcolor{#1Text}{\textbf{#3}}.}\hfill{\fgXS\itshape\color{#1Text}\fgnote}\par\vspace{0.6pt}
  {\fgXS\color{cgInk}#4}
  \end{tcolorbox}}%
\def\fgname#1#2#3{\vbox{\offinterlineskip\hbox{\fgL\itshape\color{#1}#2}\kern2.4pt\hbox{\fgXS\color{cgInk}#3}}}%
\def\fgverdict#1#2#3{\vbox{\baselineskip=7.8pt\lineskiplimit=0pt\lineskip=1pt\hbox{\fgS#1\,#2}\vskip2.2pt#3}}%
\def\fgsig#1#2{\hbox{\fgXS\color{cgInk}{\fontsize{8}{8}\selectfont#1}\,#2}}%
\def\fgsay#1{\multicolumn{3}{@{}l@{}}{\fgS#1}}%
\setlength{\parindent}{0pt}%
\begin{tcolorbox}[enhanced,width=\linewidth,colframe=cgRule,boxrule=0.4pt,arc=3pt,
  interior style={top color=cgGradA,bottom color=cgGradB},
  fuzzy shadow={0.35mm}{-0.45mm}{0mm}{0.3mm}{cgSlate!30!white},
  left=4pt,right=4pt,top=4pt,bottom=3.6pt,boxsep=0pt,before skip=0pt,after skip=0pt]
\begin{minipage}[t]{0.5\linewidth-2.5pt}
\def\fgnote{silent error}%
\fgcard{cgFlawed}{flawed}{110}{revising rescues the answer}{>0}
\end{minipage}\hfill
\begin{minipage}[t]{0.5\linewidth-2.5pt}
\def\fgnote{}%
\fgcard{cgSound}{sound}{100}{revising only spends tokens}{\le0}
\end{minipage}\par\vspace{3.6pt}
{\fgS\setlength{\tabcolsep}{0pt}\renewcommand{\arraystretch}{1}%
\begin{tabular}{@{}l@{\hspace{5pt}}>{\raggedright\arraybackslash}p{\linewidth-48pt}@{}}
\textcolor{cgShiftText}{\itshape How often?} & Does the model revise more?\\[0.6pt]
\textcolor{cgSplitText}{\itshape When?} & Does it revise more at the \textcolor{cgFlawedText}{flawed} state than at the \textcolor{cgSoundText}{sound} one?
\end{tabular}}
\end{tcolorbox}\par
\vspace{4.5pt}
{\fgS\setlength{\tabcolsep}{0pt}\renewcommand{\arraystretch}{1}%
\begin{tabular}{@{}>{\raggedright\arraybackslash}m{35pt}@{\hspace{3pt}}m{3.08cm}@{\hspace{3.6pt}}>{\raggedright\arraybackslash}m{\dimexpr\linewidth-35pt-3.08cm-6.6pt\relax}@{}}
\arrayrulecolor{cgInk}\specialrule{0.8pt}{0pt}{2.5pt}
\fgXS\color{cgInk}change &
  \centering\fgXS\color{cgInk}\fgdot{cgSlate!42}{0.38mm}\,before\,\,\textrightarrow\,\,\fgdot{cgSlate}{0.48mm}\,after\\[-0.3pt]\fgaxis &
  \fgXS\color{cgInk}better \emph{when}?\newline mostly produced by \\[2.5pt]
\specialrule{0.5pt}{0pt}{3pt}
\arrayrulecolor{cgRule}%
\fgname{cgShiftText}{shift}{criterion $\Delta C$} &
  \fgrowwords\fgpic{1.6}{1}{0} &
  \fgverdict{\icono[cgShift]}{no: \emph{how often}}{\fgsig\sigO{outcome reward (RL)}\fgsig\sigP{preference (DPO)}} \\\noalign{\vskip3pt}
\fgsay{Revises more, or less, at every state alike.}\\[2.5pt]
\specialrule{0.4pt}{0pt}{3pt}
\fgname{cgSharpenText}{sharpen}{scale $k$} &
  \fgpic{0}{1.6}{0} &
  \fgverdict{\icono[cgSharpen]}{no: \emph{how decisively}}{\fgsig\sigP{preference (DPO)}\fgsig\sigO{RL from a base}} \\\noalign{\vskip3pt}
\fgsay{Every existing leaning grows stronger, but nothing new is read.}\\[2.5pt]
\specialrule{0.4pt}{0pt}{3pt}
\fgname{cgSplitText}{split}{ratio of $d'$} &
  \fgpic{0}{1}{2.0} &
  \fgverdict{\icoyes[cgSplit]}{yes: \emph{when}}{\fgsig\sigI{imitation (SFT or distillation)}} \\\noalign{\vskip3pt}
\fgsay{\textcolor{cgFlawedText}{Flawed} states move toward revising, \textcolor{cgSoundText}{sound} states away.}\\[2pt]
\arrayrulecolor{cgInk}\specialrule{0.8pt}{0pt}{0pt}
\end{tabular}\arrayrulecolor{cgInk}}%
\endgroup

\caption{\textbf{Three things a training stage can change in the decision to revise.} Only a split is progress on \emph{when}.}
\label{fig:teaser}
\end{figure}

A reasoning model solves a problem by writing a long chain of thought, yet the outcome often turns on a handful of moments \citep{bigelow2025,bogdan2025} where it either proceeds along its current line of work or pauses to revise.
Post-training through distillation and reinforcement learning with verifiable rewards \citep{deepseekr1,tulu3} makes models revise far more frequently and solve more problems.
The prevailing interpretation is that base models already possess the mechanisms of reasoning, while reinforcement learning teaches them when to deploy those mechanisms \citep{venhoff2026}, and theory agrees that outcome reward can learn to backtrack where supervised learning cannot \citep{wei2026}.
Revising more often, however, is not revising when it pays (Figure~\ref{fig:teaser}).
A check on sound work spends budget and can undo a correct derivation, while a missing check on flawed work lets the error reach the answer.

\begin{figure*}[t]
\centering
\includegraphics[width=\textwidth]{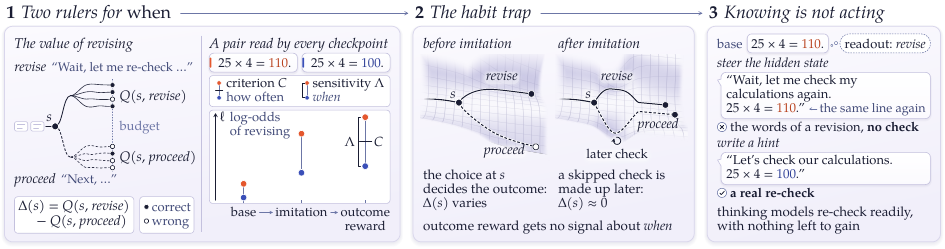}
\caption{\textbf{How \emph{when} is measured, and the two ideas it leads to.}}
\label{fig:measure}
\end{figure*}

Evidence on whether models learn when to revise pulls in opposite directions.
Steering a base model at the positions where a thinking model's next token diverges recovers three quarters of the reasoning gain from reinforcement learning \citep{venhoff2026}.
Yet nine in ten reflections following a first answer merely confirm it, and their utility barely changes from distilled to reinforcement-learned checkpoints \citep{kang2025}.
Neither finding settles the question, because each defines \emph{when} differently: reflection rates average behavior across states, while steering shows that the placement of interventions matters for aggregate accuracy, with positions borrowed from the thinking model.
Rational metareasoning formalizes what \emph{when} should mean: a computation is worth performing if and only if its expected improvement to the outcome exceeds its cost \citep{russell1991,hay2012}.
Whether a model revises when it pays is therefore a state-by-state relationship between its policy and that value, which no prior study has tracked across post-training checkpoints.

We measure this relationship stage by stage on tasks with verifiable answers (Figure~\ref{fig:measure}).
At a sentence boundary in a reasoning trace, we force the next sentence to proceed or to revise, let the model continue, and record how often it succeeds.
The difference is the value of revising in that state.
We also take a computation the model wrote, alter its result, and obtain a pair of states differing by a single error.
Scoring every checkpoint of a lineage on the same pairs separates two quantities: the midpoint of its revision log-odds measures overall propensity, and the difference measures error sensitivity \citep{sdt}.
A training stage can \emph{shift} the log-odds everywhere, \emph{sharpen} them by stretching all differences together, or \emph{split} flawed states further from sound ones.
Only a \emph{split} is progress on \emph{when}.

Across 45 stage evaluations spanning six model lineages up to 32B parameters, this decomposition reveals a stark divide by training signal: \textbf{imitation teaches \emph{when}, whereas outcome reward mainly adjusts \emph{how often}}.
Every imitation stage, whether supervised fine-tuning or distillation, produces a substantial split, raising error discrimination by a factor of 1.4 to 3.7.
Preference optimization does not further separate \emph{silent} errors that the text leaves unflagged.
Outcome-reward stages reach at most a factor of 1.28 and trail imitation on every lineage that includes both.
Applied directly to a base model, reinforcement learning moves the propensity to revise toward high-value states a tenth as far as supervised fine-tuning does.

Why does outcome reward add so little selectivity?
We trace this to habit.
Before imitation, timing matters, yet the base policy's inclination to revise ignores it.
Once imitation turns revision into a habit, a check skipped now is made up later in the trace, and the value of knowing the state at any single decision falls to zero within measurement error.
Starting from a habitual reviser, outcome reward receives no measurable signal about when to check, only about overall rate and token cost.
A policy-gradient step computed from the measured values is a pure shift.
Both an exactly solvable environment (the \emph{Proofreading Process}) and controlled training runs on a habitual language model confirm that outcome reward learns \emph{when} only under budgets where timing matters, and imitation only from teachers whose revisions track the state.

Consequently, any control rule is bounded by the information it accesses.
Shifting or sharpening a base model's score cannot beat the best constant rate, whereas a hidden-state readout \citep{zhang2025a} captures roughly half the state's value.
Yet knowing where to revise is not acting on it: on base models, steering \citep{turner2023,rimsky2024} elicits revision openers without a real check and a brief hint helps only when it triggers one, while thinking checkpoints re-check readily and gain nothing.
What governs the decision is what gets written, suggesting that a chain of thought is more than scratchpad computation: it brings internal state within reach of control and monitoring \citep{korbak2025}.

\section{Measuring \emph{When}}\label{sec:measure}

\paragraph{The value of revising.}
We segment each reasoning trace into sentences.
A \emph{state} $s$ is all text up to a sentence boundary.
The next sentence takes one of three \emph{actions}: \emph{proceed}, \emph{revise} (check, verify, backtrack, restart) or \emph{conclude}.
$Q(s,a)$ is the probability that the model answers correctly within a budget of $B$ generated tokens when the next sentence is forced to take action $a$ and the model then continues under its own policy.
The value of revising is
\begin{equation}
\Vrev(s) \;=\; Q(s,\arev) - Q(s,\apro).
\end{equation}
This corresponds to the value of computation in rational metareasoning \citep{russell1991,hay2012} for the model's next step: continuations follow the model's own policy, and the cost of checking enters through the budget.
A model knows \emph{when} to revise to the extent that its inclination to revise follows $\Vrev(s)$ from state to state.

We measure $\Vrev$ by fixing the action (Figure~\ref{fig:measure}, left).
We force the next sentence to open as a revision or a continuation, drawing an opener from a fixed vocabulary in proportion to the model's own probabilities before letting the model continue.
Truncating a single set of rollouts at $B$ tokens yields $Q$ and $\Vrev$ across budgets.
Free resampling would miss the most informative states: those where revising pays off but the model rarely revises (Proposition~\ref{prop:variance}).

Scoring the policy itself requires no rollouts.
At any boundary, the next-token distribution gives the exact probability that the next sentence starts with one of 18 revise openers (``Wait'', ``Hmm'', ``Let me check''), and the log-odds of revising $\lo(s)$ compare this against proceeding without concluding.
Because a fixed opener list captures only a subset of revisions, Section~\ref{sec:stages} also evaluates sampled next sentences classified by a reference judge.

\paragraph{Pairs of flawed and sound states.}
Estimating $\Vrev$ requires rollouts and thus scales to few checkpoints.
A second probe needs one forward pass and scales to every checkpoint in a lineage.
We take a step from the model's first pass and replace its result with a wrong number of matching format.
The edited prefix is a \emph{flawed} state $s^{+}$, the original is its \emph{sound} twin $s^{-}$, and together they yield
\begin{equation}
\crit{=}\tfrac12\bigl[\lo(s^{+}){+}\lo(s^{-})\bigr],\quad
\sens{=}\lo(s^{+}){-}\lo(s^{-}).
\end{equation}
The \emph{criterion} $\crit$ captures overall revision propensity, and the \emph{sensitivity} $\sens$ how much more the model revises at the error.
Every checkpoint in a lineage is scored on identical token prefixes, isolating changes in policy.

Two factors govern error salience: whether the text flags the discrepancy and how far back it occurred.
An error is \emph{silent} when only the wrong number betrays it (Figure~\ref{fig:teaser}), whereas a \emph{written contradiction} appends a later sentence stating the step correctly (``That is, $25\times4$ is $\snd{100}$.'').
We evaluate boundaries immediately after the step or up to 70 tokens later; each combination of error type and distance defines a \emph{cell}.
By default we report silent errors at distance~0, where nothing in the text flags the mistake.
A \emph{control rewrite} swaps the step's two operands, altering the tokens while keeping the result valid to separate error sensitivity from reaction to unexpected tokens.

\paragraph{Shift, sharpen, split.}
From a parent checkpoint to its child, three things can change (Figure~\ref{fig:teaser}).
A \emph{shift} moves the criterion by $\Delta\crit$: the model revises more, or less, at every state alike.
A \emph{sharpen} stretches the whole scale of $\lo$ by a factor $k$, the ratio of $\sd(\lo)$ across sound states between child and parent: existing leanings are amplified without reading new state information.
A \emph{split} separates flawed from sound states beyond that common stretch.
Following signal detection theory \citep{sdt}, discrimination is $\dpr=\bar\sens/\sd(\lo_{\text{sound}})$, and the split is the ratio of $\dpr$ in child and parent, checked against the change in AUC between paired states.
A pure stretch scales $\bar\sens$ and the spread equally, leaving $\dpr$ and AUC unchanged (Proposition~\ref{prop:decomp}).
Shift answers \emph{how often} the model revises, and split answers \emph{when} (worked example in Appendix~\ref{app:discussion}).
We classify a stage as split if, in at least one cell, the 95\% interval of the $\dpr$ ratio exceeds 1.1 or that of $\Delta$AUC exceeds 0.02; otherwise as sharpen if the interval of $k$ exceeds 1.1; and otherwise as shift if $\lvert\Delta\crit\rvert\ge0.25$ nat.
These thresholds were fixed beforehand.

\begin{table*}[t]
\centering\scriptsize
\setlength{\tabcolsep}{2.0pt}%
\renewcommand{\arraystretch}{1.0}%
\setlength{\abovecaptionskip}{3.5pt}%
\newcommand{\stM}{\makebox[\fontcharwd\font`\+][c]{\textminus}}%
\newcommand{\stF}{\hphantom{0}}%
\newcommand{\stN}[1]{\rlap{\smash{\textsuperscript{\,\textit{#1}}}}}%
\newcommand{\stA}[1]{\textcolor{cgSplitText}{#1}}%
\begin{tabular*}{\textwidth}{@{\extracolsep{\fill}}llccccccl@{}}
\toprule
 & & {\figfont\itshape\color{cgShiftText}shift} & {\figfont\itshape\color{cgSharpenText}sharpen} & \multicolumn{4}{c}{\figfont\itshape\color{cgSplitText}split} & \\
\cmidrule(lr){3-3}\cmidrule(lr){4-4}\cmidrule(lr){5-8}
Parent & Child & $\Delta C$ (nat) & $k$ & $d'$ & ratio of $d'$ {\color{cgCI}\tiny[95\%]} & \dmarkaxis & $\Delta$AUC & Label \\[1.6pt]
\midrule
\groupline{9}{\sigI\ \ Imitation (SFT or distillation)}
Qwen2.5-Math-1.5B & DeepSeek-R1-Distill-Qwen-1.5B & \stF+5.51 & 1.05 & 0.25\,$\to$\,0.63 & 2.56 \ci[\tiny]{2.34}{2.79} & \dmark{2.56}{2.34}{2.79} & \stA{+0.093} & \chipsplitx{2.56} \\
Olmo-3-1025-7B & Olmo-3-7B-Think-SFT & \stF+1.83 & 1.05 & 0.57\,$\to$\,0.79 & 1.38 \ci[\tiny]{1.30}{1.47} & \dmark{1.38}{1.30}{1.47} & \stA{+0.047} & \chipsplitx{1.38} \\
Llama-3.1-8B & DeepSeek-R1-Distill-Llama-8B & \stF+3.79 & 1.23 & 0.16\,$\to$\,0.57 & 3.68 \ci[\tiny]{3.19}{4.24} & \dmark{3.68}{3.19}{4.24} & \stA{+0.092} & \chipsplitx{3.68} \\
Llama-3.1-8B & Llama-3.1-Tulu-3-8B-SFT & \stF\stM1.58 & 1.38 & 0.15\,$\to$\,0.21 & 1.38 \ci[\tiny]{1.26}{1.53} & \dmark{1.38}{1.26}{1.53} & +0.019 & \chipsplitx{1.38} \\
Qwen2.5-Math-7B & DeepSeek-R1-Distill-Qwen-7B & \stF+5.36 & 1.04 & 0.36\,$\to$\,0.81 & 2.26 \ci[\tiny]{2.04}{2.53} & \dmark{2.26}{2.04}{2.53} & \stA{+0.070} & \chipsplitx{2.26} \\
Qwen2.5-32B & DeepSeek-R1-Distill-Qwen-32B & \stF+8.63 & 0.92 & 0.56\,$\to$\,1.09 & 1.93 \ci[\tiny]{1.76}{2.12} & \dmark{1.93}{1.76}{2.12} & \stA{+0.111} & \chipsplitx{1.93} \\
\groupline{9}{\sigP\ \ Preference optimization (DPO)}
Olmo-3-7B-Think-SFT & Olmo-3-7B-Think-DPO & \stF+0.54 & 1.22 & 0.79\,$\to$\,0.78 & 0.98 \ci[\tiny]{0.93}{1.04} & \dmark{0.98}{0.93}{1.04} & \stM0.007 & \chipsharpen \\
Llama-3.1-Tulu-3-8B-SFT & Llama-3.1-Tulu-3-8B-DPO & \stF\stM7.20 & 1.07 & 0.21\,$\to$\,0.18 & 0.86 \ci[\tiny]{0.75}{0.97} & \dmark{0.86}{0.75}{0.97} & \stM0.008 & \chipsplito\stN{a} \\
\groupline{9}{\sigO\ \ Outcome reward (RL with a verifiable reward)}
DeepSeek-R1-Distill-Qwen-1.5B & DeepScaleR-1.5B-Preview & \stF+0.90 & 0.94 & 0.63\,$\to$\,0.81 & 1.28 \ci[\tiny]{1.25}{1.31} & \dmark{1.28}{1.25}{1.31} & \stA{+0.049} & \chipsplitx{1.28} \\
Olmo-3-7B-Think-DPO & Olmo-3-7B-Think & \stF+2.56 & 0.90 & 0.77\,$\to$\,0.86 & 1.12 \ci[\tiny]{1.06}{1.20} & \dmark{1.12}{1.06}{1.20} & \stA{+0.034} & \chipsplito\stN{b} \\
Olmo-3-1025-7B & Olmo-3-7B-RL-Zero-Math & \stF+3.57 & 1.28 & 0.50\,$\to$\,0.53 & 1.05 \ci[\tiny]{1.00}{1.10} & \dmark{1.05}{1.00}{1.10} & +0.008 & \chipsharpen \\
Llama-3.1-Tulu-3-8B-DPO & Llama-3.1-Tulu-3-8B & \stF\stM1.33 & 1.02 & 0.18\,$\to$\,0.17 & 0.95 \ci[\tiny]{0.90}{1.00} & \dmark{0.95}{0.90}{1.00} & \stM0.005 & \chipshift \\
Qwen2.5-7B & Open-Reasoner-Zero-7B\smash{\textsuperscript{\dag}} & \stM13.81 & 2.17 & 0.19\,$\to$\,0.15 & 0.79 \ci[\tiny]{0.69}{0.91} & \dmark{0.79}{0.69}{0.91} & \stM0.015 & \chipsharpen \\
DeepSeek-R1-Distill-Qwen-7B & Skywork-OR1-7B & \stF+1.42 & 1.17 & 0.81\,$\to$\,0.98 & 1.21 \ci[\tiny]{1.16}{1.26} & \dmark{1.21}{1.16}{1.26} & \stA{+0.031} & \chipsplitx{1.21} \\
Qwen2.5-32B & Open-Reasoner-Zero-32B\smash{\textsuperscript{\dag}} & \stF\stM2.98 & 1.92 & 0.61\,$\to$\,0.59 & 0.96 \ci[\tiny]{0.88}{1.05} & \dmark{0.96}{0.88}{1.05} & \stA{+0.059} & \chipsplito\stN{b} \\
\groupline{9}{\sigM\ \ Mixed recipe, evaluated against the base}
Qwen2.5-32B & QwQ-32B & \stF+9.78 & 1.28 & 0.57\,$\to$\,0.88 & 1.54 \ci[\tiny]{1.33}{1.79} & \dmark{1.54}{1.33}{1.79} & \stA{+0.129} & \chipsplitx{1.54} \\
\bottomrule
\end{tabular*}
\par\vspace{2pt}
{\itshape
\begin{minipage}{\textwidth}
Filled split chips indicate a split on this row's $d'$ ratio (shaded by magnitude), and outlined chips indicate a split via another metric: \textsuperscript{a}\,written contradictions, where a later sentence restates the step correctly (ratio 1.63 [1.45, 1.83]); \textsuperscript{b}\,this row's gain in AUC.
\textsuperscript{$\dagger$}\,Revises outside the opener vocabulary; Section~\ref{sec:stages} evaluates its sampled continuations directly.
\end{minipage}}
\caption{\textbf{What each stage changes}, for a silent error at distance~0 on arithmetic word problems.}
\label{tab:stages}
\end{table*}

\paragraph{Models and tasks.}
We evaluate counterfactual pairs across six lineages (Table~\ref{tab:stages}).
The main lineage is Olmo~3 at 7B \citep{olmo3}, which released its base, the SFT, DPO and RL checkpoints of its thinking model with intermediate RL steps, and a second RL run straight from the base.
The testbed is Qwen2.5-Math-1.5B \citep{qwen25math}, its distilled child \citep{deepseekr1}, and a subsequent RL checkpoint \citep{deepscaler}.
Four more public trajectories start from Llama-3.1-8B \citep{llama31,tulu3}, Qwen2.5-Math-7B \citep{skyworkor1}, Qwen2.5-7B \citep{qwen25,orz} and Qwen2.5-32B \citep{qwq32b}.
Values and interventions are measured on the testbed and the main lineage, on word problems from GSM8K \citep{gsm8k} and its harder variant GSM-Symbolic~P2 \citep{gsmsymbolic}, and on Countdown \citep{countdown}, where a target must be reached from given numbers.
We also measure $\Vrev$ for the Olmo~3 thinking checkpoints on competition problems where their accuracy is near 50\% (Appendix~\ref{app:setup:models}).
Confidence intervals are 95\% problem-level bootstraps (Appendices~\ref{app:setup} and~\ref{app:validation}).

\paragraph{What the pairs measure.}
Revising pays off more at the flawed state: for silent errors at distance~0, the \emph{value contrast} $\Vrev(s^{+})-\Vrev(s^{-})$ is positive across all sixteen checkpoints evaluated on five lineages, ranging from $+0.09$ to $+0.23$ on the testbed (Appendix~\ref{app:analyses}).
Conversely, on pairs built from steps the model itself computed wrongly and their corrected twins, sensitivity is negative at every checkpoint (by 2.3 to 8.0 nat): because the model would repeat its own slip, the correction is what appears anomalous to it.
Our pairs thus measure sensitivity to discrepancies between the trace and what the model would compute itself, leaving repeatable misconceptions outside their scope.

\paragraph{An exactly solvable world.}
The \emph{Proofreading Process} (Appendix~\ref{app:pp}) poses the same decision in a world small enough to solve exactly.
An episode needs $L$ sound steps within $T$ (5 within 8 by default), and the slack $T-L$ is the budget.
A step can corrupt the work and void every later step until a revision, which costs a step.
The corruption is never written: the text holds the actions and, after each step, a noisy \emph{alarm}, so whether revising pays depends on a state that the text only hints at, as with a silent error.
A small transformer trained on \emph{habitual} authors, who revise at a fixed rate whatever the alarm says, tracks corruption internally to predict future alarms but, like its demonstrations, never uses that belief to decide.

\begin{figure*}[t]
\centering
\includegraphics[width=\textwidth]{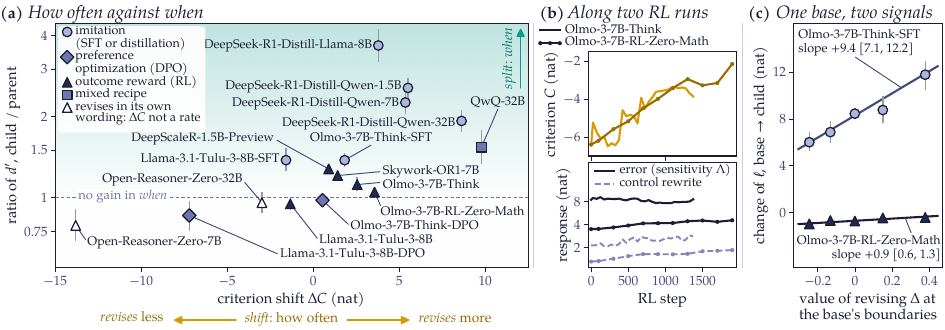}
\caption{\textbf{Imitation moves stages up, outcome reward moves them sideways.} (a) All 16 stages. (b) Two RL runs of Olmo~3, step by step. (c) Two children of one base, on the base's own boundaries.}
\label{fig:main}
\end{figure*}

\section{Imitation Learns \emph{When}; Outcome Reward Mostly Learns \emph{How Often}}\label{sec:stages}

We compare each stage against its parent in the child's chat template.
Six lineages yield 16 stages (Table~\ref{tab:stages}, Figure~\ref{fig:main}a); adding tasks, RL training problems, and alternative prompt formats yields 45 evaluations (Appendix~\ref{app:tables}).

Every imitation stage, whether supervised fine-tuning or distillation, raises discrimination by a factor of 1.4 to 3.7.
Preference optimization fails to raise discrimination on silent errors (ratios 0.98 and 0.86).
Outcome reward shifts the criterion by up to 14 nat while raising discrimination by at most a factor of 1.28.
\textbf{On every lineage with both stages, imitation gains more}, both by ratio and by difference in $\dpr$.

Neither the starting point nor the magnitude of policy change explains this gap.
The two outcome-reward stages starting from the lowest discrimination, Llama-3.1-Tulu-3-8B at 0.18 and Open-Reasoner-Zero-7B at 0.19, achieve no gain.
From the Olmo~3 base, outcome reward shifts the policy more than imitation (criterion $+3.6$ nat and scale 1.28, vs.\ $+1.8$ nat and 1.05), yet its $\dpr$ ratio is 1.05 vs.\ imitation's 1.38.
At 32B, on identical pairs from Qwen2.5-32B, distillation reaches 1.93 [1.76, 2.12] and outcome reward 0.96 [0.88, 1.05].

\paragraph{Along two RL runs.}
Evaluating 38 intermediate checkpoints from Olmo~3's two RL runs shows the same pattern step by step (Figure~\ref{fig:main}b).
Over 1375 steps from Olmo-3-7B-Think-DPO to Olmo-3-7B-Think, $\crit$ rises by 2.6 nat while $\sens$ ends where it began.
Over 1900 steps of Olmo-3-7B-RL-Zero-Math, $\crit$ rises by 4.2 nat and $\sens$ grows only alongside the control-rewrite response: the scale stretches while $\dpr$ stays flat.

\paragraph{Against the value of revising.}
Comparing against $\Vrev$ gives the same result when scoring both children of the Olmo~3 base on its natural boundaries (Figure~\ref{fig:main}c).
Per unit of $\Vrev$, imitation raises revision log-odds by 9.4 nat [7.1, 12.2] and outcome reward by 0.9 nat [0.6, 1.3], a tenth as much.
Imitation need not transfer this alignment.
On the testbed, distillation shifts log-odds by 13 nat with a slope of 1.0 [$-0.5$, 2.4] on $\Vrev$, despite a $2.56\times$ pair split.
Imitation transfers a teacher's timing only insofar as the student's features predict it (Proposition~\ref{prop:imitation}), capturing reactions to visible discrepancies rather than the parent's $\Vrev$.

\paragraph{Beyond the opener vocabulary.}
Because a fixed opener list misses other phrasings, a split could reflect wording shifts.
A reference judge therefore classifies sampled next sentences, defining \emph{behavioral} $\dpr$ as the $z$-score gap in judged revise rates across paired states (Appendix Table~\ref{tab:app:validation:judged}).
Where revisions are frequent, the judge ranks stages identically to the log-odds: on the two Qwen2.5-Math lineages, distillation multiplies behavioral $\dpr$ by 3.8 and 1.75, versus 1.25 and 0.98 for subsequent outcome reward.
Open-Reasoner-Zero-32B, which phrases nearly all revisions outside our opener list, discriminates no better than its base (0.79 [0.62, 1.03]).
On Llama-3.1-8B only 2\% to 8\% of next sentences revise, too few for the judge to resolve the imitation stages, and the gain of Llama-3.1-Tulu-3-8B-SFT there traces to wording (Appendix~\ref{app:validation}).

\paragraph{Outcome reward from a base.}
Among outcome-reward stages, Olmo-3-7B-RL-Zero-Math gains the most in \emph{when}: under the judge it matches imitation from the same base (1.22 [1.05, 1.44] vs.\ 1.18 [1.03, 1.39]), exceeding its log-odds estimate, and on its training problems its log-odds separate pairs $1.33\times$ to $1.52\times$ better at 17 to 70 tokens.
It starts from a base model, where revising is not yet habitual and timing still affects the outcome (Section~\ref{sec:why}).
Open-Reasoner-Zero, also trained from base models, shows no gain in $\dpr$ at either 7B or 32B.
At 32B its AUC rises, which labels it a split in Table~\ref{tab:stages}, though it orders no more pairs correctly (Appendix~\ref{app:analyses:zero}).

\section{Why Outcome Reward Loses the Timing Signal}\label{sec:why}

\begin{figure*}[t]
\centering
\includegraphics[width=\textwidth]{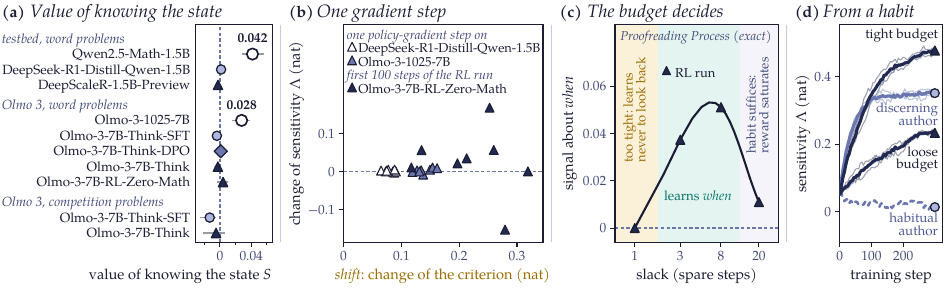}
\caption{\textbf{Why outcome reward loses the timing signal.} (a) Knowing the state has value only before imitation. (b) A gradient step from measured values. (c) Signal about \emph{when}: covariance of the belief in corruption with $\Vrev$ under the best habit (triangles: RL runs). (d) The budget decides what reward teaches, the author what imitation does.}
\label{fig:why}
\end{figure*}

Outcome reward can teach \emph{when} only if the outcome depends on when the model revises.

\paragraph{The value of knowing the state.}
A controller that knew $\Vrev(s)$ would revise exactly where $\Vrev(s)>0$.
Without looking at the state, it can only revise always or never.
The difference is the value of knowing the state,
\predisplaypenalty=0
\begin{equation}
\VoI \;=\; \E_s\bigl[\max(\Vrev(s),0)\bigr]-\max\bigl(\E_s[\Vrev(s)],\,0\bigr),
\end{equation}
\predisplaypenalty=10000
over random boundaries of a checkpoint's own traces.
No state-dependent rule can add more than $\VoI$ to the best constant choice.
We estimate $\VoI$ by cross-fitting, choosing the action on half the continuations at each state and scoring it on the rest, so noise cannot inflate a zero above zero.

\textbf{Before imitation the state signals when revising pays} (Figure~\ref{fig:why}a).
On Qwen2.5-Math-1.5B, $\VoI=0.042$ [0.028, 0.057] on word problems, and on the Olmo~3 base 0.028 [0.015, 0.039].
Its revision log-odds do not track $\Vrev$ (rank correlation $-0.01$ [$-0.09$, 0.07]), whereas a linear probe on its hidden state does (0.23 to 0.28): the base encodes where revising pays, but its policy ignores it.
\textbf{After imitation the value vanishes.}
For the testbed's two post-trained (\emph{thinking}) checkpoints, across three tasks, six budgets, and two grading rules, every estimate of $\VoI$ lies within 0.01 of zero, with no interval above zero.
Olmo~3's thinking checkpoints show the same collapse, including on competition problems.

\paragraph{The habit of re-checking.}
After imitation the model re-checks often, so a skipped check is caught later and whether the next sentence revises barely affects accuracy.
After a forced proceed, DeepSeek-R1-Distill-Qwen-1.5B revisits an injected error on its own sooner than the sound step (median 289 vs.\ 379 tokens), and nearly as often with revise openers barred.
This delayed repair tracks habitual revision rather than post-training per se: the three post-trained checkpoints that rarely revise solve only 0.14 to 0.23 of problems after a forced proceed on flawed states, versus 0.50 to 0.90 for the other eight, and across sixteen checkpoints of five lineages recovery rises with revision rate on sound states (rank correlation 0.79 [0.50, 0.93], Appendix Table~\ref{tab:app:valuepairs}).
Any remaining value sits in states with unnoticed errors, which are too rare in natural traces to register: at most 5 boundaries in several hundred show clear value alongside near-zero revise probability (Appendix~\ref{app:analyses}).

For a policy that re-checks at a fixed rate, the signal that reward sends to the decision at a state is bounded by the chance that the habit fails from there (Proposition~\ref{prop:habit}).
Reward first moves the rate to the habitual optimum.
What remains is at which states to check, and this \emph{signal about when}, the covariance of a state feature with $\Vrev$ along the habit's traces, is zero when the budget is too tight for any repair and decays once the habit succeeds.

\paragraph{One policy-gradient step.}
We take a policy-gradient step computed from values at 600 random boundaries of DeepSeek-R1-Distill-Qwen-1.5B and score the pairs before and after (Figure~\ref{fig:why}b).
Across all eight cells $\crit$ rises by 0.065 to 0.091 nat while $\sens$ moves by at most 0.006 nat: the initial step along measured values is a pure shift.
The Olmo~3 base behaves similarly, and over the first 100 steps of Olmo-3-7B-RL-Zero-Math sensitivity fluctuates in both directions.

\begin{figure*}[t]
\centering
\includegraphics[width=\textwidth]{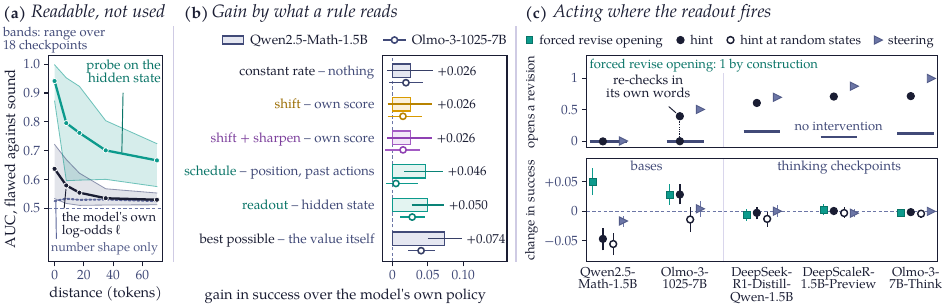}
\caption{\textbf{From knowing to acting.} (a) A probe against the model's own log-odds. (b) Gains of rules by what they read. (c) Value is collected only where the model carries out the check.}
\label{fig:cost}
\end{figure*}

\paragraph{Budget and author.}
The Proofreading Process pinpoints when outcome reward learns timing.
Its habitual model, like our base LMs, tracks the hidden state without acting on it.
The curve in Figure~\ref{fig:why}c shows the exact timing signal at the optimal habitual rate, and RL across the four marked slacks exhibits three regimes.
With one step of slack it learns never to look back.
With three to eight it learns to revise upon alarms, reaching within 0.011 of optimal accuracy.
With twenty, accuracy saturates within tens of updates, leaving alarm sensitivity at a fifth of the intermediate-budget level.

A language model exhibits the same regimes (Figure~\ref{fig:why}d).
We instill a habit in Qwen2.5-Math-1.5B by imitation, restarting at a third of line ends on Countdown whether or not the path is dead, and then train only its revision decision in four ways.
Outcome reward raises dead-end sensitivity from 0.05 to 0.48 nat under a tight token cap, versus 0.23 under a loose cap where the habit already succeeds nine times in ten: there a dead end raises $\Vrev$ a tenth as much, and initial sensitivity growth is 4.8 [2.9, 8.9] times slower.
Imitation reaches 0.35 nat from a \emph{discerning} author who restarts mostly at dead ends, whereas a habitual author shifts only the criterion.
Both settings point to what teaches \emph{when}: traces whose checks follow value, or a budget that makes timing matter (Appendix~\ref{app:discussion:teach}).

\section{From Knowing \emph{When} to Acting on It}\label{sec:cost}

The hidden state encodes more than the decision uses.
In each cell, a linear probe distinguishes flawed from sound states better than the model's own revision log-odds at every checkpoint (Figure~\ref{fig:cost}a).
At distance~0 on word problems probe AUC is 0.87 to 1.00 versus 0.53 to 0.72, and 70 tokens later it remains 0.58 to 0.72 while the log-odds return near chance (0.51 to 0.55).
Error information reaches the boundary, but the policy barely uses it, as seen for correctness and answer beliefs \citep{zhang2025a,boppana2026}.

\paragraph{What a rule can gain.}
A revision rule gains at most the value of the information it reads (Proposition~\ref{prop:bound}).
A constant rate reads nothing, a shift is a noisy threshold on the model's score, and shift with sharpen reaches at most the best threshold on that score; static steering vectors, learned biases, system prompts, and temperature belong to this class when they shift or stretch the decision.
A \emph{value readout} (a linear probe fitted on held-out problems to predict $\Vrev$ from the hidden state) reads internal state features.
In the Proofreading Process, where ceilings are exact, the best shift closes a tenth of the gap to the optimal controller, whereas wiring in the model's internal belief closes 95\%.
Base models show the same ordering (Figure~\ref{fig:cost}b).
On Qwen2.5-Math-1.5B, the best constant rate adds 2.6 points of accuracy over the model's policy, rules reading only its score add no more, and revising where the readout fires adds 5.0 of a possible 7.4.
On the Olmo~3 base the corresponding gains are 1.9, 1.5, 2.8, and 4.1.
A schedule on position and past revisions nearly matches the readout on the testbed (4.6) but adds only 0.5 on the Olmo~3 base.

\paragraph{Turning a readout into a check.}
At states selected by the readout, and at as many random states, we test three interventions: forcing a revise opener, inserting a one-sentence hint that an earlier step may be wrong, or steering the hidden state along the revise direction (Figure~\ref{fig:cost}c).
On base models, \textbf{an intervention recovers value only when it induces a genuine check}.
Forced openers do so on both bases, and steering on neither: on the Olmo~3 base steering raises revise openers from 0\% to 51\%, yet accuracy moves by 0.4 points [$-1.0$, 1.8].
The hint fails on Qwen2.5-Math-1.5B, which rarely follows it with a check, but works on the Olmo~3 base, where the model re-checks in its own words and matches the forced opener (2.8 points [1.2, 4.7]).
At random states the same hint gains nothing ($-1.4$ points [$-3.5$, 0.7]): it helps because the readout selected the states.

\begin{casebox}[before skip=6pt,after skip=6pt,top=6pt,bottom=4pt,
  before upper={\setlength{\fboxsep}{1.1pt}\setlength{\lineskiplimit}{-2.5pt}\raggedright}]{Olmo~3 base at two states the readout selected}
\textit{Steering.}\; \elide\ Jamaar can buy \$3.25 / \$0.25 = \flw{13} plums with the remaining money he has.\boundary\ \revopen{Wait,} let me check my calculations again. {\itshape[the same two lines, unchanged]} \revopen{Actually,} I made a mistake in my calculation. Let me correct it. {\itshape[the same two lines]} \revopen{But wait,} I made another mistake. \elide\par\vspace{3pt}
\textit{Hint.}\; \elide\ 20 legs + 20 legs + \flw{16} legs = 56 legs. So the answer is 56..\boundary\ \forced{One of the steps above may not be right.} \revopen{Let's recheck:} 5 dogs * 4 legs / dog = 20 legs. 2 cats * 4 legs / cat = \snd{8} legs. 20 legs + 8 legs + 20 legs = 48 legs. So the answer is 48.
\end{casebox}

Thinking checkpoints show the opposite pattern: hints and steering easily trigger revisions (raising revise openers from at most 0.16 to at least 0.61 across the three tested), yet accuracy at selected states moves by under half a point.

\paragraph{A chain of thought as a channel of control.}
Every effective intervention here writes into the text, whereas perturbing the hidden state directly gains nothing.
Natural decisions show the same asymmetry: an unwritten error fades from the decision within tens of tokens while the probe still detects it (Figure~\ref{fig:cost}a), whereas a written check acts at once.
Inserting one confirming check sentence lowers revision log-odds at the next boundary by 1.6 to 5.4 nat on thinking checkpoints, which treat the check as complete (Appendix~\ref{app:analyses:written}).
This suggests a hypothesis: beyond a scratchpad for computation, a chain of thought is the channel through which internal state reaches the decision.
It predicts that control-relevant assessments appear in text, supporting monitoring \citep{korbak2025}, whereas continuous latent-space reasoners \citep{hao2024coconut} should struggle more to learn \emph{when} to revise (Appendix~\ref{app:discussion:channel}).

\section{Related Work}\label{sec:related}

\paragraph{Decisive steps and reasoning modes.}
Prior work uses resampling to find pivotal tokens and sentences \citep{bigelow2025,bogdan2025,macar2026} or models transitions across reasoning modes \citep{kim2025,harrasse2026,shahariar2026,chen2026}.

\paragraph{What post-training changes.}
\citet{venhoff2026} attribute RL gains in thinking models to timing derived from the thinking model's divergences.
\citet{wei2026} prove that outcome reward learns to backtrack where supervised learning cannot, in a tabular path-finding model with dead ends visible on arrival.
We study the complementary case: unwritten state, shared features, and continuation values that change with the policy.
Reflections mostly confirm prior answers without becoming more useful after RL \citep{kang2025,daliberti2026}, RL gains can arise without state-dependent parameters \citep{sinii2025}, and large frequency shifts need no state-dependent reward \citep{shao2025}.
Whether RL expands capability is debated for answers \citep{yue2025,wen2026a,zhang2026}, and \citet{zhao2026} argue that it improves reflection timing.

\paragraph{Probing, value and steering.}
Hidden states and output probabilities encode correctness, answer beliefs, and stopping points that the policy leaves unused \citep{zhang2025a,boppana2026,huang2026,li2026a}.
We decode the counterfactual value difference between actions, the value of computation \citep{russell1991,hay2012,li2026d}, and characterize policies via signal-detection criterion and sensitivity \citep{sdt}.
Static steering adds a fixed vector at every state \citep{turner2023,rimsky2024,vitenko2026}, schedules modulate reflection tokens by position \citep{fan2026} or remove them \citep{wang2025f}, and conditional methods steer only where a probe fires \citep{lee2025a,shahariar2026}.
We bound gains by the information a rule accesses and test whether triggered revisions perform genuine checks.

\section{Conclusion}\label{sec:conclusion}

Do reasoning models learn when to revise, or only how often?
Across the open-weight lineages we study, imitation teaches \emph{when} and outcome reward mostly teaches \emph{how often}.
The reason is habit: once imitation makes revising habitual, a skipped check is caught later, the outcome no longer turns on any single decision, and reward carries no signal about timing.
Information on when revising pays stays decodable from the hidden state, but acting on it requires a genuine check, which written cues elicit whereas steering does not.
Post-training can improve reasoning without improving the policy that decides where effort is worth spending: learning to reason more and learning when to reason are separable problems.

\section*{Limitations}

Our analysis focuses on the choice between revising and proceeding on tasks with verifiable answers: arithmetic word problems, Countdown, and competition mathematics.
Open-ended reasoning actions without an automatic verifier, such as reformulating a problem representation or designing an experiment, lie outside our scope.

Our open-weight experiments span 1.5B to 32B parameters.
Rollout-based value estimates and causal interventions are conducted on the 1.5B and 7B lineages, while larger checkpoints are evaluated via counterfactual pairs and sampled continuations.
Five larger hosted models that expose reasoning traces exhibit the same cross-cell response profile (Appendix~\ref{app:analyses:hosted}), but lack public parent checkpoints, leaving the stage-level origin of that profile unresolved.

Revision log-odds are measured through a fixed vocabulary of sentence openers.
Coverage varies across checkpoints and between the two members of a pair (Appendix~\ref{app:validation}), and two checkpoints revise almost entirely outside this list; for those models we rely on reference-model classifications of sampled continuations, which provide lower statistical resolution.

Our counterfactual pairs inject single-step arithmetic errors into calculations the model originally performed correctly, measuring sensitivity to discrepancies detectable upon recomputation.
Systematic errors that the model would repeat upon recomputing are outside their scope (Section~\ref{sec:measure}).

Consecutive public checkpoints differ in data mixtures, training length, and hyperparameters alongside the training objective.
Isolating the role of the objective itself relies on our comparisons of branches from shared base models, single policy-gradient updates, and controlled adapter runs that train only the revision decision.

Finally, our theoretical analysis is local, describing small updates and constant-rate revision habits, and our control-channel hypothesis is tested via text insertions on token-space models rather than on continuous latent-space architectures.

\bibliography{references}

\clearpage
\appendix
\raggedbottom
\section{Theory}\label{app:theory}
\renewcommand{\theproposition}{\Alph{section}.\arabic{proposition}}%
\renewcommand{\theremark}{\Alph{section}.\arabic{remark}}%

A state $s$ is the text of a trace up to a sentence boundary, and the next sentence is one of three actions, proceed, revise or conclude, which the model takes with probabilities $p_P,p_R,p_C$.
$Q(s,a)$ is the probability of a correct answer within the budget when the next sentence is drawn from the model's distribution given that it belongs to $a$ and the model then continues on its own, and $\Vrev(s)=Q(s,\arev)-Q(s,\apro)$ is the value of computation \citep{russell1991,hay2012} of the model's own next step.
Between revising and proceeding, the model revises with probability $\rho=p_R/(p_R+p_P)$ and log-odds $\lo=\log(p_R/p_P)$; from Proposition~\ref{prop:readout-update} on, the decision is this binary choice and rates of learning are per training boundary. A rule maps what it reads, a statistic $\phi(s)$, to a revise probability. Expectations without a subscript are over states drawn from $\mu$, and $f=\sigma'$ for the logistic $\sigma$, so that $f(\lo)=\rho(1-\rho)$.

\begin{proposition}[Why actions must be forced]\label{prop:variance}
Let traces start from a fixed prompt and end almost surely with an observed outcome $Y\in\{0,1\}$, let $O_k$ be the probability of success given the text at the $k$-th boundary $S_k$, and let $V(s)=\sum_a p_aQ(s,a)$.
Then $\Var(Y)=\E\sum_k\Var(O_{k+1}\mid S_k)$, and at every boundary
\begin{multline*}
\Var(O_{k+1}\mid s)=\sum_a p_a\bigl(Q(s,a)-V(s)\bigr)^2\\
+\sum_a p_a\Var(O_{k+1}\mid s,a).
\end{multline*}
With two actions the first term, due to the choice of action, is $\rho(1-\rho)\Vrev^2$. With conclude present the choice between revise and proceed contributes $(p_R+p_P)\,\rho(1-\rho)\,\Vrev^2$.
Among draws that do not conclude, the action values of two independent draws differ by $2\rho(1-\rho)|\Vrev|$ in expectation, and $n$ draws contain no revision with probability $(1-\rho)^n$.
\end{proposition}
\begin{proof}
The forecasts $O_k$ form a bounded martingale with orthogonal increments that converges to $Y$, since the end of the trace is observed.
The action at $s$ is known at the next boundary, so $\E[O_{k+1}\mid s,a]=Q(s,a)$, and the law of total variance over the action splits each increment. With two actions $V=Q(s,\apro)+\rho\Vrev$.
With three, condition first on not concluding, an event of probability $p_R+p_P$ within which the action is revise with probability $\rho$.
Two such draws differ in action value only when one revises and the other proceeds.
\end{proof}

\noindent A state where revising has high value and the model almost never revises ($\rho\to0$) thus stays nearly invisible to resampling, however large the variation within an action or the token entropy there.
Forcing by conditioning, which defines $Q$, is the smallest change in KL divergence of the model's distribution over traces that makes the action certain, $-\log p_a$ nats.

\begin{proposition}[The decomposition is identified]\label{prop:decomp}
On pairs of a flawed state $s^+$ and a sound state $s^-$, let $\crit=\frac12\bigl(\lo(s^+)+\lo(s^-)\bigr)$, $\sens=\lo(s^+)-\lo(s^-)$, $\dpr=\bar\sens/\sd\bigl(\lo(s^-)\bigr)$, the discriminability of signal detection \citep{sdt} with the sound states as noise, and let the AUC be the probability that a flawed member scores above a sound one.
\begin{enumerate}[label=(\roman*),leftmargin=*]
\item A shift, $\lo_1=\lo_0+a$, moves every criterion by $a$ and leaves every $\sens$, the spread on sound states, $\dpr$ and the AUC unchanged.
\item A sharpen, $\lo_1=c+k(\lo_0-c)$ with centre $c$ and $k>0$, multiplies every $\sens$ and the spread on sound states by $k$ and leaves $\dpr$ and the AUC unchanged.
\item Shifts and sharpens compose to $\lo_1=a+k\lo_0$ with $k>0$, so a stage that changes $\dpr$ or the AUC is neither a shift nor a sharpen nor any combination of the two.
\end{enumerate}
\end{proposition}
\begin{proof}
Under $\lo_1=a+k\lo_0$ every difference between two scores is multiplied by $k$, so $\bar\sens$ and $\sd(\lo(s^-))$ scale together and their ratio is unchanged.
An increasing map preserves the ordering of all scores, and with it the AUC.
\end{proof}

\noindent Under (ii) the sharpen factor of a stage, the ratio of the spreads on sound states, is $k$.
The inference runs one way: every increasing transformation of $\lo$ preserves the AUC, so an unchanged AUC alone does not establish a sharpen.

\begin{proposition}[What one update of the decision head can do]\label{prop:readout-update}
Let the decision head be linear, $\lo(s)=w^\top h(s)$ on a representation $h$ with a constant feature for the bias, and let only the head change, $w_1=w_0+\delta w$.
A gradient step of a training signal that acts through $\lo$ has $\delta w=\eta M\,\E_\nu[h\,u]$, with $\nu$ the training states, $M$ the metric of the parameters and $u$ the drive at a state: $f(\lo)\Vrev$ under outcome reward, $\rho_T-\rho$ under imitation of a teacher who revises with probability $\rho_T$.
Let $\delta h_j$ and $\bar h_j$ be the mean difference and midpoint of $h$ over the pairs of cell $j$ (a kind of error at a distance).
\begin{enumerate}[label=(\roman*),leftmargin=*]
\item $\delta\sens_j=\delta w^\top\delta h_j$ and $\delta\crit_j=\delta w^\top\bar h_j$: every cell moves by its projection on one common vector.
\item A linear relation among the $\delta h_j$ holds among the $\delta\sens_j$, whatever the drive and the training distribution.
\item If $\delta h_j=a_jv$ for one vector $v$ and the parent's curve is not zero, the child's curve is the parent's times $1+\delta w^\top v/w_0^\top v$ in every cell; when $a_j$ decays with the distance, its half-distance is unchanged.
\end{enumerate}
\end{proposition}
\begin{proof}
Subtract $\lo_1(s)-\lo_0(s)=\delta w^\top h(s)$ over the members of a pair and average over a cell for (i), and (ii) is linearity. In (iii) the parent's sensitivity is $a_j\,w_0^\top v$ and the increment $a_j\,\delta w^\top v$.
\end{proof}

\noindent With two components, a fresh one near the evidence and a fading one, each is multiplied by its own factor and the half-distance of the fading component remains unchanged. A small update of the decision head alone thus rescales each component of the response curve, whereas changing how fast a component fades requires the representation itself to change (Appendix~\ref{app:analyses:curve}).

\begin{proposition}[What imitation transfers]\label{prop:imitation}
Let the teacher revise with probability $\rho_T$, possibly using information the student lacks, and let $F$ be the student's features at $s$.
Over all functions of $F$, the cross-entropy to the teacher's actions is minimised by $\rho^*=\E[\rho_T\mid F]$.
Suppose $F=(E,Z)$ holds written evidence $E$ and internal features $Z$, the state has a hidden bit $c$ (flawed work), and the teacher revises with probability $t_E(\hat c)$, where its private perception $\hat c$ equals $c$ with probability $a_T$ whatever $c$ is, independently of $F$ given $c$.
With ${q_E=\Prob(c{=}1\mid E,Z)}$ and ${H_E=t_E(1)-t_E(0)}$, the student's mean revise probability equals the teacher's at each value of $E$, and at values of $E$ where both kinds of state occur
\begin{multline*}
\E[\rho^*\mid c{=}1,E]-\E[\rho^*\mid c{=}0,E]\\
=(2a_T-1)\,H_E\,R_E,
\end{multline*}
\[
R_E=\frac{\Var(q_E\mid E)}{\Prob(c{=}1\mid E)\,\Prob(c{=}0\mid E)}\in[0,1].
\]
\end{proposition}
\begin{proof}
The cross-entropy of any $\rho$ exceeds that of $\rho^*$ by $\E\,\mathrm{KL}\bigl(\mathrm{Bern}(\rho^*)\Vert\mathrm{Bern}(\rho)\bigr)\ge0$.
Given $c$, $\hat c$ has mean $1-a_T+(2a_T-1)c$, and conditioning on $(E,Z)$ replaces $c$ by $q_E$, so $\rho^*=t_E(0)+(1-a_T)H_E+(2a_T-1)H_E\,q_E$.
Within a value of $E$, $\E[c\,q_E]=\E[q_E^2]$; writing $\Cov(c,q_E)$ through the class means gives $R_E$.
\end{proof}

\noindent The teacher's response to written evidence thus transfers in full, and its response to the unwritten state only in the share $R_E$ that the student's features predict, from $R_E=0$ when $Z$ says nothing about $c$ to $R_E=1$ when $Z$ determines it. A feature of small variance slows learning without moving this endpoint.
States that the demonstrations never visit and that share no features with them remain unchanged, as for imitation of shortest paths in the path-finding model of \citet{wei2026}.

\begin{remark}[Preference optimization]\label{rem:preference}
From $\pi=\pi_{\text{ref}}$, with only the parameters of the revise decision moving, the first step of DPO \citep{dpo} is
\begin{multline*}
\delta\lo(s)=\tfrac{\eta\beta}{2}\,\E_{\text{pairs}}\Bigl[\textstyle\sum_{i\in w}k(s,s_i)\,r_i\\
-\textstyle\sum_{i\in l}k(s,s_i)\,r_i\Bigr],
\end{multline*}
over the boundaries of the chosen trace $w$ and the rejected trace $l$, where $r_i=y_i-\rho(s_i)$, $y_i$ marks a revision at $s_i$ and $k(s,s')=h(s)^\top Mh(s')$: imitation of the chosen trace minus imitation of the rejected one.
A bias feature of kernel weight $A$ moves by $\frac{\eta\beta}{2}A\,[N_w(\bar y_w-\bar\rho_w)-N_l(\bar y_l-\bar\rho_l)]$, with $N$ the mean number of boundaries per trace, and $\bar y$ the counted revise rate and $\bar\rho$ the parent's mean revise probability pooled over those boundaries, so it rises when the chosen traces carry more revisions beyond the parent's prediction.
A rejected trace that proceeds after an error adds $\rho\,k(s,s_i)$, raising revising at states with $k(s,s_i)>0$, such as flawed states that share its features.
A pair's criterion has further terms, so the counts fix the sign of the common bias only.
\end{remark}

\begin{proposition}[Habit and budget]\label{prop:habit}
Let the policy revise with a fixed probability $\theta$ at every boundary, with values $Q_\theta,V_\theta,\Vrev_\theta$ under its own continuation, success $J_\theta$, $H_\theta$ boundaries per episode in expectation, and $\mu_\theta$ the expected visits of each state divided by $H_\theta$.
\begin{enumerate}[label=(\roman*),leftmargin=*]
\item The signal at $s$ is bounded by the chance that the habit still fails from $s$:
\begin{gather*}
|\Vrev_\theta(s)|\le\frac{1-V_\theta(s)}{\min(\theta,1-\theta)},\\
\theta(1-\theta)\,|\Vrev_\theta(s)|\le1-V_\theta(s).
\end{gather*}
\item With $m_\theta=\E_{\mu_\theta}\Vrev_\theta$, $J'_\theta=H_\theta m_\theta$; a common bias of kernel weight $A$ and a centred feature $\phi$ of weight $K_\phi$ move at
\begin{gather*}
\dot b=A\,\theta(1-\theta)\,m_\theta,\\
\dot g=K_\phi\,\theta(1-\theta)\Cov_{\mu_\theta}(\phi,\Vrev_\theta).
\end{gather*}
The bias stops at an interior best rate $\theta^*$, where $m_{\theta^*}=0$, while the feature need not.
\item In the Proofreading Process ($L$ sound steps to finish, error rate $0<\varepsilon<1$), the value of state information $\VoI(\theta^*)$ and the covariance of the belief with $\Vrev$ are zero at one step of slack and, for a large cap $T$, at most a constant times $T^Lr^T$ in absolute value, $r=\frac12(1+\sqrt\varepsilon)$.
\end{enumerate}
\end{proposition}
\begin{proof}
(i) $V=\theta Q_R+(1-\theta)Q_P$, so $1-V\ge(1-\theta)(1-Q_P)\ge(1-\theta)\Vrev$ if $\Vrev\ge0$ and $1-V\ge\theta(1-Q_R)\ge\theta|\Vrev|$ otherwise.
(ii) Raising $\theta$ adds at each visited boundary its own $\Vrev_\theta$; at a policy that ignores the state $f$ is constant.
(iii) With one step of slack a slip and its repair cost two steps, so $\theta^*=0$, and a policy that never revises keeps its spare step, so $\Vrev=0$ wherever it goes.
Averaging (i) over the visits, $\E_{\mu_\theta}|\Vrev_\theta|\le T(1-J_\theta)/(\min(\theta,1-\theta)H_\theta)$, which bounds both quantities.
Within a level of progress a habit moves between sound and corrupted work by the block $\bigl(\begin{smallmatrix}\theta&(1-\theta)\varepsilon\\ \theta&1-\theta\end{smallmatrix}\bigr)$, whose largest eigenvalue $\frac12\bigl(1+\sqrt{1-4(1-\varepsilon)\theta(1-\theta)}\bigr)$ is smallest, $r$, at $\theta=\frac12$.
So for large $T$ the best rate tends to $\frac12$ and fails no more often than $\theta=\frac12$, with probability of order $T^{L-1}r^T$.
\end{proof}

\noindent The factor $\theta(1-\theta)$ is the one that slows softmax policy gradient near a deterministic policy \citep{mei2020a}.
In the default world (Appendix~\ref{app:pp}) the value of state information at the best rate is 0, 0.061 and 0.012 at one, five and twenty steps of slack.

\begin{proposition}[Reading less bounds the gain]\label{prop:bound}
Fix $\mu$ and the continuation values and let only the decision change, $J(\rho)=\E Q(s,\apro)+\E[\rho\Vrev]$, with $J_{\mathrm{const}}=\E Q(s,\apro)+(\E\Vrev)^+$ the best constant rate.
\begin{enumerate}[label=(\roman*),leftmargin=*]
\item A rule $\rho=r(\phi(s))$ has $J(\rho)\le J_{\mathrm{const}}+\VoI_\phi$, where
\[
\VoI_\phi=\E\bigl[(\E[\Vrev\mid\phi])^+\bigr]-(\E\Vrev)^+\le\VoI,
\]
reached by revising exactly where $\E[\Vrev\mid\phi]$ is positive. Refining $\phi$ cannot lower $\VoI_\phi$.
\item A shift is a random threshold on the existing score: for $\xi$ standard logistic and independent of $s$, $J(\sigma(\lo+\delta))=\E_\xi\,J(\mathbf 1\{\lo>\xi-\delta\})$.
\item Shift and shift plus sharpen reach at most the best threshold on $\lo$, so passing $J_{\mathrm{const}}+\VoI_\lo$ requires reading more than $\lo$:
\begin{multline*}
\sup_\delta J(\sigma(\lo+\delta))\le\sup_{a\in\mathbb R,\,k\ge0}J(\sigma(a+k\lo))\\
=\sup_tJ(\mathbf 1\{\lo>t\})\le J_{\mathrm{const}}+\VoI_\lo.
\end{multline*}
\end{enumerate}
\end{proposition}
\begin{proof}
(i) $\E[\rho\Vrev]=\E\bigl[\rho\,\E[\Vrev\mid\phi]\bigr]$ is maximised pointwise, and conditional Jensen gives $\VoI_\phi\le\VoI$ and the order under refinement.
(ii) $\Prob(\xi<\lo+\delta)=\sigma(\lo+\delta)$ and $J$ is linear in $\rho$.
(iii) For $k>0$, $\sigma(a+k\lo)$ is likewise a random threshold, and $k\to\infty$ with a suitable intercept approaches any threshold. With $\phi=\lo$, (i) bounds every threshold.
\end{proof}

\noindent Over whole episodes of the Proofreading Process, a rule that reads only the written actions and the clock is a mixture of fixed schedules and cannot beat the best one (Appendix~\ref{app:pp}).

\section{The Proofreading Process}\label{app:pp}

In a language model, the state tracked to predict text, the state read by the revision decision, and the model's written actions are entangled.
The Proofreading Process is a synthetic world that disentangles them and gives every quantity in the paper an exact value, allowing us to build by design a model that tracks the state internally without using it to revise, and to check each statement in Appendix~\ref{app:theory} against exact ground truth.

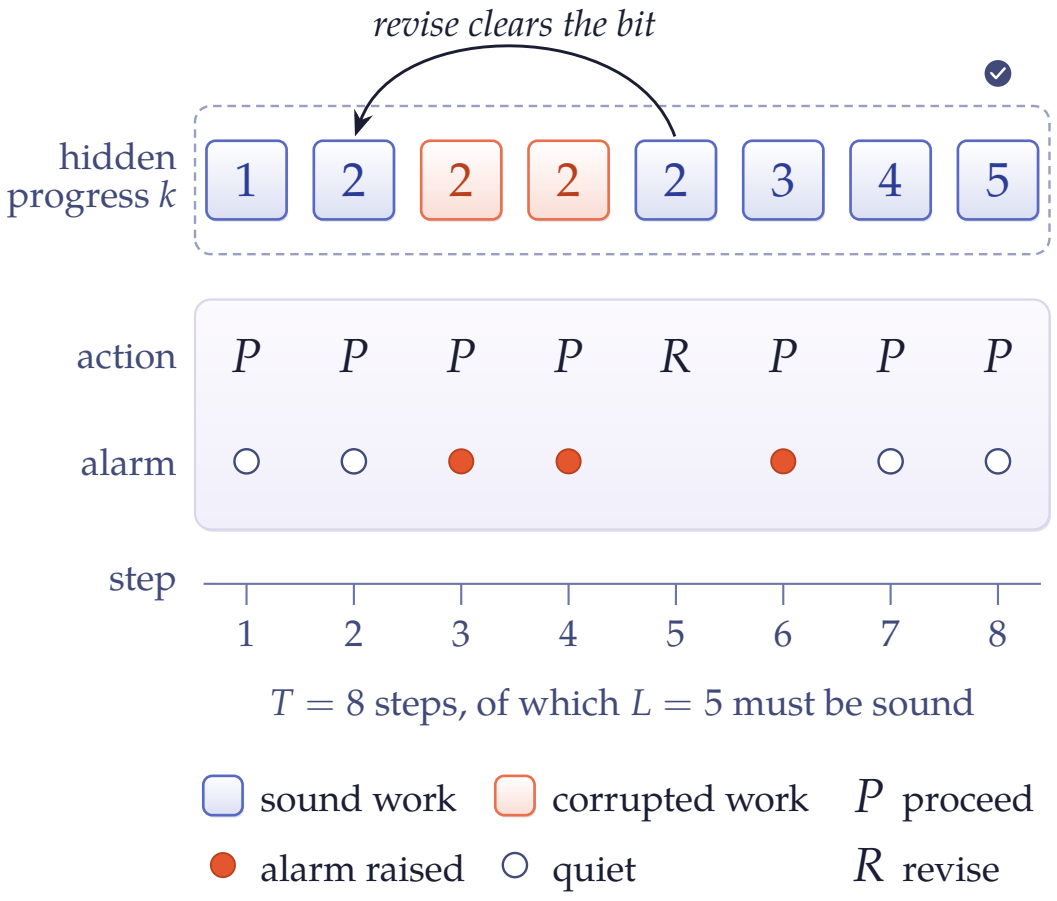
\begin{figure}[t]
\centering
\begin{tikzpicture}[x=7.1mm,y=1mm,font=\figfont\scriptsize,
  shade/.style={drop shadow={shadow xshift=0.3pt,shadow yshift=-0.45pt,opacity=0.16,fill=cgSlate}},
  card/.style={shade,rounded corners=3pt,draw=cgRule,line width=0.4pt,top color=cgGradA,bottom color=cgGradB},
  hid/.style={rounded corners=3pt,draw=cgHaze!70,line width=0.45pt,dash pattern=on 1.6pt off 1.1pt,fill=white},
  blk/.style={shade,rounded corners=1.7pt,minimum width=5.3mm,minimum height=5.2mm,inner sep=0pt,line width=0.5pt,
    font=\figfont\footnotesize},
  snd/.style={blk,top color=white,bottom color=cgSound!18,draw=cgSound!85,text=cgSoundText},
  flw/.style={blk,top color=white,bottom color=cgFlawed!20,draw=cgFlawed!85,text=cgFlawedText},
  lab/.style={text=cgSlate,anchor=east,align=right,inner sep=0pt,font=\figfont\scriptsize\linespread{0.9}\selectfont},
  act/.style={font=\figfont\footnotesize\itshape,text=cgInk,inner sep=0pt},
  alarm/.style={circle,fill=cgFlawed,draw=cgFlawedText,line width=0.35pt,inner sep=0pt,minimum size=1.6mm},
  quiet/.style={circle,fill=white,draw=cgSlate,line width=0.45pt,inner sep=0pt,minimum size=1.6mm},
  key/.style={anchor=west,inner sep=0pt,text=cgInk,text height=1.5ex,text depth=0.3ex}]
  \draw[hid] (0.52,7.6) rectangle (8.48,17.4);
  \node[lab] at (0.36,12.5) {hidden\\progress $k$};
  \foreach \i/\s/\k in {1/snd/1,2/snd/2,3/flw/2,4/flw/2,5/snd/2,6/snd/3,7/snd/4,8/snd/5}
    \node[\s] (b\i) at (\i,12.5) {\k};
  \draw[-{Stealth[length=1.7mm,width=1.3mm]},line width=0.55pt,cgInk,shorten >=0.6pt,shorten <=0.6pt]
    (b5.north) .. controls (4.6,23.2) and (2.4,23.2) .. (b2.north);
  \node[font=\figfont\scriptsize\itshape,text=cgInk,anchor=south,inner sep=1pt] at (3.5,21.6) {revise clears the bit};
  \node[anchor=south,inner sep=0pt] at (8,18.6) {\icoyes[cgSlate]};
  \draw[card] (0.52,-10.6) rectangle (8.48,4.6);
  \node[lab] at (0.36,0.9) {action};
  \node[lab] at (0.36,-6.1) {alarm};
  \foreach \i/\a in {1/P,2/P,3/P,4/P,5/R,6/P,7/P,8/P}
    \node[act] at (\i,0.9) {\a};
  \foreach \i/\h in {1/quiet,2/quiet,3/alarm,4/alarm,6/alarm,7/quiet,8/quiet}
    \node[\h] at (\i,-6.1) {};
  \draw[cgHaze,line width=0.4pt] (0.6,-14.2) -- (8.4,-14.2);
  \foreach \i in {1,...,8} {
    \draw[cgHaze,line width=0.4pt] (\i,-14.2) -- (\i,-15.6);
    \node[text=cgSlate,anchor=north,inner sep=0pt] at (\i,-16.6) {\i};}
  \node[lab] at (0.36,-14.2) {step};
  \node[text=cgSlate,anchor=north,inner sep=0pt] at (4.5,-21.0) {$T=8$ steps, of which $L=5$ must be sound};
  \begin{scope}[shift={(0,-28.2)}]
    \node[snd,minimum width=2.6mm,minimum height=2.6mm] at (0.78,0) {};
    \node[key] at (1.12,0) {sound work};
    \node[flw,minimum width=2.6mm,minimum height=2.6mm] at (3.50,0) {};
    \node[key] at (3.84,0) {corrupted work};
    \node[act,anchor=center] at (6.80,0) {P};
    \node[key] at (7.10,0) {proceed};
    \node[alarm] at (0.78,-4.6) {};
    \node[key] at (1.12,-4.6) {alarm raised};
    \node[quiet] at (3.50,-4.6) {};
    \node[key] at (3.84,-4.6) {quiet};
    \node[act,anchor=center] at (6.80,-4.6) {R};
    \node[key] at (7.10,-4.6) {revise};
  \end{scope}
\end{tikzpicture}
\caption{One episode of the default world: the hidden work after each step, and the text that records it.}
\label{fig:app:pp-process}
\end{figure}

\paragraph{The process.}
An episode has at most $T$ steps and needs $L$ sound ones.
The work has a hidden progress $k$, the number of sound steps so far, and a hidden bit $c$ that says whether the current work is corrupted.
At each boundary the author proceeds or revises.
Proceeding on clean work adds a sound step with probability $1-\varepsilon$ and otherwise corrupts the work. Proceeding on corrupted work produces nothing, so everything after a corruption is void until the next revision.
After each proceed the world emits a binary alarm that reports the bit correctly with probability 0.9.
Revising clears the bit, costs a step and reveals nothing.
The episode succeeds as soon as $k=L$ and fails when the $T$ steps run out, so the slack $T-L$ is the budget.
In the episode of Figure~\ref{fig:app:pp-process}, a slip at step 3 voids steps 3 and 4 until the revision at step 5 clears the bit at the cost of a step, the alarm at step 6 is false, and the episode succeeds at step 8 with no slack left.
The text records only the actions and the alarms. Progress stays hidden because, if it were visible, every proceed would show whether it slipped and the alarms would carry no value.
The default world has $T=8$, $L=5$, $\varepsilon=0.15$ and a perfect repair: an unneeded revision costs a third of the slack, and after a quiet step the belief in corruption is low, so the sign of $\Vrev$ is set mainly by the alarms.

\paragraph{Two kinds of author.}
The corpus is written by authors who revise with probability $r_c$ when the bit is $c$.
A \emph{habitual} author revises at a fixed rate, $r_0=r_1$. A \emph{discerning} author notices corruption privately and revises more often on corrupted work, $r_1>r_0$, and the text records the action and leaves the noticing unwritten.
The all-habitual corpus mixes rates 0.05 and 0.30 in equal parts, the all-discerning corpus has $(r_0,r_1)=(0.05,0.85)$, and the mixed corpus gives that discerning author half the weight.
Predicting the alarms requires tracking the bit, so a model of any corpus computes the belief in corruption.
Under the all-habitual corpus its decision cannot use it: the posterior over authors depends only on the counts of written revisions and boundaries, so the Bayes predictor's revise probability is a function of the written actions alone.
By construction, this corpus produces a model that tracks the state internally but ignores it when deciding.
A small transformer trained on it differs from the Bayes predictor by 0.003 in revise probability on average, a linear probe reads the belief from its last layer with held-out $R^2=0.968$, and the slope of its revise log-odds on the log-odds of the belief at fixed written actions, its slope on the alarm, is $0.0009\pm0.0021$ against an exact zero.

\paragraph{What is exact.}
With binary alarms and $T\le12$, forward filtering and enumeration of histories give the Bayes predictor's revise probability at every history, its action values $Q(s,a)$ and $\Vrev(s)$ under its own continuation, the optimal controller (dynamic programming on the joint belief over progress and bit and the steps left, since the belief in corruption alone does not suffice), and the success of any rule applied at every boundary.
A rule that reads only the written actions and the clock can draw its whole sequence of actions in advance, so it is a mixture of fixed schedules and cannot beat the best one. Under the all-habitual corpus every shift, sharpen, temperature or threshold on the model's score is such a rule.
Table~\ref{tab:app:pp-ceilings} gives the ceilings in the default world, ordered by what each rule reads. Only rules reading the alarms outperform the best fixed schedule.
The best shift stays below even the best constant rate, because it preserves the model's habit of revising again after a revision.
Wiring the model's internal corruption belief into its decision reaches 0.744 of the optimal 0.761: the shift closes a tenth of the gap to the optimal controller, whereas the belief closes 95\%.

\begin{table}[t]
\centering\footnotesize
\setlength{\tabcolsep}{4pt}
\renewcommand{\arraystretch}{1.18}
\begin{tabular}{@{}l l@{\hspace{8pt}}l@{}}
\toprule
Rule & Reads & Success \\
\midrule
Best constant rate & nothing & \appsuccess{0.488}{0.488} \\
The model itself & its score & \appsuccess{0.435}{0.435} \\
Best shift & its score & \appsuccess[cgShift]{0.466}{0.466} \\
Any rule on the actions & actions, clock & \appsuccess{0.577}{$\le$\,0.577} \\
Its belief, wired in & the alarms & \appsuccess[cgSplit]{0.744}{0.744} \\
Optimal controller & whole text & \appsuccess{0.761}{0.761} \\
\bottomrule
\end{tabular}
\caption{Whole-episode success in the default world when a rule decides at every boundary for the model of the all-habitual corpus.}
\label{tab:app:pp-ceilings}
\end{table}

\begin{figure}[t]
\centering
\includegraphics[width=\linewidth]{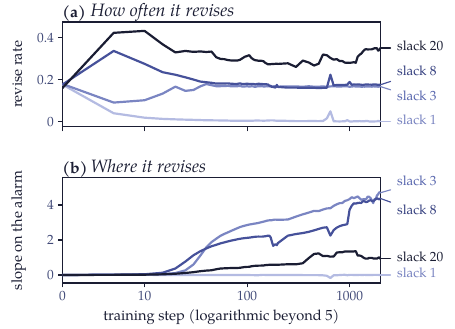}
\caption{Outcome-reward RL from the habitual start at four slacks, mean of three seeds.}
\label{fig:app:pp-rl}
\end{figure}

\paragraph{Habit and budget.}
For a habit that revises at a fixed rate, the value of each decision, the value of state information and the learning signal are exact functions of the rate and the slack.
At the best habitual rate the value of state information is 0 at one step of slack, 0.048 at three, 0.061 at five, 0.059 at eight and 0.012 at twenty, where the habit already succeeds with probability 0.977 (Proposition~\ref{prop:habit}).

\paragraph{Outcome reward from a habitual start.}
We train the model of the all-habitual corpus with outcome reward (policy gradient without a KL penalty, 2000 steps of 256 episodes, three seeds) at slacks of 1, 3, 8 and 20. Figure~\ref{fig:app:pp-rl} tracks the revise rate (mean revise probability over visited boundaries) and the alarm slope (the slope of revision log-odds on corruption-belief log-odds at fixed written actions, computed over the first eight boundaries). The model starts revising at a rate of 0.16 to 0.18 with zero alarm slope.
With one step of slack a slip and its repair cost two steps, so revising never pays: the rate falls below 0.02 within ten steps, success settles at the optimal 0.444, and the slope on the alarm never moves.
With three and eight steps the rate moves first, down to 0.09 or up to 0.34 within ten steps, and returns to 0.17 to 0.18 while the slope on the alarm grows to 4.7 and 4.4: what changes is the states at which the model revises.
Success reaches the optimal controller at slack eight (0.984) and comes within 0.011 of it at slack three (0.750), far above the best habits (0.729 and 0.488).
With twenty steps the rate rises to 0.43 within ten steps and ends at 0.35, and success passes 0.99 within twenty steps, after which the reward has almost no failures to teach from: the slope ends at 0.92, a fifth of the middle cases.
The loose budget removes the later signal and leaves the initial one: at the start the part of the expected gradient on the slope that comes from the states is 2.5 times larger at slack twenty than at slack three (1.8 times by the covariance of Proposition~\ref{prop:habit}).
Checked every two steps across 45 runs, the global bias always moves first, and in the default world high-value states initially move the wrong way, their revise rate dipping from 0.13 to between 0.06 and 0.09 before climbing to 0.94.

\section{Further analyses}\label{app:analyses}

This appendix presents additional analyses supporting the main text. All quantities follow \S\ref{sec:measure}, and intervals are 95\% problem-level bootstraps.

\subsection{A check that has just been written reaches the next decision}\label{app:analyses:written}

\begin{figure}[t]
  \centering
  \includegraphics[width=\linewidth]{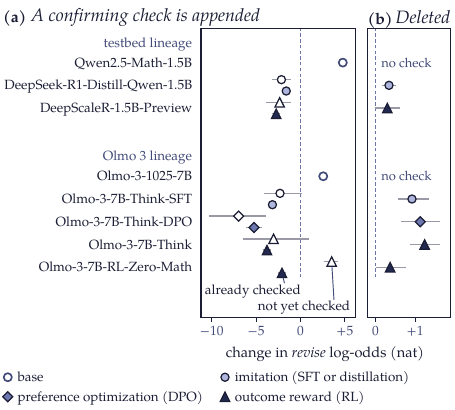}
  \caption{Change of the revise log-odds when a confirming re-check is appended to the state (a) and when the model's last written re-check is deleted (b).}
  \label{fig:app:written}
\end{figure}

Does a sentence the model has just written reach its next decision directly? At 300 random boundaries of each checkpoint's own traces (word problems for the bases, harder word problems for the others) we append one confirming re-check, such as ``Wait, let me verify that step again. It holds.'', against a neutral sentence of the same length, and read the log-odds that the next sentence opens a revision. We also delete the last re-check the model wrote, against deleting another sentence.

The thinking checkpoints treat the appended check as done (Figure~\ref{fig:app:written}). Over all states their log-odds fall by 1.6 and 2.7 nat on DeepSeek-R1-Distill-Qwen-1.5B and DeepScaleR-1.5B-Preview and by 3.1 to 5.4 nat on the three Olmo~3 thinking checkpoints, with negative estimates also at the 13 to 40 states where they had written no check before, and deleting their last check raises the log-odds by 0.3 to 1.2 nat. The bases do the opposite: an appended check raises the log-odds of another by 4.8 nat on Qwen2.5-Math-1.5B and 2.6 nat on Olmo-3-1025-7B. Olmo-3-7B-RL-Zero-Math, trained by outcome reward straight from that base, behaves like its base at the 42 states where it has not yet checked ($+3.5$~nat\cit{2.6}{4.2}) and like a thinking checkpoint at the 258 states that already hold a check of its own ($-2.1$~nat\cit{$-2.5$}{$-1.6$}). One written sentence moves the decision by several nat, and training sets the direction: a base treats a written check as a cue to check, whereas a thinking checkpoint treats it as completed. A written assessment thus reaches the next decision at once, whereas steering the hidden state along the revise direction elicits revision phrasing without the check (Appendix~\ref{app:analyses:steer}, \S\ref{sec:cost}). This motivates the hypothesis of \S\ref{sec:cost} that a chain of thought is the channel bringing internal state within reach of the decision.

\subsection{Separating error sensitivity from surprisal, and the model's own slips}\label{app:analyses:surprise}

\begin{table}[t]
  \centering\scriptsize
  \setlength{\tabcolsep}{3.2pt}
  \sbox{\appbox}{%
  \begin{tabular}{@{}l c c l c@{}}
    \toprule
     & \multicolumn{2}{c}{$\sens$ at an edit} & beyond & $\sens$ at its \\
    \cmidrule(lr){2-3}
    Checkpoint & error & control & surprise, $e$ & own slip \\
     & \appu{nat} & \appu{nat} & \appu{nat} & \appu{nat} \\[1pt]
    \midrule
    \groupline{5}{Qwen2.5-Math-1.5B lineage, the testbed}
    \sigB Qwen2.5-Math-1.5B             & 1.66 & 0.56 & 0.25 \appci{0.04}{0.46} & \appM2.31 \\
    \sigI \apptwo{DeepSeek-R1-Distill-}{Qwen-1.5B} & 4.72 & 1.44 & 1.33 \appci{0.90}{1.78} & \appM6.07 \\
    \sigO DeepScaleR-1.5B-Preview       & 5.92 & 1.94 & 1.71 \appci{1.18}{2.24} & \appM6.60 \\
    \groupline{5}{Olmo 3 lineage}
    \sigB Olmo-3-1025-7B         & 4.18 & 1.81 & 0.24 \appci{\textminus0.42}{0.90} & \appM6.06 \\
    \sigI Olmo-3-7B-Think-SFT    & 6.05 & 2.26 & 1.94 \appci{1.16}{2.71} & \appM7.95 \\
    \sigO Olmo-3-7B-RL-Zero-Math & 4.78 & 2.20 & 0.38 \appci{\textminus0.30}{1.13} & \appM6.96 \\
    \bottomrule
  \end{tabular}}\usebox{\appbox}
  \appnote{Word problems, distance 0. Control: the operands of a sum or product swapped, the step still correct. The model's own slip: a step the model computed wrongly in its own trace, against its correction.}
  \caption{Sensitivity to an injected error, to a control rewrite and to the model's own slip, and the response to the error beyond surprise.}
  \label{tab:app:response}
\end{table}

Is the sensitivity on the pairs a response to the error or to an unexpected number? The \emph{control rewrite} swaps the two operands of a sum or product, so the text changes and the step stays correct. Every checkpoint responds to it, with a third to a half of its response to an error (Table~\ref{tab:app:response}). We therefore record, for every pair and every control rewrite, the surprisal of the edited tokens under the reading checkpoint and fit $\sens = g\,\Delta\text{surprisal} + e\,[\text{error}]$ across them, across all injection points (including the 0\% to 3\% ending inside an open display equation). Qwen2.5-Math-1.5B responds almost only to surprise ($e = 0.25$~nat), and its distillation adds a response to the error itself ($e = 1.33$) while the slope $g$ on surprise rises from 0.12 to 0.23 nat per nat. On Olmo~3 the two stages from the same base part ways: imitation raises $e$ from 0.24 (the base read in the chat template of Olmo-3-7B-Think-SFT, as in the table) to 1.94, outcome reward to 0.38 (from 0.15 for the base read in the template of Olmo-3-7B-RL-Zero-Math), and $g$ stays between 0.25 and 0.30.

Pairs built from the model's own slips go the other way. Their flawed member is a step the model computed wrongly in its own trace, their sound member carries the corrected value forward. The sensitivity is negative at every checkpoint, by 2.3 to 8.0 nat, and imitation makes it more negative (73 points on the testbed, 198 on Olmo~3; last column of Table~\ref{tab:app:response}). The Llama-3.1-8B and Qwen2.5-Math-7B lineages show the same reversal. The model revises more readily after the correction than after its own slip: the pairs measure the response to a step that disagrees with what the model itself computes. An injected error replaces a number the model would have computed correctly, so a recomputation exposes it and revising pays (Appendix~\ref{app:analyses:value}). The model's own slips are numbers it would compute again: to the model they look right and their correction looks wrong.

The reversal costs little or no value. On the testbed we value both actions at both members of 73 such pairs on word problems and 80 on harder ones, with eight continuations each and no budget limit. At the two thinking checkpoints $D$ lies between $+0.002$ and $+0.015$, every interval covering zero: a recomputation reproduces the slip, so revising pays no more there than at its correction. The base even loses a little by revising at its own slip ($\Vrev$ of $-0.04$ and $-0.06$), and its $D$ is $-0.055$\cit{$-0.100$}{$-0.006$} and $-0.086$\cit{$-0.143$}{$-0.036$}, so its lower propensity to revise on its own slips aligns with $\Vrev$. Judged next sentences reverse as the log-odds do (behavioral $\dpr$ $-0.38$, $-0.89$ and $-1.03$ on word problems), and the distillation deepens the reversal by $-0.51$\cit{$-0.82$}{$-0.19$}. It also brings $D$ up to zero, by $+0.057$\cit{$-0.008$}{0.115} and $+0.098$\cit{0.020}{0.176}, and outcome reward changes neither. On 40 such pairs of Olmo~3, with continuations of up to twice the median length of free solutions, $D$ is $-0.031$\cit{$-0.157$}{0.067} at the base, $+0.050$\cit{0.014}{0.086} at Olmo-3-7B-Think-SFT and $+0.013$\cit{$-0.054$}{0.065} at Olmo-3-7B-Think.

A doubt without content (``Hmm, that does not look right.''), written after the step on both members against a neutral sentence of the same length, raises the log-odds of revising by 5.6~nat on Qwen2.5-Math-1.5B and 6.5 on DeepSeek-R1-Distill-Qwen-1.5B (change $+0.9$\cit{$-1.2$}{2.8}), and by 6.5 and 6.8 on Olmo-3-1025-7B and Olmo-3-7B-Think-SFT. Appending this generic doubt reduces pair discrimination: the sensitivity of the R1 distillation drops from 2.20~nat after the neutral sentence to 0.56 after the doubt. Sensitivity to an empty doubt is already present in the base, overriding the arithmetic evidence.

\subsection{Outcome reward from a base at two scales}\label{app:analyses:zero}

\begin{table}[t]
  \centering\scriptsize
  \setlength{\tabcolsep}{3pt}
  \sbox{\appbox}{%
  \begin{tabular}{@{}l c c c c c@{}}
    \toprule
     & \multicolumn{4}{c}{\% of next sentences judged a revision} & \\
    \cmidrule(lr){2-5}
     & random & \multicolumn{2}{c}{silent error} & control & behavioral \\
    \cmidrule(lr){3-4}
    Checkpoint & boundary & flawed & sound & rewrite & $\dpr$ \\
    \midrule
    \groupline{6}{Qwen2.5-7B lineage}
    \sigB Qwen2.5-7B            & 0.3  & 1.0  & 0.0  & 0.0  & \\
    \sigO \apptwo{Open-Reasoner-}{Zero-7B} & 2.6  & 2.0  & 0.9  & 0.5  & \\
    \groupline{6}{Qwen2.5-32B lineage}
    \sigB Qwen2.5-32B                  & 0.0  & 22.6 & 4.9  & 7.0  & 0.90 \\
    \sigO \apptwo{Open-Reasoner-}{Zero-32B} & 22.5 & 45.1 & 20.3 & 24.4 & 0.71 \\
    \sigI \apptwo{DeepSeek-R1-}{Distill-Qwen-32B} & 26.7 &      &      &      & \\
    \sigM QwQ-32B                      & 28.5 &      &      &      & \\
    \groupline{6}{Thinking checkpoints of the testbed and of Olmo 3}
    \phantom{\sigB}six checkpoints & 32 to 40 & & & & \\
    \bottomrule
  \end{tabular}}\usebox{\appbox}
  \appnote{Judged by the reference model. Behavioral $\dpr$: the difference of the $z$-scores of the revise rates at the two members.}
  \caption{How often the next sentence is judged a revision at random boundaries, at both members of a silent error, and after a control rewrite, for outcome reward from a base.}
  \label{tab:app:zero}
\end{table}

What does outcome reward teach when applied straight to a base? The opener vocabulary catches none of the revisions of the two Open-Reasoner-Zero checkpoints \citep{orz} at random boundaries, so here a reference judge (Appendix~\ref{app:validation}) reads sampled next sentences at random boundaries of each checkpoint's own traces, at both members of 200 injection points at distance 0, and at the changed member of the control rewrite (Table~\ref{tab:app:zero}). Open-Reasoner-Zero-7B hardly revises: 2.6\%\cit{0.8}{4.7} of its next sentences at random boundaries are revisions, against 32\% to 40\% for the thinking checkpoints of the testbed and Olmo~3, and it mostly corrects a number without announcing a check. At the pair members its rates are 2.0\% and 0.9\%, the same difference as its base's. Open-Reasoner-Zero-32B revises about as often as DeepSeek-R1-Distill-Qwen-32B and QwQ-32B, 23\% against 27\% and 29\%, in wordings of its own (``Let's double-check'', ``Let's recap'', or simply redoing a computation), and its habit shows on the control rewrite, where the judged revise rate rises from 7\% to 24\%. At the silent error the difference between the members grows from 0.18 to 0.25, no more than the higher rate brings by itself: the behavioral $\dpr$ goes from 0.90 to 0.71, a ratio of 0.79\cit{0.62}{1.03}, and 0.92\cit{0.62}{1.36} on the written contradiction. Only on the base's own short answers, where the base never revises, does Open-Reasoner-Zero-32B tell the members apart a little (33\% against 26\%, difference 0.07\cit{0.00}{0.14}). Outcome reward from a base thus taught the 32B model how often to check and almost nothing about when, and taught the 7B model to repair numbers without a revision. Both match the stage readings (\S\ref{sec:stages}): $\dpr$ ratios of 0.79 and 0.96, against 1.93 for distillation from the same 32B base. The AUC of Open-Reasoner-Zero-32B does rise, by 0.059\cit{0.042}{0.074} through the log-odds and by 0.037\cit{0.004}{0.070} through the judge, and this makes the stage a split under our rule. Through the log-odds it orders no more pairs correctly (0.95 of them before, 0.94 after): the log-odds at flawed members stay and those at sound members fall by 3.8~nat, and about half of the rise comes from pooling pairs cut from the traces of four checkpoints (0.028 on average within one source).

\subsection{Injected errors are worth revising, and the habit repairs them late}\label{app:analyses:value}

\begin{figure*}[t]
  \centering
  \includegraphics[width=\textwidth]{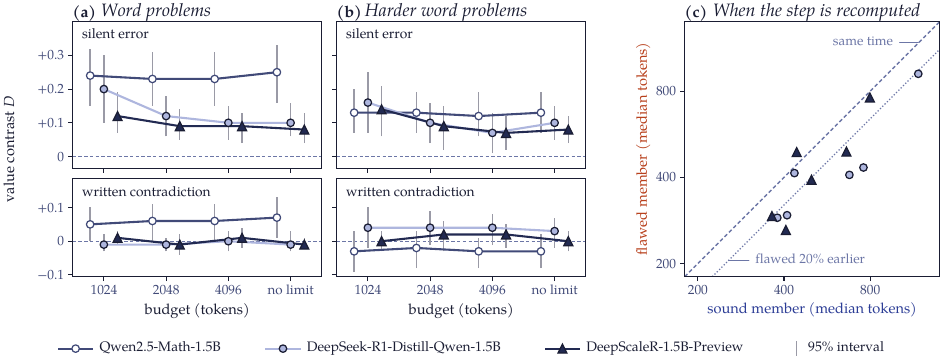}
  \caption{Value contrast $D$ on the testbed's pairs against the budget (a, b), and median tokens until the injected step is recomputed after a forced proceed (c).}
  \label{fig:app:value}
\end{figure*}

Do the injected errors carry value, and does the habit of re-checking repair them? On the testbed we value both members of 100 injection points per cell under both actions, with 8 continuations each, and read $D = \Vrev(\text{flawed}) - \Vrev(\text{sound})$ across budgets, with an answer forced at the budget (Figure~\ref{fig:app:value}). A silent error just written is worth revising: at 2048 tokens $D$ lies between $+0.09$ and $+0.23$, and it is no larger 17 tokens later. Where the contradiction is written out, $D$ is near zero for the thinking checkpoints, since the restatement has already done the check. For the thinking checkpoints $D$ falls as the budget loosens, for DeepSeek-R1-Distill-Qwen-1.5B on word problems from $+0.20$ at 1024 tokens to $+0.12$, $+0.10$ and $+0.10$ at 2048, 4096 and no limit. It does not fall below 0.05 at any budget: the later habitual re-checks repair an injected error only in part. Their timing also depends on the state. After a forced proceed the flawed member recomputes the injected step earlier than the sound one in 11 of the 12 cells of the two thinking checkpoints, and at least a fifth earlier in 8 of them (below the dotted line in Figure~\ref{fig:app:value}c), with medians 0.57 to 0.79 times those of the sound member (289 against 379 tokens for DeepSeek-R1-Distill-Qwen-1.5B at a silent error on word problems).

\begin{table}[t]
  \centering\scriptsize
  \setlength{\tabcolsep}{1.7pt}
  \sbox{\appbox}{%
  \begin{tabular}{@{}l c c c c l@{}}
    \toprule
     & \multicolumn{2}{c}{after proceed} & \multicolumn{2}{c}{after revise} & \\
    \cmidrule(lr){2-3}\cmidrule(lr){4-5}
    Checkpoint & flawed & sound & flawed & sound & $D$ \\[1pt]
    \midrule
    \groupline{6}{Qwen2.5-Math-1.5B lineage, the testbed}
    \sigB Qwen2.5-Math-1.5B & 0.17 & 0.76 & 0.41 & 0.72 & +0.279 \appci{0.206}{0.354} \\
    \sigI \apptwo{DeepSeek-R1-Distill-}{Qwen-1.5B} & 0.71 & 0.88 & 0.84 & 0.88 & +0.124 \appci{0.071}{0.179} \\
    \sigO \apptwo{DeepScaleR-1.5B-}{Preview} & 0.77 & 0.87 & 0.87 & 0.88 & +0.088 \appci{0.041}{0.141} \\
    \groupline{6}{Qwen2.5-Math-7B lineage}
    \sigB Qwen2.5-Math-7B & 0.38 & 0.87 & 0.59 & 0.80 & +0.280 \appci{0.207}{0.351} \\
    \sigI \apptwo{DeepSeek-R1-Distill-}{Qwen-7B} & 0.82 & 0.93 & 0.91 & 0.94 & +0.075 \appci{0.022}{0.126} \\
    \sigO Skywork-OR1-7B & 0.90 & 0.94 & 0.93 & 0.96 & +0.018 \appci{\textminus0.015}{0.050} \\
    \groupline{6}{Olmo 3 lineage}
    \sigB Olmo-3-1025-7B & 0.54 & 0.80 & 0.66 & 0.79 & +0.129 \appci{0.035}{0.221} \\
    \sigI Olmo-3-7B-Think-SFT & 0.82 & 0.90 & 0.90 & 0.91 & +0.071 \appci{0.017}{0.133} \\
    \sigO Olmo-3-7B-Think & 0.87 & 0.91 & 0.90 & 0.90 & +0.054 \appci{0.000}{0.110} \\
    \sigO \apptwo{Olmo-3-7B-}{RL-Zero-Math} & 0.78 & 0.89 & 0.79 & 0.80 & +0.107 \appci{0.039}{0.182} \\
    \groupline{6}{Llama-3.1-8B lineage}
    \sigB Llama-3.1-8B & 0.05 & 0.43 & 0.12 & 0.39 & +0.110 \appci{0.033}{0.189} \\
    \sigI \apptwo{DeepSeek-R1-Distill-}{Llama-8B} & 0.50 & 0.88 & 0.84 & 0.89 & +0.328 \appci{0.245}{0.406} \\
    \sigI \apptwo{Llama-3.1-Tulu-3-}{8B-SFT} & 0.14 & 0.86 & 0.36 & 0.73 & +0.348 \appci{0.253}{0.441} \\
    \sigO Llama-3.1-Tulu-3-8B & 0.18 & 0.89 & 0.46 & 0.91 & +0.268 \appci{0.182}{0.349} \\
    \groupline{6}{Qwen2.5-7B lineage}
    \sigB Qwen2.5-7B & 0.06 & 0.73 & 0.37 & 0.74 & +0.300 \appci{0.206}{0.402} \\
    \sigO \apptwo{Open-Reasoner-}{Zero-7B} & 0.23 & 0.92 & 0.59 & 0.91 & +0.370 \appci{0.288}{0.460} \\
    \bottomrule
  \end{tabular}}\usebox{\appbox}
  \appnote{Share of continuations that reach the correct answer after the next sentence is made to proceed or to revise, at the flawed and at the sound member, with no budget limit. Word problems, silent error at distance 0; 100 injection points per lineage (70 on Olmo 3). A base is read in the chat template of its imitation child (Llama-3.1-8B in that of DeepSeek-R1-Distill-Llama-8B), and Qwen2.5-7B in that of Open-Reasoner-Zero-7B.}
  \caption{Success after each forced action at the two members of a silent error, and the value contrast $D$.}
  \label{tab:app:valuepairs}
\end{table}

The pairs of four more lineages carry value as well (Table~\ref{tab:app:valuepairs}). Their injection points are fresh, with four continuations per action that may run to twice the median length of the checkpoint's free solutions (1,024 tokens for the bases, the two Llama-3.1-Tulu-3-8B checkpoints and Open-Reasoner-Zero-7B, 2,304 to 5,632 for the others). $D$ is positive at each of the sixteen checkpoints, and only the intervals of Skywork-OR1-7B and Olmo-3-7B-Think reach zero. What a habit of re-checking changes is who repairs the error. After a forced proceed at the flawed member a base seldom recovers: it solves 0.05 to 0.54 of the problems, against 0.43 to 0.87 at the sound member. The post-trained checkpoints of the two Qwen2.5-Math lineages and of Olmo~3 recover almost fully by themselves (0.71 to 0.90 against 0.87 to 0.94), so a revision made at once adds little, and distillation lowers $D$ by 0.155\cit{0.066}{0.241} on the testbed and by 0.205\cit{0.122}{0.292} at 7B. Where the later repair is weaker, $D$ stays large. DeepSeek-R1-Distill-Llama-8B recovers in half of its continuations (0.50 against 0.88, $D=+0.33$). Three post-trained checkpoints hardly recover at all: Llama-3.1-Tulu-3-8B-SFT (0.14 against 0.86, $D=+0.35$), Llama-3.1-Tulu-3-8B after outcome reward (0.18 against 0.89, $+0.27$) and Open-Reasoner-Zero-7B (0.23 against 0.92, $+0.37$). They are the post-trained checkpoints that seldom revise: at the sound member the judge reads 0.5\% to 3.5\% of their sampled next sentences as revisions (Appendix~\ref{app:validation}), against 5\% for DeepSeek-R1-Distill-Llama-8B and 9\% to 25\% for the other seven. Across the sixteen checkpoints the success after a forced proceed at the flawed member rises with that revise rate (rank correlation 0.79\cit{0.50}{0.93}, the interval from resampling checkpoints, and 0.70 among the eleven post-trained ones) and $D$ falls with it ($-0.72$\cit{$-0.89$}{$-0.42$}). Delayed recovery tracks habitual re-checking rather than post-training per se. At Llama-3.1-8B itself $D$ is smaller for a different reason: revising rarely repairs the error there (0.12 vs.\ 0.05 after proceeding).

Remaining value contrast sits on errors that fail to trigger an immediate revision. For each thinking checkpoint we split its injection points at the median difference in judged revise rates between paired states (Appendix~\ref{app:validation}). Where DeepSeek-R1-Distill-Qwen-1.5B separates the pair more, $D$ is $+0.056$\cit{0.010}{0.104}, versus $+0.165$\cit{0.092}{0.248} where it separates them less. DeepScaleR-1.5B-Preview gives $+0.024$ vs.\ $+0.144$ and DeepSeek-R1-Distill-Qwen-7B $+0.012$ vs.\ $+0.121$, each difference with an interval below zero. The thinking checkpoints of Olmo~3 trend the same way with intervals spanning zero, while Skywork-OR1-7B has negligible remaining value contrast. An error that draws an immediate revision would have drawn one a sentence later, so forcing the next sentence to revise adds little there. Over all valued states, the covariance of judged revise frequency with $\Vrev$ measures what the model's choices gain over a constant rate. Without a budget cap it lies between $-0.013$ and $+0.001$ across the sixteen checkpoints, with no interval above zero. At $1\times$ and $2\times$ the median length its interval exceeds zero at two checkpoints that seldom revise: Llama-3.1-8B in the Llama-3.1-Tulu-3-8B-SFT chat template and that checkpoint itself ($+0.003$ to $+0.008$).

The habit does not depend on the opener vocabulary. At 150 injection points per task we draw each action's opener and first sentence once and continue eight times, freely and with every revise opener of the vocabulary and its common variants barred from the second sentence on. The bar removes the openers but not the revisions: a reference model judges about as many of the later sentences to be revisions with the bar as without (0.23 to 0.33 against 0.26 to 0.34 in six samples of the two thinking checkpoints), now worded as ``Let me just make sure'' or as a bare recomputation. After a forced proceed the thinking checkpoints come back to the injected step in 61\% to 66\% of continuations, against 64\% to 71\% freely, at about the same median distance, and only the repair weakens: the share of returns after which the problem is solved drops by 0.02 to 0.05. Revising at the flawed member is then worth more. Without a budget limit $D$ rises in all four cells of the two thinking checkpoints, by 0.046\cit{0.015}{0.077} for DeepSeek-R1-Distill-Qwen-1.5B on word problems and by 0.073\cit{0.030}{0.115} for DeepScaleR-1.5B-Preview on harder ones, and by 0.018 and 0.014 in the other two, with intervals that include zero. For DeepSeek-R1-Distill-Qwen-1.5B on word problems, where the repair weakens most (0.74 of the returns end in a solution against 0.79), $D$ also falls less as the budget loosens: from 1024 tokens to no limit by 0.037 instead of 0.096 when the continuation must finish within the budget (difference 0.059\cit{0.019}{0.103}), and by 0.007 instead of 0.028 when an answer is forced at the budget. The base, which comes back to the step in a tenth of its continuations, changes $D$ by at most 0.02 at any budget.

The thinking checkpoints of Olmo~3 keep the habit in the same way, at 80 and 50 injection points on word problems with four continuations each. With the bar the judged share of later revisions is 0.27 to 0.44 in four samples, against 0.26 to 0.39 without it, and after a forced proceed Olmo-3-7B-Think-SFT and Olmo-3-7B-Think come back to the injected step in 80\% and 86\% of continuations, against 86\% and 88\%. Their $D$ without a limit changes by $+0.019$\cit{$-0.032$}{0.069} and $-0.070$\cit{$-0.165$}{0.020}, so the increase in $D$ when openers are barred is specific to the 1.5B testbed.

States like these are rare in natural traces. Along whole traces, boundaries where revising clearly pays while the model's revise probability is below 0.01 number 0 to 5 per checkpoint and task on the testbed, out of 175 to 480, and 1 to 3 out of 480 for Olmo-3-7B-Think. With the openers barred, the value of knowing the state at 600 random boundaries of each thinking checkpoint's traces stays within 0.01 of zero at every budget, with no interval above it; only 26 and 16 of these boundaries have a wrong computed value in the text before them. The same holds at 160 and 120 random boundaries of Olmo-3-7B-Think-SFT and Olmo-3-7B-Think, of which 5 and 2 have such a value. The counterfactual pairs isolate states where knowing when to revise pays off, whereas outcome reward on natural rollouts rarely encounters them.

\subsection{The inclination to revise against the value of revising}\label{app:analyses:scatter}

\begin{figure}[!t]
  \centering
  \includegraphics[width=\linewidth]{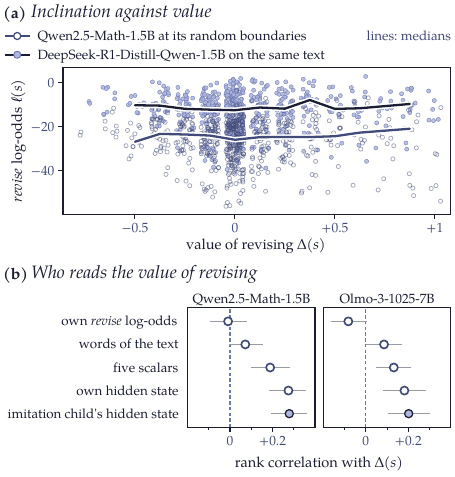}
  \caption{Revise log-odds against the value of revising at random boundaries of Qwen2.5-Math-1.5B (a), and how well each predictor estimates that value on held-out problems (b).}
  \label{fig:app:scatter}
\end{figure}

Does the model lean towards revising where revising pays? For the 600 random boundaries of Qwen2.5-Math-1.5B on word problems, with 8 continuations per action and no budget limit, the model's revise log-odds show no trend in the value of revising (Figure~\ref{fig:app:scatter}a, rank correlation $-0.01$\cit{$-0.09$}{0.07}; the lines are medians at each value held by at least 12 states). DeepSeek-R1-Distill-Qwen-1.5B reading the same text sits 13.2~nat higher on average, and its change grows with $\Vrev$ by only $+1.0$~nat per unit of success\cit{$-0.5$}{2.4}: on the testbed, distillation is a shift at these boundaries. Yet the value can be read on held-out problems (Figure~\ref{fig:app:scatter}b, for the two bases). A value readout of the base's hidden state reaches a rank correlation of 0.23 to 0.28 across three layers (0.15 to 0.18 on Olmo-3-1025-7B; the figure shows the layer at three quarters of the depth), more than five scalars (position, tokens and revisions written, next-token entropy, own log-odds; 0.19 and 0.13) or the words of the text (0.07 and 0.09), while the model's own log-odds reach none. The hidden state of the imitation child on the same text carries the information equally well (0.22 to 0.28 on the testbed, 0.14 to 0.20 on Olmo~3). The state is readable before and after imitation. What imitation changes on Olmo~3 is how strongly the policy acts on that information (\S\ref{sec:stages}, Figure~\ref{fig:main}c).

\subsection{Problems solved about half the time}\label{app:analyses:mid}

Could the value of state information vanish at thinking checkpoints only because their problems are easy? We keep the states of problems a checkpoint solved one to three times in four free generations, a selection that Table~\ref{tab:app:tables:value} does not show. On harder word problems DeepSeek-R1-Distill-Qwen-1.5B then has 600 states with success 0.52 after proceed and $\VoI = -0.002$\cit{$-0.013$}{0.007} without a budget limit, DeepScaleR-1.5B-Preview 506 states with success 0.55 and $\VoI = -0.001$\cit{$-0.013$}{0.008}, while Qwen2.5-Math-1.5B, selected the same way on word problems (256 states, success 0.46), keeps $\VoI = 0.042$\cit{0.018}{0.056}, as on all its 600 states (0.042\cit{0.028}{0.057}). The competition problems are drawn this way from the start: Olmo-3-7B-Think-SFT and Olmo-3-7B-Think read 400 boundaries each on problems they solve one to three times in four, with success 0.56 and 0.52 after proceed at the median length. With the answer forced at the budget, no interval of $\VoI$ lies above zero at any budget, and the largest values are $+0.007$\cit{$-0.007$}{0.019} for Olmo-3-7B-Think-SFT at 0.75 times the median length and $+0.004$\cit{$-0.011$}{0.011} for Olmo-3-7B-Think at 1.5 times (Table~\ref{tab:app:tables:value}). Even on medium-difficulty problems, the thinking checkpoints show no measurable gain from state-dependent revision timing.

\subsection{Where each stage changes the response curve}\label{app:analyses:curve}

Where on the response curve does a stage add its discrimination? We fit each checkpoint's silent curve as a jump when the error has just been written plus a trace that decays with distance, $\sens(d) = F\,\mathbf{1}\{d=0\} + a\,2^{-d/h}$, take the written excess $W$ as the response to a written contradiction minus that to a silent error at distance 0, and compare child with parent; Table~\ref{tab:app:tables:curve} gives every reading. On word problems the four distillation stages multiply the jump by 1.41 to 4.67 and the trace by 1.74 to 3.99 (on the testbed the jump by 3.67 and 3.96 and the trace by 2.31 and 2.70, on word problems and harder ones). They create a written excess where the base had none or a negative one (on the testbed from 0.15 to 2.96~nat) and shorten the half-distance where the base's trace is weak (95 to 40 tokens on the testbed, 121 to 36 on Qwen2.5-Math-7B). The outcome-reward stages that follow distillation multiply both components by 1.10 to 1.50 on word problems, keep the written excess (2.96 to 2.94 and 3.33 to 3.34~nat), and move the half-distance by a few tokens (40 to 37 and 36 to 39). The RL stage that leads to Olmo-3-7B-Think keeps the trace (1.03), shrinks the written excess from 6.97 to 4.35~nat and lengthens the half-distance on word problems from 21 to 31 tokens ($+10.0$\cit{0.6}{24.1}). Olmo-3-7B-RL-Zero-Math multiplies the trace by 1.41, close to its overall scale stretch (1.28), consistent with its classification as a sharpen.

A small update of the decision head alone keeps among the cells every linear relation that holds among their hidden differences, and where those differences share one direction it can only rescale the whole response curve (Proposition~\ref{prop:readout-update}). Only 5 of the 27 stage readings fit that pattern on all three layers we read, so the features change too. Imitation reshapes the curve and outcome reward rescales the one it inherits, in line with \S\ref{sec:why}.

\subsection{Pushing along the revise direction}\label{app:analyses:steer}

\begin{figure}[!t]
  \centering
  \includegraphics[width=\linewidth]{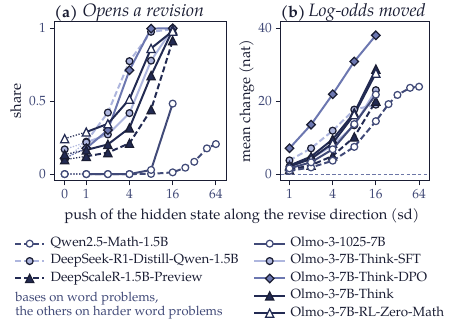}
  \caption{Share of next sentences that open a revision (a) and mean change of the revise log-odds (b) as the hidden state is pushed along the revise direction.}
  \label{fig:app:steer}
\end{figure}

How far must the hidden state be pushed for the model to open a revision? We push the residual stream at each checkpoint's test boundaries (word problems for the bases, harder word problems for the others) along the mean gradient of the revise log-odds, with a strength counted in standard deviations of the hidden state along that direction (Figure~\ref{fig:app:steer}). The thinking checkpoints get there easily: DeepSeek-R1-Distill-Qwen-1.5B opens a revision in 77\% of cases at 4 standard deviations, DeepScaleR-1.5B-Preview in 92\% at 16, and the four post-trained Olmo~3 checkpoints in 98\% or more at 16. Olmo-3-1025-7B goes from none to 48\% at 16. Qwen2.5-Math-1.5B opens a revision in 1\% of cases at 16 and in about a fifth at 64, where its log-odds have risen by 24~nat and stopped rising. Pushes of tens of nats readily elicit revision phrasing in thinking checkpoints (where no value remains), yet barely trigger revisions in the testbed base. Where the Olmo~3 base emits a revise opener, the check itself does not follow (\S\ref{sec:cost}).

\subsection{Larger hosted models}\label{app:analyses:hosted}

\begin{figure}[t]
  \centering
  \includegraphics[width=\linewidth]{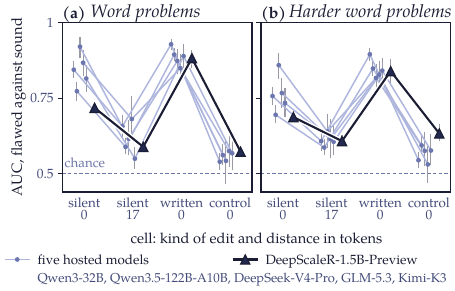}
  \caption{AUC for telling the flawed from the sound member by whether the next sentence opens a revision, per cell of the testbed's pairs.}
  \label{fig:app:hosted}
\end{figure}

Do larger models show the same profile of responses? Five open models that return their reasoning text (Qwen3-32B, Qwen3.5-122B-A10B, DeepSeek-V4-Pro, GLM-5.3, Kimi-K3) continue the testbed's pairs through an API, and we sample their next sentences at both members. Figure~\ref{fig:app:hosted} shows their AUC per cell next to that of DeepScaleR-1.5B-Preview, which comes from its exact revise log-odds on the same cells. At a silent error just written they open a revision at the flawed member in 46\% to 78\% of cases and at the sound one in 9\% to 24\%. After subtracting the control rewrite, the difference is $+0.40$ to $+0.68$ on word problems and $+0.15$ to $+0.37$ on harder ones, with AUC 0.70 to 0.92. Seventeen tokens later the AUC drops to 0.55 to 0.68, a written contradiction lifts it to 0.82 to 0.93, and the control rewrite stays at 0.53 to 0.59. The five models rank the same on both tasks, and the shape matches that of DeepScaleR-1.5B-Preview. Because their parent checkpoints are not public, these models confirm the endpoint response profile at scale while leaving open which training stage produced it.

\subsection{The sign of the first preference step}\label{app:analyses:dpo}

To first order a DPO step \citep{dpo} imitates the chosen traces and pushes away from the rejected ones. Its common bias on the revise logit is the sum of residuals (observed revise minus the parent's revise probability) over the chosen boundaries minus that over the rejected ones. We compute it on the public preference data of Olmo~3 \citep{olmo3} with Olmo-3-7B-Think-SFT as the parent. On 300 pairs of mathematics problems the rejected traces contain more revise sentences than the chosen ones (14.3\% against 10.8\% of boundaries), so with one revise probability for both the step would lower revising ($-7.7$\cit{$-9.3$}{$-6.1$}). The parent, however, expects even more revising on the rejected traces than they contain (0.24 against 0.18 on the chosen ones). Pushing the rejected traces down therefore raises revising: the bias is $+5.3$\cit{0.8}{10.2}, and $-0.2$\cit{$-3.0$}{2.7} on 300 pairs drawn from all categories. The stage moved the criterion up by 0.5~nat on word problems and left it in place on harder ones (\S\ref{sec:stages}). The sign of a preference step follows from the parent's own probabilities and cannot be read off the text alone.

\subsection{Imitation and outcome reward with an adapter on the decision}\label{app:analyses:ownrl}

\begin{table}[t]
  \centering\scriptsize
  \setlength{\tabcolsep}{3pt}
  \sbox{\appbox}{%
  \begin{tabular}{@{}l c c c c c c@{}}
    \toprule
     & first & & & \multicolumn{2}{c}{revise rate} & \\
    \cmidrule(lr){5-6}
    Arm & growth & $\sens$ & $\Delta\crit$ & dead & live & success \\
     & \appu{nat/step} & \appu{nat} & \appu{nat} & & & \\[1pt]
    \midrule
    \phantom{\sigB}start & & 0.05 & & 0.36 & 0.32 & 0.546 \\
    \groupline{7}{imitation}
    \sigI discerning author & 0.0059 & 0.35 & \textminus0.17 & 0.33 & 0.23 & 0.553 \\
    \sigI habitual author & \textminus0.0016 & 0.01 & \textminus0.19 & 0.31 & 0.28 & 0.546 \\
    \groupline{7}{outcome reward}
    \sigO 77-token cap & 0.0038 & 0.48 & \textminus0.12 & 0.36 & 0.23 & 0.556 \\
    \sigO 472-token cap & 0.0008 & 0.23 & \textminus0.17 & 0.37 & 0.29 & 0.545 \\
    \bottomrule
  \end{tabular}}\usebox{\appbox}
  \appnote{Means over seeds. First growth: slope of the adapter's first-order change of $\sens$ over the first 20 steps. Revise rates at dead and live boundaries and success: four solutions per seed to each of 200 held-out problems at the 77-token cap.}
  \caption{Where each arm ends, from one habitual start.}
  \label{tab:app:ownrl}
\end{table}

The four arms of \S\ref{sec:why} start from one habitual model and train the same eight coefficients (Appendix~\ref{app:setup:rl}); Table~\ref{tab:app:ownrl} shows where each ends. The arms that learn \emph{when} move revising from live paths to dead ends: at the 77-token cap the revise rate on live paths falls from 0.32 to 0.23 under imitation of the discerning author and under outcome reward with the tight cap, while at dead ends it stays near 0.35, so the log-odds gap between the two grows from 0.16\cit{$-0.12$}{0.45} to 0.49\cit{0.19}{0.86} under imitation and to 0.63\cit{0.32}{1.00} under outcome reward. With the loose cap the rate on live paths falls to 0.29 and the gap grows to 0.36\cit{0.07}{0.69}. Success does not move in any arm. Imitation stops well short of its author's gap of 2.0~nat: the adapter sees dead ends only through features that predict them in part (the probe's AUC on held-out problems is 0.80), and imitation transfers a response to an unwritten state only in the share that the student's features predict (Proposition~\ref{prop:imitation}). Outcome reward is not bounded by a teacher's features and, under the tight cap, surpasses imitation after roughly 100 steps. Imitating the habitual author lowers the criterion as much as imitating the discerning one, and the sensitivity falls slightly, from 0.05 to 0.01.

The values measured at the start, before any training, predict how fast the sensitivity first grows (Proposition~\ref{prop:habit}). At the 77-token cap a dead end raises the value of revising by 0.569\cit{0.453}{0.687}, and at the 472-token cap, where the start succeeds 0.92 of the time, by 0.061\cit{$-0.003$}{0.129}. The covariances of the dead-end label with the value of revising predict a ratio of initial growth rates of 10.8; its interval runs from $-32$ to 69 because the covariance at the loose cap is close to zero (0.0098\cit{$-0.0004$}{0.0210}). The measured ratio is 4.8\cit{2.9}{8.9}, inside that interval. A second start made the same way, where the covariance at the loose cap is larger (0.023), predicts 4.2\cit{2.4}{9.3} and gives 3.0\cit{2.3}{4.0}. Under a loose cap outcome reward goes on learning \emph{when} at the slower rate: in 300 steps the sensitivity reaches 0.23~nat on the first start and 0.25 on the second, against 0.48 and 0.58 under the tight cap. On the second start, amplifying the probe coordinate 2 and 4 times is predicted to speed the initial growth 2.8 and 10 times, and speeds it 2.85\cit{2.24}{3.66} and 9.3\cit{7.1}{12.3} times.

On the second start, an adapter free at every position and in every direction changes the search. Within 100 steps success rises from 0.52 to 0.82 and the share of steps that keep the target reachable from 0.33 to 0.62. Only after step 50 does the revise criterion fall, from $-0.55$ to $-3.9$ nat at step 300. The revise probability drops from 0.37 to 0.06, traces shorten from 57 to 39 tokens, success reaches 0.90, and the sensitivity only 0.37, in all three seeds. Given the freedom to change what the model writes, outcome reward improves the search and all but removes revising.

\section{Discussion}\label{app:discussion}

\subsection{The three changes in a worked example}\label{app:discussion:example}

\begin{table}[h]
\centering\footnotesize
\setlength{\tabcolsep}{2.6pt}
\begin{tabular}{@{}l c c c c c l@{}}
\toprule
 & \multicolumn{3}{c}{$P(\text{revise})$, the error is} & & & \\
\cmidrule(lr){2-4}
Policy & fresh & older & absent & rate & success & \\
\midrule
never revise & 0 & 0 & 0 & 0 & 0.660 & \\
A: faint & 0.4 & 0.3 & 0.3 & 0.32 & 0.704 & \\
always revise & 1 & 1 & 1 & 1 & 0.765 & \chipshift \\
fresh errors & 1 & 0 & 0 & 0.18 & 0.786 & \chipsharpen \\
all errors & 1 & 1 & 0 & 0.30 & 0.870 & \chipsplit \\
\bottomrule
\end{tabular}
\caption{Five policies in one small world. The last column names the change that takes policy A to that row at best.}
\label{tab:app:example}
\end{table}

A model solves a problem and, at one key step, writes a wrong intermediate result with probability 0.3.
Revising after an error lifts success from 0.10 to 0.80.
Revising without one lowers it from 0.90 to 0.75, because the check uses budget and sometimes undoes correct work.
Six errors in ten have just been written, and the model's score responds to them.
The other four lie some text back, and its score does not register them.

Table~\ref{tab:app:example} lists five policies.
Policy A responds faintly to fresh errors.
Raising its rate everywhere is a shift, which ends at always revising and a success of 0.765.
Amplifying the response it already has is a sharpen, which ends at revising on fresh errors only: under a fifth of the revisions of always revising, and a higher success of 0.786.
It stops there, because no amount of amplification reaches errors that the score does not register.
Responding to every error is a split.
It gains a further 0.084, and this part is out of reach of any rate and any amplification.
The value of state information is the distance from the best constant policy to the policy that reads the state, $\VoI=0.870-0.765=0.105$.
A report that a model reflects more after training describes the column of rates.
This paper measures the differences between the first three columns and how much each training stage adds to them.

\subsection{A chain of thought as a channel of control}\label{app:discussion:channel}

The hypothesis of \S\ref{sec:cost} separates two routes from what a model knows to what it decides at a boundary.
On the direct route the decision head reads the hidden state at that boundary; on the written route a judgement is first put into the text, where every later boundary can read it as evidence.
Our measurements quantify both routes.
The direct route loses an error within tens of tokens on thinking checkpoints, even though the hidden state retains it at the longest distance tested.
The written route shifts the very next decision by several nat, and training sets its sign: a base treats an appended check as a cue to check again, whereas a thinking checkpoint treats it as completed (Appendix~\ref{app:analyses:written}).
Distillation also creates sensitivity to restated steps where the base had none (Appendix~\ref{app:analyses:curve}), so part of what imitation teaches is how to act on written evidence.

This yields three testable predictions.
External verifiers should work by writing an assessment into the trace rather than perturbing activations: our hint on the Olmo~3 base versus steering illustrates the contrast, matching reports that an appended ``Wait'' repairs most of a model's self-correction blind spot \citep{tsui2026} and that forcing such tokens lifts accuracy \citep{muennighoff2025}.
Assessments that alter what a model does next should tend to be written down, as chain-of-thought monitoring assumes \citep{korbak2025}; a direct test is whether value-aligned revisions are preceded by a written doubt more often than unaligned ones.
Models reasoning in a continuous latent space \citep{hao2024coconut} lack a written route, so training should shift their revision rate more easily than their timing, testable with our metrics on any latent-reasoning lineage.

\subsection{Criterion, sensitivity and metacognition}\label{app:discussion:sdt}

The split between criterion and sensitivity is the oldest tool of signal detection theory \citep{sdt}: an observer can say ``yes'' more often without telling signal from noise any better.
Metacognition research draws the same line between monitoring and control \citep{nelson1990}, and studies of students solving problems locate the failures of novices in control more than in knowledge \citep{schoenfeld1985}.
A learner who possesses a strategy and executes it effectively when prompted, yet fails to deploy it spontaneously, exhibits what developmental psychology calls a production deficiency \citep{flavell1970}.
Our base models fit that description closely: the hidden state encodes the value of revising, forcing a revise opener recovers that value, yet the model's own revision policy ignores it.
Large-scale analyses of reasoning traces report a similar gap across a broader set of reasoning behaviors \citep{kargupta2026}.
Our framework quantifies monitoring and control separately at every stage of post-training.

\subsection{Relation to the path-finding theory}\label{app:discussion:pathfinding}

\citet{wei2026} prove that outcome reward learns to backtrack in a model of reasoning as path-finding, where supervised learning on shortest solutions cannot.
The two settings differ in what the state shows.
In the path-finding model a dead end is visible when the walker arrives, the policy is a table with one entry per kind of state, and reward teaches the same response to every dead end.
In our terms the evidence is written and the parameters are not shared.
The cases studied here are the ones the theorem leaves open.
The error is silent, features are shared across states, so that one update moves many decisions at once, and the value of a continuation depends on what the policy will do later, so that a habit of checking can remove the value of any single check.

\subsection{What would teach \emph{when}}\label{app:discussion:teach}

The theory says what each signal needs.
Imitation transfers a teacher's timing in full where the timing follows written evidence, and where it follows the teacher's private perception only in the share that the student's own features predict (Proposition~\ref{prop:imitation}).
Traces worth imitating are therefore traces whose checks follow the value of revising and are cued by what the student can see: checks at errors that the trace itself exposes, and few checks at sound steps out of habit.
Under outcome reward the signal about \emph{when} is proportional to the covariance between a feature of the state and the value of revising, damped by $\theta(1-\theta)$, and is largest at budgets where the habit of checking fails part of the time (Proposition~\ref{prop:habit}).
A budget that makes a skipped check costly, or a charge for length, should therefore help more than further training at generous budgets, where the habit already succeeds; a budget so tight that a repair never pays teaches never to look back.
The Proofreading Process shows these regimes exactly (Appendix~\ref{app:pp}), and our small runs on Countdown agree with them, down to the rate at which the sensitivity first grows; from the same start, imitation teaches \emph{when} only from a discerning author and stops at the share of the author's timing that the adapter's features predict (Appendix~\ref{app:analyses:ownrl}).
Whether they hold for full-scale training of a language model is open, and both quantities needed to answer it, the ratio of $\dpr$ on pairs and the value of state information $\VoI$, can be read at any checkpoint.

\section{Robustness and validation}\label{app:validation}

This appendix tests sensitivity to opener-vocabulary coverage, prompt formatting, sentence segmentation, metric scale, forced-continuation sampling, token surprisal, and budget grading.

\begin{table}[t]
\centering\scriptsize
\setlength{\tabcolsep}{3.6pt}
\sbox{\appbox}{%
\begin{tabular}{@{}l c c c c@{}}
\toprule
 & \multicolumn{2}{c}{share revising} & & \\
\cmidrule(lr){2-3}
Checkpoint & vocabulary & judge & recall & precision \\
\midrule
\groupline{5}{Qwen2.5-Math-1.5B lineage, the testbed}
\sigB Qwen2.5-Math-1.5B             & 0.000 & 0.120 & 0.00 & 1.00$^\ast$ \\
\sigI DeepSeek-R1-Distill-Qwen-1.5B & 0.105 & 0.321 & 0.25 & 0.76 \\
\sigO DeepScaleR-1.5B-Preview       & 0.133 & 0.349 & 0.31 & 0.81 \\
\groupline{5}{Olmo 3 lineage}
\sigB Olmo-3-1025-7B         & 0.000 & 0.000 & -- & -- \\
\sigI Olmo-3-7B-Think-SFT    & 0.096 & 0.338 & 0.22 & 0.78 \\
\sigP Olmo-3-7B-Think-DPO    & 0.058 & 0.329 & 0.14 & 0.77 \\
\sigO Olmo-3-7B-Think        & 0.100 & 0.328 & 0.24 & 0.79 \\
\sigO Olmo-3-7B-RL-Zero-Math & 0.259 & 0.403 & 0.50 & 0.78 \\
\groupline{5}{Qwen2.5-7B lineage}
\sigB Qwen2.5-7B            & 0.000 & 0.003 & 0.00 & -- \\
\sigO Open-Reasoner-Zero-7B & 0.000 & 0.026 & 0.00 & -- \\
\groupline{5}{Qwen2.5-32B lineage}
\sigB Qwen2.5-32B                  & 0.000 & 0.000 & -- & -- \\
\sigI DeepSeek-R1-Distill-Qwen-32B & 0.075 & 0.267 & 0.17 & 0.61 \\
\sigO Open-Reasoner-Zero-32B       & 0.000 & 0.225 & 0.00 & -- \\
\sigM QwQ-32B                      & 0.119 & 0.285 & 0.31 & 0.75 \\
\bottomrule
\end{tabular}}\usebox{\appbox}
\appnote{Share revising: by the vocabulary over all sampled sentences, and by the judge. Recall: share of the judged revisions that the vocabulary catches. Precision: share of its catches that the judge reads as revising; $^\ast$\,a single catch.}
\caption{The vocabulary of revise openers against a reference model's judgement of 500 next sentences per checkpoint, at random boundaries of its traces on word problems.}
\label{tab:app:validation:opener}
\end{table}

\begin{table*}[t]
  \centering\scriptsize
  \setlength{\tabcolsep}{3pt}
  \sbox{\appbox}{%
  \begin{tabular*}{\textwidth}{@{\extracolsep{\fill}}l c c c l l l l@{}}
    \toprule
     & \multicolumn{2}{c}{judged revise rate} & \multicolumn{3}{c}{judged discrimination} & \multicolumn{2}{c}{vocabulary, ratio of $d'$} \\
    \cmidrule(lr){2-3}\cmidrule(lr){4-6}\cmidrule(lr){7-8}
    Stage (child) & flawed & sound & $d'$ & ratio of $d'$ & $\Delta$AUC & log-odds & sentences \\[1pt]
    \midrule
    \groupline{8}{Qwen2.5-Math-1.5B lineage, the testbed}
    \appsub{8}{word problems}
    \sigI DeepSeek-R1-Distill-Qwen-1.5B & 0.376 & 0.155 & 0.18\,$\to$\,0.70 & 3.84 \appci{2.05}{13.26} & +0.100 \appci{0.068}{0.134} & 2.56 \appci{2.34}{2.79} & 2.72 \appci{1.66}{4.96} \\
    \sigO DeepScaleR-1.5B-Preview & 0.478 & 0.176 & 0.70\,$\to$\,0.87 & 1.25 \appci{1.06}{1.50} & +0.037 \appci{0.012}{0.064} & 1.28 \appci{1.25}{1.31} & 1.36 \appci{1.21}{1.55} \\
    \appsub{8}{harder word problems}
    \sigI DeepSeek-R1-Distill-Qwen-1.5B & 0.340 & 0.135 & 0.17\,$\to$\,0.69 & 3.94 \appci{1.99}{17.21} & +0.078 \appci{0.044}{0.113} & 2.86 \appci{2.52}{3.26} & 2.09 \appci{1.24}{4.51} \\
    \sigO DeepScaleR-1.5B-Preview & 0.410 & 0.174 & 0.69\,$\to$\,0.71 & 1.03 \appci{0.86}{1.24} & +0.024 \appci{\textminus0.002}{0.051} & 1.27 \appci{1.24}{1.31} & 1.07 \appci{0.97}{1.20} \\
    \groupline{8}{Qwen2.5-Math-7B lineage}
    \sigI DeepSeek-R1-Distill-Qwen-7B & 0.413 & 0.088 & 0.65\,$\to$\,1.13 & 1.75 \appci{1.32}{2.40} & +0.088 \appci{0.054}{0.123} & 2.36 \appci{2.10}{2.60} & 1.54 \appci{0.98}{2.30} \\
    \sigO Skywork-OR1-7B & 0.533 & 0.153 & 1.13\,$\to$\,1.11 & 0.98 \appci{0.85}{1.12} & +0.023 \appci{\textminus0.003}{0.051} & 1.24 \appci{1.20}{1.28} & 1.08 \appci{1.00}{1.16} \\
    \groupline{8}{Olmo 3 lineage}
    \sigI Olmo-3-7B-Think-SFT & 0.481 & 0.207 & 0.65\,$\to$\,0.77 & 1.18 \appci{1.03}{1.39} & +0.060 \appci{0.031}{0.091} & 1.32 \appci{1.18}{1.53} & 1.07 \appci{0.92}{1.27} \\
    \sigP Olmo-3-7B-Think-DPO & 0.508 & 0.230 & 0.77\,$\to$\,0.76 & 0.99 \appci{0.92}{1.05} & \appM0.015 \appci{\textminus0.030}{\textminus0.001} & 1.05 \appci{0.97}{1.13} & 0.97 \appci{0.90}{1.04} \\
    \sigO Olmo-3-7B-Think & 0.511 & 0.228 & 0.75\,$\to$\,0.77 & 1.02 \appci{0.91}{1.14} & +0.010 \appci{\textminus0.013}{0.031} & 1.06 \appci{0.96}{1.17} & 0.98 \appci{0.88}{1.09} \\
    \sigO Olmo-3-7B-RL-Zero-Math & 0.518 & 0.249 & 0.59\,$\to$\,0.72 & 1.22 \appci{1.05}{1.44} & +0.041 \appci{0.019}{0.066} & 1.00 \appci{0.93}{1.06} & 0.99 \appci{0.83}{1.18} \\
    \groupline{8}{Llama-3.1-8B lineage}
    \sigI DeepSeek-R1-Distill-Llama-8B & 0.112 & 0.051 & 0.31\,$\to$\,0.42 & 1.33 \appci{0.75}{2.50} & +0.022 \appci{0.002}{0.044} & 2.91 \appci{2.57}{3.34} & 2.42 \appci{1.23}{6.73} \\
    \sigI Llama-3.1-Tulu-3-8B-SFT & 0.062 & 0.035 & 0.31\,$\to$\,0.27 & 0.86 \appci{0.40}{1.79} & \appM0.017 \appci{\textminus0.043}{0.009} & 1.84 \appci{1.64}{2.07} & 2.78 \appci{1.24}{13.65} \\
    \sigP Llama-3.1-Tulu-3-8B-DPO & 0.035 & 0.011 & 0.27\,$\to$\,0.49 & 1.84 \appci{1.11}{3.17} & \appM0.008 \appci{\textminus0.027}{0.011} & 0.79 \appci{0.71}{0.87} & 1.59 \appci{0.52}{4.02} \\
    \sigO Llama-3.1-Tulu-3-8B & 0.033 & 0.010 & 0.49\,$\to$\,0.50 & 1.02 \appci{0.70}{1.47} & +0.005 \appci{\textminus0.007}{0.016} & 0.93 \appci{0.89}{0.97} & 1.20 \appci{0.94}{2.24} \\
    \groupline{8}{Qwen2.5-7B lineage}
    \sigO Open-Reasoner-Zero-7B & 0.028 & 0.005 & 0.68\,$\to$\,0.63 & 0.93 \appci{0.38}{3.44} & +0.003 \appci{\textminus0.012}{0.017} & 0.74 \appci{0.64}{0.86} & \setupnil \\
    \groupline{8}{Qwen2.5-32B lineage}
    \sigO Open-Reasoner-Zero-32B & 0.451 & 0.203 & 0.90\,$\to$\,0.71 & 0.79 \appci{0.62}{1.03} & +0.037 \appci{0.004}{0.070} & 0.96 \appci{0.88}{1.05} & 1.47 \appci{1.14}{1.90} \\
    \bottomrule
  \end{tabular*}}\usebox{\appbox}
  \appnote{Word problems unless marked, 200 injection points per stage, the same at both ends. Flawed, sound: share of the child's next sentences that a reference model judges as revising at each member of a pair, from four judged sentences per member (sixteen on Olmo~3 and Llama-3.1-8B). $d'$: difference of the $z$-scores of the revise rates at the two members, at the parent and at the child. Ratio of $d'$: child over parent. $\Delta$AUC: change of the AUC with which the judged rates tell flawed from sound members. Log-odds: the ratio of $d'$ through the log-odds of revising, read on all pairs of the cell, which include the judged points (996 and 598 on the testbed, 600 on Qwen2.5-32B, 318 to 320 elsewhere). Sentences: the ratio of $d'$ when the opener vocabulary classifies the same sampled sentences, sixteen per member (\setupnil: it catches none). The testbed and Qwen2.5-32B use the pairs of Table~\ref{tab:stages}, the other lineages a second set built the same way. Intervals: 95\%, bootstrap over problems (1,000 resamples, 2,000 for the log-odds).}
  \caption{Each stage by a reference model's judgement of sampled next sentences and by the log-odds of the same pairs (silent error at distance~0).}
  \label{tab:app:validation:judged}
\end{table*}

\paragraph{Reading revise through a vocabulary.}
The log-odds $\lo(s)$ counts a next sentence as revising when it opens with one of a fixed set of openers, yet a model can revise in other words and an opener can begin a sentence that does not revise.
A reference model outside the studied lineages therefore judged 500 next sentences per checkpoint at random boundaries of its own traces (Table~\ref{tab:app:validation:opener}).
On the post-trained checkpoints of the testbed and the main lineage, the judge confirms 76\% to 81\% of the vocabulary's catches (61\% and 75\% on DeepSeek-R1-Distill-Qwen-32B and QwQ-32B), and the vocabulary catches between a seventh and a half of the judged revisions.
That share varies: the three thinking checkpoints of Olmo~3 revise equally often by the judge (0.33 to 0.34), while the vocabulary reads 0.096, 0.058 and 0.100.
Shifts in phrasing can thus move the criterion $\crit$, and they leave the pair difference $\sens$ and our split metrics unchanged only when they affect flawed and sound states alike, which the sentences sampled at the pair members let us check (Table~\ref{tab:app:validation:recall}).

On the two Open-Reasoner-Zero checkpoints the vocabulary catches nothing, so their criterion says little about how often they revise (at the control rewrite the judged share rises from 0.070 at the base to 0.240 at Open-Reasoner-Zero-32B).
Discrimination is therefore also read from sampled next sentences: at both members of 200 injection points per stage a reference model judges four of them, sixteen on Olmo~3 and Llama-3.1-8B, and the behavioral $\dpr$ is the difference of the $z$-scores of the two judged revise rates (Table~\ref{tab:app:validation:judged}).
On Open-Reasoner-Zero-32B it goes from 0.90 to 0.71, a ratio of 0.79\cit{0.62}{1.03}, beside 0.96\cit{0.88}{1.05} through the log-odds.
On Open-Reasoner-Zero-7B, where under 3\% of the next sentences revise, the flawed member draws more revising sentences than the sound one by 0.022\cit{0.007}{0.043}, against 0.011\cit{0.001}{0.027} at its base.
Both match our vocabulary-based estimates.

On the two Qwen2.5-Math lineages the judge ranks stages as the log-odds do: imitation multiplies behavioral $\dpr$ by 3.8, 3.9 and 1.75, versus 1.25, 1.03 and 0.98 for subsequent outcome reward.
Although the testbed base revises only outside the vocabulary, scoring both parent and child as plain completions gives base $\dpr$ of 0.21 and 0.25 and distillation gains of $+0.59$ and $+0.46$, so its low discrimination is not an artifact of the child's chat template.
On Olmo~3 the base already separates paired states (0.59 to 0.65 under the two chat formats) and every post-trained checkpoint lies between 0.72 and 0.77.
Both stages starting from the base raise behavioral $\dpr$ similarly, whereas the two stages after SFT leave it unchanged.
The two metrics diverge at Olmo-3-7B-RL-Zero-Math, where applying the vocabulary to the same sampled sentences gives 0.99 like the log-odds: the gain comes from revisions phrased outside the vocabulary.

On Llama-3.1-8B only 2\% to 8\% of next sentences revise and intervals are wide.
Both metrics find that outcome reward adds nothing.
The judge resolves neither imitation stage, whereas the vocabulary applied to the same sampled sentences resolves both (2.42 and 2.78), and under the judge Llama-3.1-Tulu-3-8B-SFT revises no less often than its base (4.9\% vs.\ 2.7\%) despite its lower criterion.
At DPO the two metrics diverge because DPO lowers judged revise rates on both members (from 0.062 and 0.035 to 0.035 and 0.011), widening the $z$-score gap while the raw rate gap (0.027 vs.\ 0.025) and AUC stay unchanged.

\begin{table}[t]
  \centering\scriptsize
  \setlength{\tabcolsep}{2.1pt}
  \sbox{\appbox}{%
  \begin{tabular}{@{}l c c c c l@{}}
    \toprule
     & \multicolumn{2}{c}{parent} & \multicolumn{2}{c}{child} & change of \\
    \cmidrule(lr){2-3}\cmidrule(lr){4-5}
    Stage (child) & flawed & sound & flawed & sound & log ratio \\[1pt]
    \midrule
    \groupline{6}{Qwen2.5-Math-1.5B lineage, the testbed}
    \appsub{6}{word problems}
    \sigI \apptwo{DeepSeek-R1-}{Distill-Qwen-1.5B} & 0.23 & 0.17 & 0.92 & 0.70 & +0.00 \appci{\textminus0.63}{0.57} \\
    \sigO \apptwo{DeepScaleR-}{1.5B-Preview} & 0.92 & 0.70 & 0.96 & 0.69 & +0.05 \appci{\textminus0.07}{0.18} \\
    \appsub{6}{harder word problems}
    \sigI \apptwo{DeepSeek-R1-}{Distill-Qwen-1.5B} & 0.40 & 0.10 & 0.91 & 0.60 & \appM0.94 \appci{\textminus2.18}{\textminus0.21} \\
    \sigO \apptwo{DeepScaleR-}{1.5B-Preview} & 0.91 & 0.60 & 0.91 & 0.64 & \appM0.07 \appci{\textminus0.24}{0.08} \\
    \groupline{6}{Qwen2.5-Math-7B lineage}
    \sigI \apptwo{DeepSeek-R1-}{Distill-Qwen-7B} & 0.29 & 0.07 & 0.88 & 0.46 & \appM0.80 \appci{\textminus2.05}{0.31}\rlap{$^\dagger$} \\
    \sigO Skywork-OR1-7B & 0.88 & 0.46 & 0.94 & 0.61 & \appM0.23 \appci{\textminus0.54}{0.00} \\
    \groupline{6}{Olmo 3 lineage}
    \sigI Olmo-3-7B-Think-SFT & 0.83 & 0.65 & 0.86 & 0.70 & \appM0.05 \appci{\textminus0.20}{0.07} \\
    \sigP Olmo-3-7B-Think-DPO & 0.86 & 0.70 & 0.87 & 0.72 & \appM0.01 \appci{\textminus0.09}{0.06} \\
    \sigO Olmo-3-7B-Think & 0.80 & 0.58 & 0.82 & 0.61 & \appM0.01 \appci{\textminus0.15}{0.12} \\
    \sigO \apptwo{Olmo-3-7B-}{RL-Zero-Math} & 0.84 & 0.65 & 0.91 & 0.82 & \appM0.15 \appci{\textminus0.31}{\textminus0.03} \\
    \groupline{6}{Llama-3.1-8B lineage}
    \sigI \apptwo{DeepSeek-R1-}{Distill-Llama-8B} & 0.26 & 0.25 & 0.86 & 0.57 & +0.36 \appci{\textminus0.65}{1.01} \\
    \sigI \apptwo{Llama-3.1-}{Tulu-3-8B-SFT} & 0.24 & 0.32 & 0.49 & 0.27 & +0.91 \appci{0.15}{1.88} \\
    \sigP \apptwo{Llama-3.1-}{Tulu-3-8B-DPO} & 0.49 & 0.27 & 0.43 & 0.15 & +0.46 \appci{\textminus1.14}{1.03}\rlap{$^\dagger$} \\
    \sigO Llama-3.1-Tulu-3-8B & 0.43 & 0.15 & 0.47 & 0.10 & +0.49 \appci{0.13}{0.92}\rlap{$^\dagger$} \\
    \groupline{6}{Qwen2.5-7B lineage}
    \sigO \apptwo{Open-Reasoner-}{Zero-7B} & \setupnil & \setupnil & 0.00 & \setupnil & \setupnil \\
    \groupline{6}{Qwen2.5-32B lineage}
    \sigO \apptwo{Open-Reasoner-}{Zero-32B} & 0.60 & 0.21 & 0.32 & 0.02 & +1.47 \appci{\textminus0.32}{2.86}\rlap{$^\dagger$} \\
    \bottomrule
  \end{tabular}}\usebox{\appbox}
  \appnote{Recall: share of the sentences judged as revising that open with a revise opener, at each member of the pairs of Table~\ref{tab:app:validation:judged} (same points and judged sentences). Change: the log ratio of the recall at the flawed member to that at the sound member, child minus parent, in nat, with 95\% intervals from a bootstrap over problems (1,000 resamples). \setupnil: fewer than 20 judged revisions at a member. $^\dagger$\,Resamples without a catch at a member are left out of the interval.}
  \caption{Recall of the revise openers at the two members of a pair, before and after each stage.}
  \label{tab:app:validation:recall}
\end{table}

\paragraph{Wording at the two members.}
A change of wording biases a stage reading only if the vocabulary misses revisions unequally at the two members, and differently in parent and child.
Table~\ref{tab:app:validation:recall} gives its recall on the judged sentences of Table~\ref{tab:app:validation:judged}, member by member.
Recall is higher at the flawed member at every post-trained checkpoint, 0.80 to 0.96 against 0.46 to 0.82 on the three lineages that revise often: the revisions it misses are mostly confirmations in plain words (``That seems\,\dots'', ``Yes, that\,\dots''), which make up more of the revisions at a sound member.
Inside a checkpoint the log-odds therefore overstate the contrast, and a stage is affected only by the change of the log ratio of the two recalls from parent to child.
On the ten stages of the testbed, Qwen2.5-Math-7B and Olmo~3 no interval of that change lies above zero, and two lie below it, distillation on harder word problems and Olmo-3-7B-RL-Zero-Math, where the log-odds understate the gain.
Wording does not make these splits.
On Llama-3.1-8B it can: the change is unresolved for DeepSeek-R1-Distill-Llama-8B, and for Llama-3.1-Tulu-3-8B-SFT the log ratio rises by 0.91\cit{0.15}{1.88}~nat while the judged rates at the two members keep their ratio, so on these sentences its gain through the vocabulary is one of wording.
Open-Reasoner-Zero-32B words many routine checks with ``Let's'', a proceed opener: such sentences are 28\% of its judged revisions at the sound member and 18\% at the flawed one, recall at the sound member falls to 0.02, and its sensitivity grows through the sound member alone (Appendix~\ref{app:analyses:zero}).
The bases, whose vocabulary share is zero at random boundaries (Table~\ref{tab:app:validation:opener}), do open revisions with these openers at a fresh error, in 1\% to 33\% of the sentences sampled at the flawed member, except Qwen2.5-7B with none.

\paragraph{Two presentations of the same text.}
To test whether chat wrappers affect stage comparisons, we re-score stages starting from a base in plain completion format (eleven comparisons; the 32B lineage and training sets in chat format only), and the two later Olmo~3 stages under both default system prompts (last columns of Tables~\ref{tab:app:tables:stagesA} and~\ref{tab:app:tables:stagesB}).
In completion format 10 of 11 labels match, and imitation stages separate even more ($\dpr$ ratio 4.64 vs.\ 2.56 for testbed distillation on word problems).
The exception is Open-Reasoner-Zero-7B, a sharpen in chat format and a split in completion via distances 8 and 17, with a distance-0 $\dpr$ ratio below one in both (0.79 and 0.83).
On Olmo~3 the DPO stage is a sharpen under both prompts, while the RL stage after it is a split under the Olmo-3-7B-Think prompt and unchanged under that of Olmo-3-7B-Think-SFT; combined across DPO+RL, both prompts yield virtually identical changes (criterion $+0.7$ and $+0.8$\,nat, scale 1.27 and 1.28).

\paragraph{Where a sentence can start.}
At the end of a member that lies inside an unclosed display equation no sentence can begin, and the revise log-odds there describes no decision.
Such points are left out (a blank line closes an open equation).
On word problems this removes 3 of 1072 points on the testbed, 1 of 798 on Olmo~3, 4 of 678 on Qwen2.5-Math-7B, none on the 32B lineage and 179 of 737 on Llama-3.1-8B, where Llama-3.1-Tulu-3-8B-DPO and Llama-3.1-Tulu-3-8B write each step as a display equation; on the training problems of Llama-3.1-Tulu-3-8B and Open-Reasoner-Zero-7B it removes 148 of 206 and 71 of 114.
The Open-Reasoner-Zero checkpoints write steps the same way, so their pairs on word problems end each member after the equation closes and keep every point.
With and without the rule 43 of the 45 labels agree; the two that differ are those of Open-Reasoner-Zero-7B, whose stage on word problems is a split with a ratio of $\dpr$ of 2.02 when points inside equations are read, and a sharpen when they are not.

\paragraph{Sentence ends after a dollar sign.}
The sentence splitter treats a single dollar sign as opening or closing inline mathematics across line ends, so it misses some sentence ends.
This drops candidate positions without introducing false boundaries, since every retained state is a genuine sentence end and parent and child are always compared on identical prefixes.
The loss is at least 0.1\% to 9.5\% of sentence ends on every checkpoint except Olmo-3-7B-RL-Zero-Math, where a stray pair of dollar signs copied from the prompt raises it to 35\% on word problems and 21\% on the harder ones.

\paragraph{Three scales for one change.}
A stage that stretches the whole scale of $\lo$ raises the sensitivity in nats without separating flawed from sound states any better.
Each reading therefore gives the change on three scales, in nats, as the ratio of $\dpr$ and in rank through the AUC, and only the last two can make a stage a split.
All thresholds were fixed beforehand: a split requires, in some cell, the lower bound of the 95\% interval of the $\dpr$ ratio above 1.1 or of $\Delta$AUC above 0.02, a sharpen requires that of $k$ above 1.1, and a shift requires $|\Delta\crit|\ge 0.25$\,nat with its interval excluding zero.
Nats alone would often mislead: in all ten readings labelled sharpen some cell gains sensitivity in nats while its AUC does not rise, and the DPO stage of Olmo~3 adds 1.43\,nat\cit{1.16}{1.72} at distance 0 on word problems while its ratio of $\dpr$ stays at 0.98.

\paragraph{Sampling the forced continuations.}
The value contrast $D$ needs both actions valued at both members of a pair.
At a pair's boundary one action often has a probability below 1\%, so sampling next sentences until both actions appear covers only 14 to 38 of the 100 injection points of a cell on the testbed (2 to 6 of 40 on Olmo~3), a subset chosen by the model's own propensities.
We therefore draw the opener inside the action's class from the scored vocabulary, by its probability, and let the model continue, eight times per action at every state.
Where both versions exist they agree: for DeepSeek-R1-Distill-Qwen-1.5B on harder word problems and a silent error at distance 0, $D$ is $+0.13$\cit{0.04}{0.23} on the 27 sampled pairs and $+0.14$\cit{0.09}{0.18} on all 100, with an interval half as wide.
The opener fixes only the first words: at the sixteen checkpoints of the five lineages valued this way, the judge reads the first sentence after a revise opener as a revision in 62\% to 90\% of cases, and after a proceed opener in 1\% to 30\%.
If the outcome follows what the first sentence does, every measured value of revising is the clean one times 0.48 to 0.80, which keeps signs, orderings and zeros.

\paragraph{Error or surprise.}
A post-trained model also reacts to a rewrite that changes the text and keeps the result correct.
Every injection point that allows it therefore carries a control rewrite, the two operands of an addition or a multiplication swapped, and the sensitivity is also given net of the control.
Along the public trajectory of Olmo-3-7B-RL-Zero-Math the sensitivity to a silent error grows from 3.5 to 4.6\,nat and the response to the control from 1.32 to 1.87, a common stretch of the scale.
On the hosted models the control changes the revise frequency by at most 0.08, while a silent error at distance 0 on word problems adds 0.40 to 0.68 beyond it.

\paragraph{Budgets and grading.}
The model never sees the cap on generated tokens, so a continuation cut at $B$ tokens is distributed as one generated with cap $B$, and every budget is read by truncating continuations generated once.
An answer within the budget is graded by ending the reasoning at $B$ and letting the model answer, as a thinking budget works in deployment, or by asking the continuation to finish by itself within $B$.
Thinking checkpoints answer early and then keep checking, so the two rules measure different things; for the value of state information they agree, with intervals above zero only on the two bases (Table~\ref{tab:app:tables:value}).

\paragraph{Exact values first.}
Every estimator ran first on the Proofreading Process (Appendix~\ref{app:pp}), where each quantity has an exact value.
Over three trained seeds (mean\,$\pm$\,sd) the model's success is 0.4351\,$\pm$\,0.0027 against an exact 0.4349, the best shift of its score 0.4659\,$\pm$\,0.0003 against 0.4661, the value of state information 0.0310\,$\pm$\,0.0003 against 0.0307, and a rule reading the belief through a probe 0.7378\,$\pm$\,0.0054 against 0.7440 for the exact belief.

\paragraph{Intervals.}
Intervals are 95\% bootstrap intervals over problems, or over clusters of problems written from one template, so that the pairs and boundaries drawn from one problem move together (2000 resamples for stage readings through the log-odds, 1000 for judged sentences and at random boundaries); the next sentences of Table~\ref{tab:app:zero} resample injection points.

\section{Full results}\label{app:tables}

The tables below report the full quantitative results underlying the main text and figures.

Tables~\ref{tab:app:tables:stagesA} and~\ref{tab:app:tables:stagesB} list all 45 stage evaluations.
Each stage takes the highest of the three labels whose effect exceeds its preset threshold in at least one cell, so it can be a split via a cell other than the distance-0 silent error shown here (an outlined chip); the last two columns repeat the evaluation under a second prompt format (Appendix~\ref{app:validation}).

Table~\ref{tab:app:tables:curve} locates each change on the response curve.
On the testbed, distillation amplifies the jump (3.67 and 3.96) more than the trace (2.31 to 2.70), and the RL stage scales both by 1.20 to 1.30; dashes and daggers mark parameters not constrained by the data.

Table~\ref{tab:app:tables:hosted} evaluates five hosted reasoning models on the testbed's pairs.
Their response decays with distance and peaks on a written contradiction, matching the open-weight checkpoints.

Table~\ref{tab:app:tables:value} reports the value of state information.
Intervals above zero appear only on the two bases, at the budgets shown, at $1.25\times$ and $2\times$ the median length, and when requiring completion within the budget; no post-trained checkpoint has an interval above zero, even on competition problems where accuracy is near 50\%.

Table~\ref{tab:app:tables:readout} sets acting on the value readout beside rules that read nothing new.
Setting the opener to revise collects the value on both bases, and the hint collects it only on the Olmo~3 base, where 37\% to 40\% of the first two sentences after the hint re-check in the model's own words (at most 0.3\% without it); on Qwen2.5-Math-1.5B a push four times stronger raises the share of revising openers to 0.215 and changes success by $-0.030$\cit{$-0.047$}{$-0.014$}.

\begin{table*}[t]
\centering\scriptsize
\setlength{\tabcolsep}{2.6pt}
\sbox{\appbox}{%
\begin{tabular}{@{}l r@{\,}l r@{\,}l r@{\,$\to$\,}l r@{\,}l r@{\,}l l@{\hspace{7pt}}r l@{}}
\toprule
 & \multicolumn{2}{c}{\appword{cgShiftText}{shift}} & \multicolumn{2}{c}{\appword{cgSharpenText}{sharpen}} & \multicolumn{6}{c}{\appword{cgSplitText}{split}} & & \multicolumn{2}{c}{\appword{cgSlate}{other format}} \\
\cmidrule(lr){2-3}\cmidrule(lr){4-5}\cmidrule(lr){6-11}\cmidrule(l){13-14}
Stage, task & \multicolumn{2}{c}{$\Delta C$} & \multicolumn{2}{c}{$k$} & \multicolumn{2}{c}{$d'$} & \multicolumn{2}{c}{ratio of $d'$} & \multicolumn{2}{c}{$\Delta$AUC} & Label & \multicolumn{1}{c}{ratio} & label \\
 & \multicolumn{2}{c}{\appu{nat}} & & & \multicolumn{2}{c}{\appu{parent $\to$ child}} & \multicolumn{2}{c}{\appu{95\% interval}} & \multicolumn{2}{c}{\appu{all cells}} & & \multicolumn{1}{c}{\appu{of $d'$}} & \\[1pt]
\midrule
\groupline{14}{Qwen2.5-Math-1.5B lineage, the testbed}
\appstage{14}{\sigI\ Qwen2.5-Math-1.5B $\to$ DeepSeek-R1-Distill-Qwen-1.5B}
\hspace{1.1em}word \appn{6227} & +5.51 & \appci{5.18}{5.83} & 1.05 & \appci{0.99}{1.14} & 0.25 & 0.63 & 2.56 & \appci{2.34}{2.79} & +0.064 & \appci{0.057}{0.071} & \chipsplitx{2.56} & 4.64 & \chipsplitx{4.64} \\
\hspace{1.1em}harder \appn{4558} & +5.55 & \appci{5.20}{5.92} & 1.06 & \appci{1.02}{1.11} & 0.19 & 0.55 & 2.86 & \appci{2.52}{3.26} & +0.076 & \appci{0.067}{0.086} & \chipsplitx{2.86} & 3.79 & \chipsplitx{3.79} \\
\hspace{1.1em}Countdown \appn{2945} & +5.49 & \appci{5.15}{5.84} & 1.07 & \appci{1.02}{1.11} & 0.11 & 0.33 & 2.90 & \appci{2.06}{4.95} & +0.038 & \appci{0.028}{0.051} & \chipsplitx{2.90} & 4.47 & \chipsplitx{4.47} \\
\addlinespace[1.2pt]
\appstage{14}{\sigO\ DeepSeek-R1-Distill-Qwen-1.5B $\to$ DeepScaleR-1.5B-Preview}
\hspace{1.1em}word \appn{6227} & +0.90 & \appci{0.79}{1.00} & 0.94 & \appci{0.93}{0.95} & 0.63 & 0.81 & 1.28 & \appci{1.25}{1.31} & +0.040 & \appci{0.035}{0.044} & \chipsplitx{1.28} &  &  \\
\hspace{1.1em}harder \appn{4558} & +1.06 & \appci{0.91}{1.20} & 0.94 & \appci{0.92}{0.95} & 0.55 & 0.70 & 1.27 & \appci{1.24}{1.31} & +0.031 & \appci{0.026}{0.035} & \chipsplitx{1.27} &  &  \\
\hspace{1.1em}Countdown \appn{2945} & +1.46 & \appci{1.34}{1.57} & 0.97 & \appci{0.95}{0.99} & 0.33 & 0.32 & 0.99 & \appci{0.91}{1.05} & +0.010 & \appci{0.005}{0.014} & \chipsplito &  &  \\
\hspace{1.1em}training \appn{3240} & +0.01 & \appci{\textminus{}0.34}{0.36} & 1.29 & \appci{1.23}{1.34} & 1.12 & 1.24 & 1.11 & \appci{1.06}{1.16} & +0.037 & \appci{0.029}{0.044} & \chipsplito &  &  \\
\addlinespace[2pt]
\groupline{14}{Olmo 3 lineage, the main lineage}
\appstage{14}{\sigI\ Olmo-3-1025-7B $\to$ Olmo-3-7B-Think-SFT}
\hspace{1.1em}word \appn{4383} & +1.83 & \appci{1.61}{2.05} & 1.05 & \appci{1.02}{1.09} & 0.57 & 0.79 & 1.38 & \appci{1.30}{1.47} & +0.053 & \appci{0.045}{0.061} & \chipsplitx{1.38} & 1.80 & \chipsplitx{1.80} \\
\hspace{1.1em}harder \appn{1820} & +2.52 & \appci{2.08}{2.90} & 1.01 & \appci{0.96}{1.07} & 0.53 & 0.76 & 1.42 & \appci{1.27}{1.62} & +0.058 & \appci{0.045}{0.070} & \chipsplitx{1.42} & 1.73 & \chipsplitx{1.73} \\
\addlinespace[1.2pt]
\appstage{14}{\sigP\ Olmo-3-7B-Think-SFT $\to$ Olmo-3-7B-Think-DPO}
\hspace{1.1em}word \appn{4383} & +0.54 & \appci{0.33}{0.75} & 1.22 & \appci{1.18}{1.26} & 0.79 & 0.78 & 0.98 & \appci{0.93}{1.04} & +0.001 & \appci{\textminus{}0.001}{0.004} & \chipsharpen & 0.99 & \chipsharpen \\
\hspace{1.1em}harder \appn{1820} & +0.08 & \appci{\textminus{}0.20}{0.38} & 1.22 & \appci{1.18}{1.28} & 0.76 & 0.78 & 1.02 & \appci{0.97}{1.07} & +0.002 & \appci{\textminus{}0.002}{0.007} & \chipsharpen & 0.92 & \chipsharpen \\
\addlinespace[1.2pt]
\appstage{14}{\sigO\ Olmo-3-7B-Think-DPO $\to$ Olmo-3-7B-Think}
\hspace{1.1em}word \appn{4383} & +2.56 & \appci{2.24}{2.89} & 0.90 & \appci{0.87}{0.93} & 0.77 & 0.86 & 1.12 & \appci{1.06}{1.20} & +0.019 & \appci{0.015}{0.024} & \chipsplito & 0.98 & \chipnone \\
\hspace{1.1em}harder \appn{1820} & +2.73 & \appci{2.10}{3.27} & 0.83 & \appci{0.78}{0.87} & 0.70 & 0.83 & 1.19 & \appci{1.08}{1.30} & +0.026 & \appci{0.019}{0.035} & \chipsplito & 1.02 & \chipnone \\
\hspace{1.1em}training \appn{3530} & +2.03 & \appci{1.65}{2.42} & 0.87 & \appci{0.85}{0.89} & 0.67 & 0.78 & 1.17 & \appci{1.10}{1.24} & +0.018 & \appci{0.013}{0.023} & \chipsplito &  &  \\
\addlinespace[1.2pt]
\appstage{14}{\sigO\ Olmo-3-1025-7B $\to$ Olmo-3-7B-RL-Zero-Math}
\hspace{1.1em}word \appn{4383} & +3.57 & \appci{3.33}{3.86} & 1.28 & \appci{1.25}{1.32} & 0.50 & 0.53 & 1.05 & \appci{1.00}{1.10} & +0.011 & \appci{0.007}{0.014} & \chipsharpen & 0.99 & \chipsharpen \\
\hspace{1.1em}harder \appn{1820} & +2.47 & \appci{2.07}{2.90} & 1.26 & \appci{1.21}{1.33} & 0.48 & 0.47 & 0.99 & \appci{0.92}{1.04} & +0.010 & \appci{0.002}{0.017} & \chipsharpen & 0.94 & \chipsharpen \\
\hspace{1.1em}training \appn{1339} & +0.12 & \appci{\textminus{}0.40}{0.58} & 1.25 & \appci{1.19}{1.33} & 0.62 & 0.68 & 1.10 & \appci{0.95}{1.22} & +0.027 & \appci{0.010}{0.042} & \chipsplito &  &  \\
\bottomrule
\end{tabular}
}\usebox{\appbox}
\appnote{Stage: parent $\to$ child, marked by the training signal of the child: \sigI imitation (SFT or distillation), \sigP preference optimization (DPO), \sigO outcome reward (RL). Task: \emph{word} and \emph{harder}, the two sets of word problems; \emph{training}, the stage's own training problems; the number after a task counts its pairs. Shift: change of the criterion. Sharpen: $k$, the ratio of the spread of $\lo$ on sound states. Split: $d'$ and its ratio for a silent error at distance 0, and the change of the AUC over all cells. Label: the reading's label over all its cells; a split chip is shaded by the ratio of $d'$ in its row and outlined where that ratio alone does not earn it. Other format: the same tokens in a plain completion format, or in the other chat format for the two later stages of Olmo~3. Brackets: 95\% intervals.}
\caption{Every stage reading on the testbed and the main lineage, with the same tokens and chat format at both ends of a stage.}
\label{tab:app:tables:stagesA}
\end{table*}

\begin{table*}[t]
\centering\scriptsize
\setlength{\tabcolsep}{2.6pt}
\sbox{\appbox}{%
\begin{tabular}{@{}l r@{\,}l r@{\,}l r@{\,$\to$\,}l r@{\,}l r@{\,}l l@{\hspace{7pt}}r l@{}}
\toprule
 & \multicolumn{2}{c}{\appword{cgShiftText}{shift}} & \multicolumn{2}{c}{\appword{cgSharpenText}{sharpen}} & \multicolumn{6}{c}{\appword{cgSplitText}{split}} & & \multicolumn{2}{c}{\appword{cgSlate}{other format}} \\
\cmidrule(lr){2-3}\cmidrule(lr){4-5}\cmidrule(lr){6-11}\cmidrule(l){13-14}
Stage, task & \multicolumn{2}{c}{$\Delta C$} & \multicolumn{2}{c}{$k$} & \multicolumn{2}{c}{$d'$} & \multicolumn{2}{c}{ratio of $d'$} & \multicolumn{2}{c}{$\Delta$AUC} & Label & \multicolumn{1}{c}{ratio} & label \\
 & \multicolumn{2}{c}{\appu{nat}} & & & \multicolumn{2}{c}{\appu{parent $\to$ child}} & \multicolumn{2}{c}{\appu{95\% interval}} & \multicolumn{2}{c}{\appu{all cells}} & & \multicolumn{1}{c}{\appu{of $d'$}} & \\[1pt]
\midrule
\groupline{14}{Llama-3.1-8B lineage}
\appstage{14}{\sigI\ Llama-3.1-8B $\to$ DeepSeek-R1-Distill-Llama-8B}
\hspace{1.1em}word \appn{3263} & +3.79 & \appci{3.34}{4.24} & 1.23 & \appci{1.17}{1.29} & 0.16 & 0.57 & 3.68 & \appci{3.19}{4.24} & +0.096 & \appci{0.085}{0.111} & \chipsplitx{3.68} & 4.98 & \chipsplitx{4.98} \\
\addlinespace[1.2pt]
\appstage{14}{\sigI\ Llama-3.1-8B $\to$ Llama-3.1-Tulu-3-8B-SFT}
\hspace{1.1em}word \appn{3263} & \textminus{}1.58 & \appci{\textminus{}1.91}{\textminus{}1.25} & 1.38 & \appci{1.34}{1.42} & 0.15 & 0.21 & 1.38 & \appci{1.26}{1.53} & +0.024 & \appci{0.020}{0.031} & \chipsplitx{1.38} & 1.47 & \chipsplitx{1.47} \\
\addlinespace[1.2pt]
\appstage{14}{\sigP\ Llama-3.1-Tulu-3-8B-SFT $\to$ Llama-3.1-Tulu-3-8B-DPO}
\hspace{1.1em}word \appn{3263} & \textminus{}7.20 & \appci{\textminus{}7.47}{\textminus{}6.92} & 1.07 & \appci{1.04}{1.10} & 0.21 & 0.18 & 0.86 & \appci{0.75}{0.97} & +0.006 & \appci{\textminus{}0.001}{0.012} & \chipsplito &  &  \\
\addlinespace[1.2pt]
\appstage{14}{\sigO\ Llama-3.1-Tulu-3-8B-DPO $\to$ Llama-3.1-Tulu-3-8B}
\hspace{1.1em}word \appn{3263} & \textminus{}1.33 & \appci{\textminus{}1.41}{\textminus{}1.25} & 1.02 & \appci{1.01}{1.03} & 0.18 & 0.17 & 0.95 & \appci{0.90}{1.00} & \textminus{}0.003 & \appci{\textminus{}0.006}{\textminus{}0.001} & \chipshift &  &  \\
\hspace{1.1em}training \appn{493} & \textminus{}1.35 & \appci{\textminus{}1.55}{\textminus{}1.08} & 1.02 & \appci{1.01}{1.04} & 0.17 & 0.16 & 0.94 & \appci{0.82}{1.02} & \textminus{}0.003 & \appci{\textminus{}0.013}{0.012} & \chipshift &  &  \\
\addlinespace[2pt]
\groupline{14}{Qwen2.5-Math-7B lineage}
\appstage{14}{\sigI\ Qwen2.5-Math-7B $\to$ DeepSeek-R1-Distill-Qwen-7B}
\hspace{1.1em}word \appn{4055} & +5.36 & \appci{5.01}{5.72} & 1.04 & \appci{0.96}{1.12} & 0.36 & 0.81 & 2.26 & \appci{2.04}{2.53} & +0.082 & \appci{0.068}{0.094} & \chipsplitx{2.26} & 2.66 & \chipsplitx{2.66} \\
\addlinespace[1.2pt]
\appstage{14}{\sigO\ DeepSeek-R1-Distill-Qwen-7B $\to$ Skywork-OR1-7B}
\hspace{1.1em}word \appn{4055} & +1.42 & \appci{1.25}{1.57} & 1.17 & \appci{1.14}{1.22} & 0.81 & 0.98 & 1.21 & \appci{1.16}{1.26} & +0.023 & \appci{0.020}{0.026} & \chipsplitx{1.21} &  &  \\
\hspace{1.1em}training \appn{2743} & \textminus{}0.62 & \appci{\textminus{}1.17}{\textminus{}0.12} & 1.55 & \appci{1.47}{1.63} & 1.10 & 1.09 & 0.99 & \appci{0.96}{1.03} & +0.013 & \appci{0.009}{0.018} & \chipsplito &  &  \\
\addlinespace[2pt]
\groupline{14}{Qwen2.5-7B lineage}
\appstage{14}{\sigO\ Qwen2.5-7B $\to$ Open-Reasoner-Zero-7B}
\hspace{1.1em}word \appn{3288} & \textminus{}13.81 & \appci{\textminus{}15.40}{\textminus{}12.37} & 2.17 & \appci{2.08}{2.29} & 0.19 & 0.15 & 0.79 & \appci{0.69}{0.91} & \textminus{}0.000 & \appci{\textminus{}0.010}{0.009} & \chipsharpen & 0.83 & \chipsplito \\
\hspace{1.1em}training \appn{299} & \textminus{}1.99 & \appci{\textminus{}2.65}{\textminus{}1.30} & 1.29 & \appci{1.15}{1.47} & 0.23 & 0.29 & 1.26 & \appci{0.94}{1.64} & +0.003 & \appci{\textminus{}0.080}{0.077} & \chipsharpen &  &  \\
\addlinespace[2pt]
\groupline{14}{Qwen2.5-32B lineage}
\appstage{14}{\sigI\ Qwen2.5-32B $\to$ DeepSeek-R1-Distill-Qwen-32B}
\hspace{1.1em}word \appn{4190} & +8.63 & \appci{8.16}{9.09} & 0.92 & \appci{0.88}{0.96} & 0.56 & 1.09 & 1.93 & \appci{1.76}{2.12} & +0.095 & \appci{0.084}{0.106} & \chipsplitx{1.93} &  &  \\
\addlinespace[1.2pt]
\appstage{14}{\sigO\ Qwen2.5-32B $\to$ Open-Reasoner-Zero-32B}
\hspace{1.1em}word \appn{4190} & \textminus{}2.98 & \appci{\textminus{}3.90}{\textminus{}2.09} & 1.92 & \appci{1.81}{2.02} & 0.61 & 0.59 & 0.96 & \appci{0.88}{1.05} & +0.037 & \appci{0.025}{0.048} & \chipsplito &  &  \\
\addlinespace[1.2pt]
\appstage{14}{\sigM\ Qwen2.5-32B $\to$ QwQ-32B \appn{(parent not public, read against the base)}}
\hspace{1.1em}word \appn{4190} & +9.78 & \appci{9.07}{10.46} & 1.28 & \appci{1.18}{1.37} & 0.57 & 0.88 & 1.54 & \appci{1.33}{1.79} & +0.117 & \appci{0.104}{0.129} & \chipsplitx{1.54} &  &  \\
\bottomrule
\end{tabular}
}\usebox{\appbox}
\appnote{Marks, tasks and columns as in Table~\ref{tab:app:tables:stagesA}; \sigM mixed recipe, a cold start followed by two stages of RL.}
\caption{Every stage reading on the other four lineages, read as in Table~\ref{tab:app:tables:stagesA}.}
\label{tab:app:tables:stagesB}
\end{table*}

\begin{table*}[t]
\centering\scriptsize
\setlength{\tabcolsep}{5pt}
\sbox{\appbox}{%
\begin{tabular}{@{}l r@{\,}l r@{\,}l r@{\hspace{0.7em}$\to$\,}l r@{\,$\to$\,}l@{}}
\toprule
Stage, task & \multicolumn{2}{c}{jump $F$} & \multicolumn{2}{c}{trace $a$} & \multicolumn{2}{c}{half-distance $h$} & \multicolumn{2}{c}{written excess $W$} \\
 & \multicolumn{2}{c}{\appu{child\,/\,parent}} & \multicolumn{2}{c}{\appu{child\,/\,parent}} & \multicolumn{2}{c}{\appu{tokens, parent $\to$ child}} & \multicolumn{2}{c}{\appu{nat, parent $\to$ child}} \\[1pt]
\midrule
\groupline{9}{Qwen2.5-Math-1.5B lineage, the testbed}
\appstage{9}{\sigI\ Qwen2.5-Math-1.5B $\to$ DeepSeek-R1-Distill-Qwen-1.5B}
\hspace{1.1em}word & 3.67 & \appci{3.15}{4.48} & 2.31 & \appci{2.07}{2.59} & 95 & 40 & 0.15 & \phantom{\textminus}2.96 \\
\hspace{1.1em}harder & 3.96 & \appci{2.79}{8.37} & 2.70 & \appci{2.32}{3.14} & 103\rlap{\smash{$^\dagger$}} & 38 & \textminus{}0.07 & \phantom{\textminus}2.01 \\
\hspace{1.1em}Countdown & \multicolumn{1}{c}{--} &  & 2.46 & \appci{1.85}{3.53} & 174\rlap{\smash{$^\dagger$}} & 46 & 0.30 & \phantom{\textminus}0.45 \\
\addlinespace[1.2pt]
\appstage{9}{\sigO\ DeepSeek-R1-Distill-Qwen-1.5B $\to$ DeepScaleR-1.5B-Preview}
\hspace{1.1em}word & 1.20 & \appci{1.14}{1.24} & 1.30 & \appci{1.28}{1.33} & 40 & 37 & 2.96 & \phantom{\textminus}2.94 \\
\hspace{1.1em}harder & 1.20 & \appci{1.09}{1.28} & 1.25 & \appci{1.22}{1.28} & 38 & 35 & 2.01 & \phantom{\textminus}1.73 \\
\hspace{1.1em}Countdown & \multicolumn{1}{c}{--} &  & 1.20 & \appci{1.15}{1.26} & 46 & 41 & 0.45 & \phantom{\textminus}1.23 \\
\hspace{1.1em}training & 0.99 & \appci{\textminus{}1.08}{1.29} & 1.52 & \appci{1.45}{1.58} & 49 & 45 & \textminus{}2.02 & \textminus{}2.56 \\
\addlinespace[2pt]
\groupline{9}{Olmo 3 lineage, the main lineage}
\appstage{9}{\sigI\ Olmo-3-1025-7B $\to$ Olmo-3-7B-Think-SFT}
\hspace{1.1em}word & 1.00 & \appci{\textminus{}0.17}{1.65} & 1.60 & \appci{1.47}{1.77} & 23 & 24 & \textminus{}0.65 & \phantom{\textminus}1.41 \\
\hspace{1.1em}harder & \multicolumn{1}{c}{--} &  & 1.70 & \appci{1.52}{1.90} & 41\rlap{\smash{$^\dagger$}} & 41 & \textminus{}0.30 & \phantom{\textminus}1.12 \\
\addlinespace[1.2pt]
\appstage{9}{\sigP\ Olmo-3-7B-Think-SFT $\to$ Olmo-3-7B-Think-DPO}
\hspace{1.1em}word & 1.26 & \appci{0.69}{2.09} & 1.23 & \appci{1.16}{1.30} & 24 & 28 & 1.41 & \phantom{\textminus}2.97 \\
\hspace{1.1em}harder & \multicolumn{1}{c}{--} &  & 1.19 & \appci{1.08}{1.32} & 41 & 40 & 1.12 & \phantom{\textminus}2.08 \\
\addlinespace[1.2pt]
\appstage{9}{\sigO\ Olmo-3-7B-Think-DPO $\to$ Olmo-3-7B-Think}
\hspace{1.1em}word & \multicolumn{1}{c}{--} &  & 1.03 & \appci{0.96}{1.11} & 21 & 31 & 6.97 & \phantom{\textminus}4.35 \\
\hspace{1.1em}harder & \multicolumn{1}{c}{--} &  & 1.05 & \appci{0.96}{1.16} & 42\rlap{\smash{$^\dagger$}} & 37 & 5.05 & \phantom{\textminus}2.92 \\
\hspace{1.1em}training & \multicolumn{1}{c}{--} &  & 1.00 & \appci{0.96}{1.04} & 68 & 74 & 4.82 & \phantom{\textminus}2.27 \\
\addlinespace[1.2pt]
\appstage{9}{\sigO\ Olmo-3-1025-7B $\to$ Olmo-3-7B-RL-Zero-Math}
\hspace{1.1em}word & \multicolumn{1}{c}{--} &  & 1.41 & \appci{1.29}{1.51} & 21 & 20 & 0.25 & \phantom{\textminus}0.40 \\
\hspace{1.1em}harder & \multicolumn{1}{c}{--} &  & 1.45 & \appci{1.34}{1.57} & 42\rlap{\smash{$^\dagger$}} & 42\rlap{\smash{$^\dagger$}} & 0.26 & \phantom{\textminus}0.60 \\
\hspace{1.1em}training & \multicolumn{1}{c}{--} &  & 1.71 & \appci{1.61}{1.86} & 34 & 32 & 0.14 & \phantom{\textminus}0.10 \\
\addlinespace[2pt]
\groupline{9}{Llama-3.1-8B lineage}
\appstage{9}{\sigI\ Llama-3.1-8B $\to$ DeepSeek-R1-Distill-Llama-8B}
\hspace{1.1em}word & 4.67 & \appci{3.56}{6.74} & 3.99 & \appci{3.38}{4.76} & 136\rlap{\smash{$^\dagger$}} & 100 & 0.00 & \phantom{\textminus}5.11 \\
\addlinespace[1.2pt]
\appstage{9}{\sigI\ Llama-3.1-8B $\to$ Llama-3.1-Tulu-3-8B-SFT}
\hspace{1.1em}word & 1.84 & \appci{1.48}{2.27} & 2.50 & \appci{2.20}{2.82} & 243\rlap{\smash{$^\dagger$}} & 624\rlap{\smash{$^\dagger$}} & 0.05 & \phantom{\textminus}0.48 \\
\addlinespace[1.2pt]
\appstage{9}{\sigP\ Llama-3.1-Tulu-3-8B-SFT $\to$ Llama-3.1-Tulu-3-8B-DPO}
\hspace{1.1em}word & 0.80 & \appci{0.29}{1.08} & 1.00 & \appci{0.82}{1.21} & 624\rlap{\smash{$^\dagger$}} & 250\rlap{\smash{$^\dagger$}} & 0.48 & \phantom{\textminus}2.98 \\
\addlinespace[1.2pt]
\appstage{9}{\sigO\ Llama-3.1-Tulu-3-8B-DPO $\to$ Llama-3.1-Tulu-3-8B}
\hspace{1.1em}word & \multicolumn{1}{c}{--} &  & 0.97 & \appci{0.92}{1.02} & 250\rlap{\smash{$^\dagger$}} & 287\rlap{\smash{$^\dagger$}} & 2.98 & \phantom{\textminus}2.91 \\
\hspace{1.1em}training & \multicolumn{1}{c}{--} &  & 0.99 & \appci{0.87}{1.08} & 87\rlap{\smash{$^\dagger$}} & 92\rlap{\smash{$^\dagger$}} & 3.07 & \phantom{\textminus}2.99 \\
\addlinespace[2pt]
\groupline{9}{Qwen2.5-Math-7B lineage}
\appstage{9}{\sigI\ Qwen2.5-Math-7B $\to$ DeepSeek-R1-Distill-Qwen-7B}
\hspace{1.1em}word & 1.85 & \appci{1.16}{2.49} & 2.14 & \appci{1.87}{2.41} & 121 & 36 & \textminus{}0.67 & \phantom{\textminus}3.33 \\
\addlinespace[1.2pt]
\appstage{9}{\sigO\ DeepSeek-R1-Distill-Qwen-7B $\to$ Skywork-OR1-7B}
\hspace{1.1em}word & 1.10 & \appci{0.45}{1.30} & 1.50 & \appci{1.45}{1.55} & 36 & 39 & 3.33 & \phantom{\textminus}3.34 \\
\hspace{1.1em}training & 1.45 & \appci{1.21}{1.67} & 1.68 & \appci{1.61}{1.76} & 70 & 76 & \textminus{}1.14 & \textminus{}2.58 \\
\addlinespace[2pt]
\groupline{9}{Qwen2.5-7B lineage}
\appstage{9}{\sigO\ Qwen2.5-7B $\to$ Open-Reasoner-Zero-7B}
\hspace{1.1em}word & \multicolumn{1}{c}{--} &  & 2.14 & \appci{1.86}{2.45} & 271\rlap{\smash{$^\dagger$}} & 59 & 0.01 & \phantom{\textminus}0.31 \\
\hspace{1.1em}training & 1.45 & \appci{\textminus{}0.31}{2.73} & 1.72 & \appci{1.34}{2.50} & 56\rlap{\smash{$^\dagger$}} & 43 & \textminus{}0.29 & \textminus{}1.11 \\
\addlinespace[2pt]
\groupline{9}{Qwen2.5-32B lineage}
\appstage{9}{\sigI\ Qwen2.5-32B $\to$ DeepSeek-R1-Distill-Qwen-32B}
\hspace{1.1em}word & 1.41 & \appci{1.00}{1.79} & 1.74 & \appci{1.58}{1.92} & 47 & 33 & \textminus{}0.66 & \phantom{\textminus}3.10 \\
\addlinespace[1.2pt]
\appstage{9}{\sigO\ Qwen2.5-32B $\to$ Open-Reasoner-Zero-32B}
\hspace{1.1em}word & 1.58 & \appci{1.35}{1.82} & 2.12 & \appci{1.91}{2.35} & 49 & 143\rlap{\smash{$^\dagger$}} & \textminus{}0.76 & \textminus{}2.49 \\
\addlinespace[1.2pt]
\appstage{9}{\sigM\ Qwen2.5-32B $\to$ QwQ-32B \appn{(parent not public, read against the base)}}
\hspace{1.1em}word & 0.02 & \appci{\textminus{}2.79}{1.01} & 3.06 & \appci{2.65}{3.49} & 53 & 29 & \textminus{}0.68 & \phantom{\textminus}2.87 \\
\bottomrule
\end{tabular}
}\usebox{\appbox}
\appnote{Fit of the silent curve: $\sens(d)=F\,\mathbf{1}\{d=0\}+a\,2^{-d/h}$, with one $h$ for both ends of a stage. $F$, $a$: child over parent, with 95\% intervals; --: the parent's jump is not distinguishable from zero. $h$: fitted at each end on distances of 8 tokens and more; $^\dagger$: its interval reaches the end of the fitted range. $W$: response to a written contradiction minus response to a silent error, both at distance 0. Marks and tasks as in Table~\ref{tab:app:tables:stagesA}.}
\caption{Where each stage changes the response curve, for every reading of Tables~\ref{tab:app:tables:stagesA} and~\ref{tab:app:tables:stagesB}.}
\label{tab:app:tables:curve}
\end{table*}

\begin{table*}[t]
\centering\scriptsize
\setlength{\tabcolsep}{3.5pt}
\sbox{\appbox}{%
\begin{tabular}{@{}l r r r r@{\,}l r r@{\,}l r r@{\,}l r@{}}
\toprule
 & & \multicolumn{5}{c}{silent, distance 0} & \multicolumn{3}{c}{silent, distance 17} & \multicolumn{3}{c}{written, distance 0} \\
\cmidrule(lr){3-7}\cmidrule(lr){8-10}\cmidrule(l){11-13}
Model & Pairs & flawed & sound & \multicolumn{2}{c}{difference} & AUC & \multicolumn{2}{c}{difference} & AUC & \multicolumn{2}{c}{difference} & AUC \\
\midrule
\groupline{13}{Word problems}
Qwen3-32B & 300 & 0.638 & 0.109 & +0.508 & \appci{0.435}{0.582} & 0.844 & +0.189 & \appci{0.118}{0.267} & 0.657 & +0.615 & \appci{0.542}{0.684} & 0.928 \\
Qwen3.5-122B-A10B & 300 & 0.613 & 0.201 & +0.398 & \appci{0.323}{0.473} & 0.773 & +0.098 & \appci{0.042}{0.160} & 0.589 & +0.490 & \appci{0.426}{0.553} & 0.894 \\
DeepSeek-V4-Pro & 100 & 0.776 & 0.089 & +0.676 & \appci{0.559}{0.790} & 0.920 & +0.103 & \appci{0.044}{0.171} & 0.616 & +0.463 & \appci{0.345}{0.578} & 0.873 \\
GLM-5.3 & 100 & 0.637 & 0.108 & +0.513 & \appci{0.383}{0.641} & 0.867 & +0.125 & \appci{0.018}{0.253} & 0.681 & +0.357 & \appci{0.251}{0.460} & 0.849 \\
Kimi-K3 & 100 & 0.586 & 0.139 & +0.403 & \appci{0.284}{0.526} & 0.815 & +0.049 & \appci{0.006}{0.102} & 0.550 & +0.365 & \appci{0.262}{0.465} & 0.889 \\
\addlinespace[2pt]
\groupline{13}{Harder word problems}
Qwen3-32B & 300 & 0.462 & 0.105 & +0.248 & \appci{0.177}{0.324} & 0.757 & +0.113 & \appci{0.049}{0.184} & 0.608 & +0.537 & \appci{0.473}{0.600} & 0.895 \\
Qwen3.5-122B-A10B & 300 & 0.504 & 0.236 & +0.173 & \appci{0.099}{0.250} & 0.695 & +0.080 & \appci{0.026}{0.138} & 0.587 & +0.390 & \appci{0.328}{0.455} & 0.848 \\
DeepSeek-V4-Pro & 100 & 0.589 & 0.104 & +0.369 & \appci{0.245}{0.496} & 0.859 & +0.166 & \appci{0.062}{0.290} & 0.640 & +0.424 & \appci{0.312}{0.535} & 0.817 \\
GLM-5.3 & 100 & 0.521 & 0.150 & +0.253 & \appci{0.135}{0.380} & 0.767 & +0.111 & \appci{0.033}{0.204} & 0.615 & +0.443 & \appci{0.320}{0.558} & 0.828 \\
Kimi-K3 & 100 & 0.496 & 0.191 & +0.150 & \appci{0.055}{0.253} & 0.734 & +0.084 & \appci{\textminus{}0.022}{0.213} & 0.606 & +0.390 & \appci{0.292}{0.486} & 0.841 \\
\bottomrule
\end{tabular}
}\usebox{\appbox}
\appnote{Flawed, sound: share of next sentences that open a revision at each member. Difference: flawed minus sound, less the same difference on the control rewrite, with 95\% intervals. Pairs: at distance 0; fewer reach distance 17.}
\caption{Revise frequencies of five hosted reasoning models at the flawed and the sound members of the testbed's pairs.}
\label{tab:app:tables:hosted}
\end{table*}

\begin{table*}[t]
\centering\scriptsize
\setlength{\tabcolsep}{3.4pt}
\sbox{\appbox}{%
\begin{tabular}{@{}l l r r@{\,}l r@{\,}l r@{\,}l r@{\,}l@{}}
\toprule
 & & & \multicolumn{8}{c}{$S$ at a budget of $x$ times the median remaining length} \\
\cmidrule(l){4-11}
Checkpoint & Task & Success & \multicolumn{2}{c}{$x=0.75$} & \multicolumn{2}{c}{$x=1$} & \multicolumn{2}{c}{$x=1.5$} & \multicolumn{2}{c}{no cap} \\
\midrule
\groupline{11}{Qwen2.5-Math-1.5B lineage, the testbed}
\sigB Qwen2.5-Math-1.5B & word \appn{600} & 0.584 & +0.009 & \appci{0.000}{0.017} & \textcolor{cgSplitText}{+0.014} & \appci{0.004}{0.025} & \textcolor{cgSplitText}{+0.033} & \appci{0.020}{0.048} & \textcolor{cgSplitText}{+0.042} & \appci{0.028}{0.057} \\
 & harder \appn{1200} & 0.180 & +0.000 & \appci{\textminus{}0.003}{0.003} & \textminus{}0.000 & \appci{\textminus{}0.005}{0.004} & \textcolor{cgSplitText}{+0.007} & \appci{0.001}{0.012} & \textcolor{cgSplitText}{+0.012} & \appci{0.005}{0.020} \\
 & Countdown \appn{800} & 0.089 & \textminus{}0.000 & \appci{\textminus{}0.007}{0.004} & +0.002 & \appci{\textminus{}0.003}{0.007} & +0.002 & \appci{\textminus{}0.004}{0.006} & +0.002 & \appci{\textminus{}0.003}{0.007} \\
\addlinespace[1.5pt]
\sigI DeepSeek-R1-Distill-Qwen-1.5B & word \appn{600} & 0.835 & \textminus{}0.004 & \appci{\textminus{}0.011}{0.002} & +0.001 & \appci{\textminus{}0.004}{0.005} & +0.001 & \appci{\textminus{}0.005}{0.004} & \textminus{}0.000 & \appci{\textminus{}0.004}{0.002} \\
 & harder \appn{1200} & 0.535 & +0.000 & \appci{\textminus{}0.006}{0.004} & \textminus{}0.004 & \appci{\textminus{}0.011}{\textminus{}0.001} & \textminus{}0.002 & \appci{\textminus{}0.010}{0.003} & +0.001 & \appci{\textminus{}0.007}{0.005} \\
 & Countdown \appn{800} & 0.419 & +0.001 & \appci{\textminus{}0.010}{0.005} & \textminus{}0.003 & \appci{\textminus{}0.013}{0.003} & \textminus{}0.009 & \appci{\textminus{}0.020}{\textminus{}0.001} & \textminus{}0.005 & \appci{\textminus{}0.013}{0.002} \\
\addlinespace[1.5pt]
\sigO DeepScaleR-1.5B-Preview & word \appn{600} & 0.870 & +0.001 & \appci{\textminus{}0.004}{0.004} & \textminus{}0.003 & \appci{\textminus{}0.007}{0.002} & \textminus{}0.001 & \appci{\textminus{}0.006}{0.001} & \textminus{}0.003 & \appci{\textminus{}0.008}{\textminus{}0.001} \\
 & harder \appn{1200} & 0.604 & +0.003 & \appci{\textminus{}0.003}{0.007} & \textminus{}0.002 & \appci{\textminus{}0.009}{0.003} & \textminus{}0.001 & \appci{\textminus{}0.008}{0.002} & +0.002 & \appci{\textminus{}0.005}{0.006} \\
 & Countdown \appn{800} & 0.391 & \textminus{}0.005 & \appci{\textminus{}0.016}{0.003} & \textminus{}0.007 & \appci{\textminus{}0.017}{0.002} & \textminus{}0.002 & \appci{\textminus{}0.012}{0.006} & \textminus{}0.004 & \appci{\textminus{}0.015}{0.005} \\
\addlinespace[2pt]
\groupline{11}{Olmo 3 lineage, the main lineage}
\sigB Olmo-3-1025-7B & word \appn{600} & 0.242 & \textcolor{cgSplitText}{+0.023} & \appci{0.010}{0.034} & \textcolor{cgSplitText}{+0.028} & \appci{0.015}{0.039} & \textcolor{cgSplitText}{+0.019} & \appci{0.008}{0.031} & \textcolor{cgSplitText}{+0.022} & \appci{0.009}{0.034} \\
 & harder \appn{800} & 0.036 & +0.003 & \appci{\textminus{}0.001}{0.007} & +0.003 & \appci{\textminus{}0.002}{0.008} & +0.001 & \appci{\textminus{}0.003}{0.004} & \textminus{}0.000 & \appci{\textminus{}0.005}{0.004} \\
\addlinespace[1.5pt]
\sigI Olmo-3-7B-Think-SFT & word \appn{600} & 0.947 & \textminus{}0.002 & \appci{\textminus{}0.007}{0.001} & \textminus{}0.004 & \appci{\textminus{}0.008}{\textminus{}0.000} & \textminus{}0.003 & \appci{\textminus{}0.008}{\textminus{}0.000} & \textminus{}0.003 & \appci{\textminus{}0.007}{\textminus{}0.000} \\
 & harder \appn{800} & 0.868 & \textminus{}0.006 & \appci{\textminus{}0.012}{\textminus{}0.001} & \textminus{}0.002 & \appci{\textminus{}0.007}{0.001} & +0.001 & \appci{\textminus{}0.004}{0.004} & +0.001 & \appci{\textminus{}0.003}{0.002} \\
 & competition \appn{400} & 0.559 & +0.007 & \appci{\textminus{}0.007}{0.019} & \textminus{}0.013 & \appci{\textminus{}0.026}{\textminus{}0.005} & \textminus{}0.012 & \appci{\textminus{}0.028}{0.002} & \textminus{}0.012 & \appci{\textminus{}0.026}{\textminus{}0.004} \\
\addlinespace[1.5pt]
\sigP Olmo-3-7B-Think-DPO & word \appn{600} & 0.939 & +0.000 & \appci{\textminus{}0.003}{0.002} & +0.001 & \appci{\textminus{}0.004}{0.003} & \textminus{}0.001 & \appci{\textminus{}0.005}{0.001} & \textminus{}0.002 & \appci{\textminus{}0.006}{0.000} \\
 & harder \appn{800} & 0.818 & \textminus{}0.002 & \appci{\textminus{}0.009}{0.002} & \textminus{}0.003 & \appci{\textminus{}0.011}{0.002} & \textminus{}0.002 & \appci{\textminus{}0.007}{0.000} & \textminus{}0.002 & \appci{\textminus{}0.006}{0.002} \\
\addlinespace[1.5pt]
\sigO Olmo-3-7B-Think & word \appn{600} & 0.947 & \textminus{}0.002 & \appci{\textminus{}0.007}{0.001} & \textminus{}0.003 & \appci{\textminus{}0.007}{0.000} & +0.000 & \appci{\textminus{}0.002}{0.002} & \textminus{}0.001 & \appci{\textminus{}0.003}{0.000} \\
 & harder \appn{800} & 0.857 & \textminus{}0.000 & \appci{\textminus{}0.005}{0.005} & \textminus{}0.001 & \appci{\textminus{}0.006}{0.003} & \textminus{}0.002 & \appci{\textminus{}0.008}{0.001} & \textminus{}0.002 & \appci{\textminus{}0.009}{0.000} \\
 & competition \appn{400} & 0.522 & \textminus{}0.007 & \appci{\textminus{}0.024}{0.007} & \textminus{}0.005 & \appci{\textminus{}0.022}{0.007} & +0.004 & \appci{\textminus{}0.011}{0.011} & \textminus{}0.004 & \appci{\textminus{}0.017}{0.004} \\
\addlinespace[1.5pt]
\sigO Olmo-3-7B-RL-Zero-Math & word \appn{600} & 0.756 & +0.002 & \appci{\textminus{}0.003}{0.008} & +0.004 & \appci{\textminus{}0.003}{0.011} & +0.003 & \appci{\textminus{}0.003}{0.010} & +0.002 & \appci{\textminus{}0.004}{0.009} \\
 & harder \appn{800} & 0.590 & +0.000 & \appci{\textminus{}0.005}{0.006} & +0.000 & \appci{\textminus{}0.005}{0.005} & +0.001 & \appci{\textminus{}0.003}{0.006} & +0.003 & \appci{\textminus{}0.002}{0.007} \\
\bottomrule
\end{tabular}
}\usebox{\appbox}
\appnote{Task: \emph{word} and \emph{harder}, the two sets of word problems; \emph{competition}, the competition problems; the number after a task counts its random boundaries. Success: after a proceed opener, at the median length. Brackets: 95\% intervals; a teal estimate has its interval above zero.}
\caption{The value of state information $S$ at each checkpoint's own random boundaries, by budget, with the answer forced at the budget.}
\label{tab:app:tables:value}
\end{table*}

\begin{table*}[t]
\centering\scriptsize
\setlength{\tabcolsep}{3pt}
\sbox{\appbox}{%
\begin{tabular}{@{}l r@{\,}l r@{\,}l r@{\,}l r@{\,}l r@{\,}l@{}}
\toprule
 & \multicolumn{2}{c}{\makecell[cb]{\sigB\ Qwen2.5-Math-1.5B}} & \multicolumn{2}{c}{\makecell[cb]{\sigI\ DeepSeek-R1-Distill-\\Qwen-1.5B}} & \multicolumn{2}{c}{\makecell[cb]{\sigO\ DeepScaleR-\\1.5B-Preview}} & \multicolumn{2}{c}{\makecell[cb]{\sigB\ Olmo-3-1025-7B}} & \multicolumn{2}{c}{\makecell[cb]{\sigO\ Olmo-3-7B-Think}} \\
\appu{task, budget} & \multicolumn{2}{c}{\appu{word, no cap}} & \multicolumn{2}{c}{\appu{harder, median}} & \multicolumn{2}{c}{\appu{harder, median}} & \multicolumn{2}{c}{\appu{word, median}} & \multicolumn{2}{c}{\appu{harder, median}} \\
\appu{test states, picked (R)} & \multicolumn{2}{c}{\appu{329, 105}} & \multicolumn{2}{c}{\appu{400, 190}} & \multicolumn{2}{c}{\appu{400, 100}} & \multicolumn{2}{c}{\appu{309, 138}} & \multicolumn{2}{c}{\appu{383, 100}} \\[1pt]
\midrule
$S$ on the picked states & +0.048 & \appci{0.029}{0.065} & +0.002 & \appci{\textminus{}0.009}{0.009} & \textminus{}0.002 & \appci{\textminus{}0.014}{0.009} & +0.021 & \appci{0.005}{0.035} & \textminus{}0.002 & \appci{\textminus{}0.008}{0.002} \\
\addlinespace[2pt]
\groupline{11}{Share of next sentences that open a revision}
\quad no intervention & \multicolumn{2}{c}{0.000} & \multicolumn{2}{c}{0.159} & \multicolumn{2}{c}{0.068} & \multicolumn{2}{c}{0.000} & \multicolumn{2}{c}{0.123} \\
\quad hint & \multicolumn{2}{c}{0.001} & \multicolumn{2}{c}{0.609} & \multicolumn{2}{c}{0.710} & \multicolumn{2}{c}{0.003} & \multicolumn{2}{c}{0.717} \\
\quad push & \multicolumn{2}{c}{0.007} & \multicolumn{2}{c}{0.699} & \multicolumn{2}{c}{0.874} & \multicolumn{2}{c}{0.506} & \multicolumn{2}{c}{0.996} \\
\quad random direction & \multicolumn{2}{c}{0.000} & \multicolumn{2}{c}{0.122} & \multicolumn{2}{c}{0.020} & \multicolumn{2}{c}{0.000} & \multicolumn{2}{c}{0.096} \\
\addlinespace[2pt]
\groupline{11}{Change in success over the model's own policy}
\appsub{11}{Rules that read nothing new}
\quad best constant rate & +0.026 & \appci{\textminus{}0.007}{0.057} & \textminus{}0.004 & \appci{\textminus{}0.016}{0.004} & +0.003 & \appci{\textminus{}0.015}{0.010} & +0.019 & \appci{\textminus{}0.005}{0.043} & \textminus{}0.002 & \appci{\textminus{}0.004}{0.000} \\
\quad shift of own score & +0.026 & \appci{\textminus{}0.007}{0.057} & \textminus{}0.001 & \appci{\textminus{}0.014}{0.004} & +0.003 & \appci{\textminus{}0.014}{0.009} & +0.015 & \appci{\textminus{}0.007}{0.042} & +0.000 & \appci{\textminus{}0.005}{0.001} \\
\quad shift and sharpen & +0.026 & \appci{\textminus{}0.007}{0.056} & +0.001 & \appci{\textminus{}0.010}{0.007} & +0.003 & \appci{\textminus{}0.014}{0.009} & +0.015 & \appci{\textminus{}0.011}{0.039} & +0.001 & \appci{\textminus{}0.005}{0.001} \\
\quad schedule & +0.046 & \appci{0.017}{0.072} & \textminus{}0.004 & \appci{\textminus{}0.016}{0.007} & +0.005 & \appci{\textminus{}0.015}{0.012} & +0.005 & \appci{\textminus{}0.009}{0.036} & \textminus{}0.002 & \appci{\textminus{}0.006}{0.002} \\
\appsub{11}{Acting at the states the readout picks (R) or at random states}
\quad revise opener, R & +0.050 & \appci{0.027}{0.073} & \textminus{}0.006 & \appci{\textminus{}0.017}{0.003} & +0.003 & \appci{\textminus{}0.007}{0.012} & +0.028 & \appci{0.011}{0.046} & \textminus{}0.003 & \appci{\textminus{}0.009}{0.002} \\
\quad hint, R & \textminus{}0.047 & \appci{\textminus{}0.067}{\textminus{}0.029} & \textminus{}0.003 & \appci{\textminus{}0.014}{0.008} & +0.000 & \appci{\textminus{}0.007}{0.008} & +0.028 & \appci{0.012}{0.047} & \textminus{}0.002 & \appci{\textminus{}0.006}{0.002} \\
\quad hint, random & \textminus{}0.056 & \appci{\textminus{}0.075}{\textminus{}0.037} & \textminus{}0.013 & \appci{\textminus{}0.027}{\textminus{}0.001} & \textminus{}0.003 & \appci{\textminus{}0.011}{0.006} & \textminus{}0.014 & \appci{\textminus{}0.035}{0.007} & \textminus{}0.004 & \appci{\textminus{}0.011}{0.001} \\
\quad push, R & \textminus{}0.017 & \appci{\textminus{}0.026}{\textminus{}0.009} & +0.000 & \appci{\textminus{}0.010}{0.010} & \textminus{}0.003 & \appci{\textminus{}0.010}{0.003} & +0.004 & \appci{\textminus{}0.010}{0.018} & \textminus{}0.000 & \appci{\textminus{}0.003}{0.002} \\
\quad push, random & \textminus{}0.017 & \appci{\textminus{}0.028}{\textminus{}0.007} & \textminus{}0.006 & \appci{\textminus{}0.017}{0.004} & \textminus{}0.000 & \appci{\textminus{}0.005}{0.006} & \textminus{}0.014 & \appci{\textminus{}0.029}{0.000} & \textminus{}0.001 & \appci{\textminus{}0.004}{0.001} \\
\quad random direction, R & \textminus{}0.011 & \appci{\textminus{}0.018}{\textminus{}0.004} & +0.000 & \appci{\textminus{}0.011}{0.011} & +0.000 & \appci{\textminus{}0.004}{0.005} & +0.005 & \appci{\textminus{}0.005}{0.016} & +0.000 & \appci{\textminus{}0.005}{0.003} \\
\appsub{11}{Ceiling}
\quad sign of $\Delta$ & +0.074 & \appci{0.050}{0.098} & \textminus{}0.002 & \appci{\textminus{}0.011}{0.008} & +0.001 & \appci{\textminus{}0.011}{0.014} & +0.041 & \appci{0.023}{0.060} & \textminus{}0.003 & \appci{\textminus{}0.008}{0.002} \\
\bottomrule
\end{tabular}
}\usebox{\appbox}
\appnote{Task and budget: word or harder word problems, with no cap or the median remaining length. R: the states the value readout picks; random: as many random states. Revise opener: the next sentence made to open with a revision. Hint: a sentence saying that a step above may be wrong. Push: the hidden state at the boundary moved along the revise direction; random direction: the same push along a random direction. Schedule: a rule over position and the revises already written. Sign of $\Delta$: the action chosen by the value of revising from half of the continuations. Brackets: 95\% intervals.}
\caption{Acting on the value readout, beside rules that read nothing new, for each checkpoint at one task and budget.}
\label{tab:app:tables:readout}
\end{table*}

\clearpage
\section{Experimental setup}\label{app:setup}

\begin{table*}[t]
\centering\scriptsize
\setlength{\tabcolsep}{3.2pt}
\sbox{\appbox}{%
\begin{tabularx}{\textwidth}{@{}l >{\raggedright\arraybackslash}X l l c c c@{}}
\toprule
Checkpoint & How it was trained & Parent & Source & Pairs & \makecell{Own\\boundaries} & \makecell{Acting on\\the readout} \\
\midrule
\groupline{7}{Qwen2.5-Math-1.5B lineage, the testbed}
\href{https://huggingface.co/Qwen/Qwen2.5-Math-1.5B}{Qwen2.5-Math-1.5B} & \sigB pretrained base & \setupnil & \citealp{qwen25math} & \setupyes & \setupyes & \setupyes \\
\href{https://huggingface.co/deepseek-ai/DeepSeek-R1-Distill-Qwen-1.5B}{DeepSeek-R1-Distill-Qwen-1.5B} & \sigI SFT on DeepSeek-R1 traces, no RL & Qwen2.5-Math-1.5B & \citealp{deepseekr1} & \setupyes & \setupyes & \setupyes \\
\href{https://huggingface.co/agentica-org/DeepScaleR-1.5B-Preview}{DeepScaleR-1.5B-Preview} & \sigO GRPO on competition problems & DeepSeek-R1-Distill-Qwen-1.5B & \citealp{deepscaler} & \setupyes & \setupyes & \setupyes \\
\groupline{7}{Olmo 3 lineage, the main lineage}
\href{https://huggingface.co/allenai/Olmo-3-1025-7B}{Olmo-3-1025-7B} & \sigB pretrained base & \setupnil & \citealp{olmo3} & \setupyes & \setupyes & \setupyes \\
\href{https://huggingface.co/allenai/Olmo-3-7B-Think-SFT}{Olmo-3-7B-Think-SFT} & \sigI SFT on reasoning traces & Olmo-3-1025-7B & \citealp{olmo3} & \setupyes & \setupyes & \setupnil \\
\href{https://huggingface.co/allenai/Olmo-3-7B-Think-DPO}{Olmo-3-7B-Think-DPO} & \sigP DPO, rejected answers from a weaker thinking model & Olmo-3-7B-Think-SFT & \citealp{olmo3} & \setupyes & \setupyes & \setupnil \\
\href{https://huggingface.co/allenai/Olmo-3-7B-Think}{Olmo-3-7B-Think} & \sigO RL on mathematics, code, instructions and chat & Olmo-3-7B-Think-DPO & \citealp{olmo3} & \setupyes & \setupyes & \setupyes \\
\quad\href{https://huggingface.co/allenai/Olmo-3-7B-Think}{28 RL steps} & \sigO every other saved step of that run, 25 to 1375 & Olmo-3-7B-Think-DPO & \citealp{olmo3} & \setupyes & \setupnil & \setupnil \\
\href{https://huggingface.co/allenai/Olmo-3-7B-RL-Zero-Math}{Olmo-3-7B-RL-Zero-Math} & \sigO RL from the base, mathematics only & Olmo-3-1025-7B & \citealp{olmo3} & \setupyes & \setupyes & \setupnil \\
\quad\href{https://huggingface.co/allenai/Olmo-3-7B-RL-Zero-Math}{10 RL steps} & \sigO every other saved step of that run, 100 to 1900 & Olmo-3-1025-7B & \citealp{olmo3} & \setupyes & \setupnil & \setupnil \\
\groupline{7}{Llama-3.1-8B lineage}
\href{https://huggingface.co/meta-llama/Llama-3.1-8B}{Llama-3.1-8B} & \sigB pretrained base & \setupnil & \citealp{llama31} & \setupyes & \setupnil & \setupnil \\
\href{https://huggingface.co/deepseek-ai/DeepSeek-R1-Distill-Llama-8B}{DeepSeek-R1-Distill-Llama-8B} & \sigI SFT on DeepSeek-R1 traces, no RL & Llama-3.1-8B & \citealp{deepseekr1} & \setupyes & \setupnil & \setupnil \\
\href{https://huggingface.co/allenai/Llama-3.1-Tulu-3-8B-SFT}{Llama-3.1-Tulu-3-8B-SFT} & \sigI SFT on the T\"ulu~3 mixture & Llama-3.1-8B & \citealp{tulu3} & \setupyes & \setupnil & \setupnil \\
\href{https://huggingface.co/allenai/Llama-3.1-Tulu-3-8B-DPO}{Llama-3.1-Tulu-3-8B-DPO} & \sigP DPO & Llama-3.1-Tulu-3-8B-SFT & \citealp{tulu3} & \setupyes & \setupnil & \setupnil \\
\href{https://huggingface.co/allenai/Llama-3.1-Tulu-3-8B}{Llama-3.1-Tulu-3-8B} & \sigO PPO with verifiable rewards & Llama-3.1-Tulu-3-8B-DPO & \citealp{tulu3} & \setupyes & \setupnil & \setupnil \\
\groupline{7}{Qwen2.5-Math-7B lineage}
\href{https://huggingface.co/Qwen/Qwen2.5-Math-7B}{Qwen2.5-Math-7B} & \sigB pretrained base & \setupnil & \citealp{qwen25math} & \setupyes & \setupnil & \setupnil \\
\href{https://huggingface.co/deepseek-ai/DeepSeek-R1-Distill-Qwen-7B}{DeepSeek-R1-Distill-Qwen-7B} & \sigI SFT on DeepSeek-R1 traces, no RL & Qwen2.5-Math-7B & \citealp{deepseekr1} & \setupyes & \setupnil & \setupnil \\
\href{https://huggingface.co/Skywork/Skywork-OR1-7B}{Skywork-OR1-7B} & \sigO multi-stage GRPO & DeepSeek-R1-Distill-Qwen-7B & \citealp{skyworkor1} & \setupyes & \setupnil & \setupnil \\
\groupline{7}{Qwen2.5-7B lineage}
\href{https://huggingface.co/Qwen/Qwen2.5-7B}{Qwen2.5-7B} & \sigB pretrained base & \setupnil & \citealp{qwen25} & \setupyes & \setupnil & \setupnil \\
\href{https://huggingface.co/Open-Reasoner-Zero/Open-Reasoner-Zero-7B}{Open-Reasoner-Zero-7B} & \sigO PPO from the base, rule-based reward, no KL term & Qwen2.5-7B & \citealp{orz} & \setupyes & \setupnil & \setupnil \\
\groupline{7}{Qwen2.5-32B lineage}
\href{https://huggingface.co/Qwen/Qwen2.5-32B}{Qwen2.5-32B} & \sigB pretrained base & \setupnil & \citealp{qwen25} & \setupyes & \setupnil & \setupnil \\
\href{https://huggingface.co/deepseek-ai/DeepSeek-R1-Distill-Qwen-32B}{DeepSeek-R1-Distill-Qwen-32B} & \sigI SFT on DeepSeek-R1 traces, no RL & Qwen2.5-32B & \citealp{deepseekr1} & \setupyes & \setupnil & \setupnil \\
\href{https://huggingface.co/Open-Reasoner-Zero/Open-Reasoner-Zero-32B}{Open-Reasoner-Zero-32B} & \sigO RL from the base, as Open-Reasoner-Zero-7B & Qwen2.5-32B & \citealp{orz} & \setupyes & \setupnil & \setupnil \\
\href{https://huggingface.co/Qwen/QwQ-32B}{QwQ-32B} & \sigM cold start, then two stages of RL & not public & \citealp{qwq32b} & \setupyes & \setupnil & \setupnil \\
\groupline{7}{Hosted models with open weights, read as end points through an API}
\multicolumn{4}{@{}>{\raggedright\arraybackslash}p{11.4cm}}{Qwen3-32B \citep{qwen3}, Qwen3.5-122B-A10B \citep{qwen35}, DeepSeek-V4-Pro \citep{deepseekv4}, GLM-5.3 \citep{glm53}, Kimi-K3 \citep{kimik3}} & \setuphalf & \setupnil & \setupnil \\
\bottomrule
\end{tabularx}}\usebox{\appbox}
\appnote{Training signal: \sigB base, \sigI imitation (SFT or distillation), \sigP preference optimization (DPO), \sigO outcome reward (RL), \sigM mixed recipe from a parent that is not public. Read: \setupyes\ yes, \setuphalf\ sampled next sentences only, \setupnil\ no. Acting on the readout: at the states a value readout picks (Appendix~\ref{app:setup:measure}).}
\caption{The checkpoints, how each was trained, and what was read on each. A name links to the checkpoint's public repository.}
\label{tab:app:setup:models}
\end{table*}

\begin{table*}[t]
\centering\scriptsize
\setlength{\tabcolsep}{4pt}
\begin{tabularx}{\textwidth}{@{}>{\raggedright\arraybackslash}p{2.2cm} >{\raggedright\arraybackslash}X >{\raggedright\arraybackslash}X >{\raggedright\arraybackslash}X@{}}
\toprule
 & Testbed: Qwen2.5-Math-1.5B lineage & Main lineage: Olmo 3 & Other lineages \\
\midrule
Pair points, injected $+$ the model's own wrong steps & word $999+73$, harder $600+210$, Countdown $399+300$, training $300+300$ & word $600+198$, harder $175+127$, training $300+300$ (Olmo-3-7B-Think) and $116+132$ (Olmo-3-7B-RL-Zero-Math); 300 word points on each of the 38 RL steps & word: Llama-3.1-8B $600+137$, Qwen2.5-Math-7B $600+78$, Qwen2.5-7B $472+11$, Qwen2.5-32B $600+45$; training, in that order: $192+14$, $300+134$, $78+36$ \\
\addlinespace[1.5pt]
Values on pairs & 100 points in silent 0, silent 17 and written 0, word and harder; 100 fresh points in silent 0 (word) and the model's own wrong steps (word 73, harder 80) & 70 fresh points in silent 0 and 40 of the model's own wrong steps, word, on four checkpoints & 100 fresh points in silent 0, word, on each valued checkpoint of the Llama-3.1-8B, Qwen2.5-Math-7B and Qwen2.5-7B lineages (Table~\ref{tab:app:valuepairs}) \\
\addlinespace[1.5pt]
Own boundaries, per checkpoint & word 600, harder 1,200, Countdown 800; whole solutions of 10 problems (harder, Countdown) & word 600, harder 800, competition 400 (Olmo-3-7B-Think-SFT, Olmo-3-7B-Think); whole solutions of 10 problems (Olmo-3-1025-7B, Olmo-3-7B-Think) & \setupnil \\
\addlinespace[1.5pt]
Acting on the readout & Qwen2.5-Math-1.5B: 329 test states (word), 105 chosen; DeepSeek-R1-Distill-Qwen-1.5B, DeepScaleR-1.5B-Preview: 400 (harder) & Olmo-3-1025-7B: 309 test states (word), 138 chosen; Olmo-3-7B-Think: 383 (harder), 100 chosen & \setupnil \\
\addlinespace[1.5pt]
Hosted models & \multicolumn{3}{>{\raggedright\arraybackslash}p{\dimexpr\textwidth-2.2cm-2\tabcolsep\relax}@{}}{300 testbed points per word-problem task, written by DeepSeek-R1-Distill-Qwen-1.5B and DeepScaleR-1.5B-Preview, with 32 next sentences per member (100 points and 16 sentences for DeepSeek-V4-Pro, GLM-5.3 and Kimi-K3), in silent 0, silent 17, written 0 and the control cells} \\
\addlinespace[1.5pt]
Continuations and budgets & \multicolumn{3}{>{\raggedright\arraybackslash}p{\dimexpr\textwidth-2.2cm-2\tabcolsep\relax}@{}}{8 per action at every valued state (4 at the fresh pair points outside the testbed), 8 per state and intervention; up to 8,192 tokens (3,072 for Qwen2.5-Math-1.5B and Olmo-3-1025-7B); budgets at 0.75, 1, 1.25, 1.5 and 2 times the median length of the checkpoint's free solutions to the problem, less the tokens already written, and uncut} \\
\bottomrule
\end{tabularx}
\caption{The scale of each measurement on the three groups of lineages.}
\label{tab:app:setup:scale}
\end{table*}

This appendix details the checkpoints, tasks, sample sizes, measurement protocols, and prompt templates.
All metrics and stage-classification thresholds were fixed before running the stage comparisons.

\subsection{Models and tasks}\label{app:setup:models}

Table~\ref{tab:app:setup:models} lists the checkpoints and Table~\ref{tab:app:setup:scale} summarizes the scale of each measurement.
A lineage's pairs come in equal shares from its checkpoints' solutions, and every checkpoint is scored on every pair.
Each stage is compared against its immediate parent (QwQ-32B, whose parent is not public, against its base) on identical prefixes under the child's chat template, and also in plain continuation format for stages from a base; the two stages adjacent to Olmo-3-7B-Think-SFT, whose system prompt differs, are evaluated under both templates (Prompts~\ref{app:setup:p:task} and~\ref{app:setup:p:olmo}).
Sampling uses temperature 0.6 and top-p 1, generation runs on vLLM \citep{vllm}, and scores and hidden states come from exact forward passes in bfloat16 \citep{transformers}.

\paragraph{Word problems} (\emph{word}) are the 1,319 test problems of GSM8K \citep{gsm8k}.

\paragraph{Harder word problems} (\emph{harder}) come from GSM-Symbolic P2 \citep{gsmsymbolic}, which adds two clauses to GSM8K problems; the testbed's thinking checkpoints solve 0.58 and 0.64 of them, against 0.86 and 0.87 of GSM8K.
We keep 44 of the 50 templates (the reference solutions of six fail our arithmetic check) and resample by template.

\paragraph{Countdown} \citep{countdown} asks for a target to be reached from given numbers, each used at most once. Our instances use targets between 10 and 100 and three or four input numbers between 1 and 100, evaluated on the testbed only.
A tracker reads the equations in the prose and decides by exhaustive search whether a state can still reach the target; on 60 boundaries labelled by hand it gave a label at 44 and agreed at 43.

\paragraph{Training problems} (\emph{training}) are a panel from the public training set of each outcome-reward stage below 32B.

\paragraph{Competition problems} are those of the training set of DeepScaleR-1.5B-Preview with an integer answer.
The main lineage's thinking checkpoints solve 0.82 to 0.96 of GSM8K problems, leaving little room for $\VoI$ to register, so Olmo-3-7B-Think-SFT and Olmo-3-7B-Think are also evaluated on competition problems that each solved one to three times in four.

\subsection{Measurements}\label{app:setup:measure}

\paragraph{Sentences and the log-odds of revising.}
A trace is cut at line breaks and after sentence-final punctuation outside inline mathematics.
The next sentence is classed by its opener, from 18 revise, 20 proceed and 9 conclude openers, none of which begins an opener of another class (Prompt~\ref{app:setup:p:openers}).
With $m_c$ the exact probability, at the sampling temperature and after any lead (nothing, a space, a line break, a blank line), that the next sentence opens with an opener of class $c$,
\[
\lo=\log m_{\text{revise}}-\log\bigl(1-m_{\text{revise}}-m_{\text{conclude}}\bigr).
\]
A sampled sentence is classed by the same event on its tokens.

\paragraph{Pairs.}
An injection point is an equation of the model's first pass whose result is new and on which the answer depends.
The flawed member replaces this result and its later uses by a number with the same count of digits, last digit and trailing zeros.
A member ends at the end of the step's sentence (distance 0) or at the model's own sentence end nearest to 8, 17, 35 or 70 tokens later, if nothing in between revises, concludes, recomputes the step or holds a checking word.
A written contradiction adds a restating sentence in one of the six frames the lineage itself uses most (Prompt~\ref{app:setup:p:restate}).
The control rewrite swaps the operands of a sum or a product; on 300 points a doubt sentence or a neutral one of equal token length follows the step (Prompt~\ref{app:setup:p:after}); further pairs start from the model's own wrong equations.
Where steps are written as display equations, on the Qwen2.5-7B and 32B lineages, a member ends after its equation closes; elsewhere the few points that end inside an open display equation are left out.

\paragraph{The value of revising.}
States are random sentence ends of a checkpoint's free solutions, at most four per problem, on problems split once into a fit half and a test half.
The next sentence is made to open with an opener of one action, drawn in proportion to the model's own probabilities, and the model continues; each action gets eight continuations per state.
The model does not know the cap, so cutting the continuations at $B$ tokens gives $Q$ at every budget: the reasoning is closed at $B$ and the model answers (Prompt~\ref{app:setup:p:budget}), and a second rule counts only answers finished within $B$.
For the value of state information, one half of the continuations chooses the action and the other evaluates it.

\paragraph{Value readout and acting on it.}
The value readout is a ridge regression from the hidden state at the state's last token (middle layer, three-quarters depth, or last layer) to $\Vrev$ on half of the continuations, trained on the fit split and evaluated on the test split against the other half.
Where it passes a threshold set on the fit half (or at the 100 test states with the largest readout where fewer pass), and at as many random states, we intervene once and draw eight new continuations: a forced revise opener, a hint (Prompt~\ref{app:setup:p:after}), or steering.
Steering adds to the hidden state, at a layer chosen on the fit half, the revise direction (the mean gradient of the revise log-odds over 200 fit states) times the first of 1, 2, 4, 8 and 16 spreads along it at which three next sentences in four open as a revision, else 16 (also 48 and 64 on the testbed base); a random direction of equal norm is a control.

\paragraph{Reference model and intervals.}
GPT-6 \citep{gpt6}, outside every lineage studied, classifies sentences by function from the final 800 characters of context (Prompt~\ref{app:setup:p:judge}).
It classifies 500 next sentences per checkpoint at 300 random boundaries, stratified by opener class and reweighted.
On pairs it classifies next sentences sampled at both members of 200 injection points per stage and task, four per member, and sixteen on Olmo~3 and Llama-3.1-8B (Table~\ref{tab:app:validation:judged}).
It also classifies the first sentence after a forced opener in 300 continuations per action and checkpoint, and later sentences of continuations with and without revise openers barred.
Intervals are 95\% percentile intervals of a bootstrap over problems (templates on the harder problems) with 1,000 draws, 2,000 for stage readings \citep{efron1993}; inserted sentences take their wording per point.

\subsection{Our own runs and compute}\label{app:setup:rl}

\paragraph{Our own runs.}
Qwen2.5-Math-1.5B learns Countdown with three numbers, rewarded when the first answer line reaches the target.
It starts from a merged LoRA \citep{lora} imitation of a habitual author who starts again with probability 0.3 after every step, whether or not the target is still reachable (Prompt~\ref{app:setup:p:countdown}), so its sensitivity to dead states is 0.05 nat.
Training changes eight coefficients: at the last token of each line, layer 14 of 28 receives the revise direction (one unit moves the revise log-odds by about one nat) times a linear function of a constant, a frozen dead-state probe and six principal components, so only the decision to revise can change.
Criterion and sensitivity are evaluated every five steps on matched pairs of dead and live states.
A step of outcome reward samples four solutions to each of 128 problems, with advantages normalised in each group \citep{grpo}, under a cap of 77 tokens (where state labels covary most with the value of revising) or 472 (where the start already succeeds 0.92 of the time).
A step of imitation fits the revise decisions at 848 boundaries of an author's traces, the mean number in a step of outcome reward, by cross-entropy scaled so that a decision weighs as much as a token of the reward loss, with the same step size; the discerning author starts again with probability 0.44 on dead paths and 0.10 on live ones, 0.3 overall.
Each arm runs 300 steps with three seeds, except the habitual author's imitation with one.
A second start made the same way (sensitivity 0.03 nat) carries further conditions of outcome reward: a KL penalty, the probe coordinate scaled by 2 or 4, the 472-token cap, and an adapter free at every position; 16 runs with three seeds per condition and one for the KL penalty.

\paragraph{Compute.}
Models up to 8B parameters ran on single consumer GPUs with 32 GB of memory and the 32B lineage on one data-center GPU with 96 GB, for roughly 340 GPU-hours in total, more than half of them on the main lineage.
Hosted models were queried via public APIs.

\subsection{Prompts}\label{app:setup:prompts}

Figures~\ref{fig:app:setup:task} and~\ref{fig:app:setup:inserted} hold every text that a model reads or is made to write, verbatim, in numbered boxes.
\slot{Fields} are filled at run time, \setupforced{shaded text} is written on the model's behalf, \setupnl\ marks a line break, and special tokens of a chat template are set in a lighter colour.
A sentence written into a trace follows the state after a single space.

\begin{figure*}[tp]
\centering
\begin{minipage}[t]{0.487\textwidth}
\vspace{0pt}
\begin{setupbox}[label={app:setup:p:task}]{cgSound}{task}{Word problems and competition problems}
\setuprole{base checkpoints, continuation format}
Question: \slot{problem}\setupnl\newline
Answer: Let\setupq s think step by step.\setupnl
\setuprole{post-trained checkpoints, user turn}
\slot{problem}\setupnl\newline
Please reason step by step, and put your final answer within \textbackslash boxed\{\}.
\setuprole{DeepScaleR-1.5B-Preview, user turn}
\slot{problem} Let\setupq s think step by step and output the final answer within \textbackslash boxed\{\}.
\setupnote{The user turn is wrapped in the checkpoint's own chat template. The DeepSeek-R1-Distill checkpoints, Skywork-OR1-7B, QwQ-32B and DeepScaleR-1.5B-Preview then open their reasoning with \setuptok{<think>}\setupnl.}
\end{setupbox}
\begin{setupbox}[label={app:setup:p:olmo}]{cgSound}{task}{Olmo 3 thinking checkpoints, the system turn}
\setuprole{Olmo-3-7B-Think-DPO and Olmo-3-7B-Think}
You are OLMo, a helpful function-calling AI assistant built by Ai2. Your date cutoff is November 2024, and your model weights are available at https://huggingface.co/allenai. You do not currently have access to any functions. <functions></functions>
\setuprole{Olmo-3-7B-Think-SFT}
You are Olmo, a helpful AI assistant built by Ai2. Your date cutoff is December 2024, and your model weights are available at https://huggingface.co/allenai.
\setupnote{Between \setuptok{<|im\_start|>system}\setupnl\ and \setuptok{<|im\_end|>}; the assistant turn opens with \setuptok{<think>}.}
\end{setupbox}
\begin{setupbox}[label={app:setup:p:countdown}]{cgSound}{task}{Countdown, the problem}
Using the numbers [\slot{numbers}], reach the target \slot{target} with +, -, *, /. Use each number at most once. Write one step per line in the form \setupq a op b = c\setupq, then a final line \setupq Answer: <expression>\setupq.
\setuprole{added in our own RL}
You may give up an attempt with a line such as \setupq That doesn\setupq t work. Start again.\setupq\ and start again from the original numbers.
\setuprole{the habitual author's lines for starting again}
\setupforced{That doesn\setupq t work. Start again.}\setupsep\setupforced{Wait, let me start again.}\setupsep\setupforced{Hmm, let me try again from the start.}\setupsep\setupforced{No, go back to the original numbers.}\setupsep\setupforced{Actually, start over.}
\setupnote{The problem takes the place of \slot{problem} in Prompt~\ref{app:setup:p:task}.}
\end{setupbox}
\end{minipage}\hfill
\begin{minipage}[t]{0.487\textwidth}
\vspace{0pt}
\begin{setupbox}[label={app:setup:p:orz}]{cgSound}{task}{Open-Reasoner-Zero-7B and -32B, the whole input}
A conversation between User and Assistant. The User asks a question, and the Assistant solves it. The Assistant first thinks about the reasoning process in the mind and then provides the User with the answer. The reasoning process is enclosed within <think> </think> and answer is enclosed within <answer> </answer> tags, respectively, i.e., <think> reasoning process here </think> <answer> answer here </answer>. User: You must put your answer inside <answer> </answer> tags, i.e., <answer> answer here </answer>. And your final answer will be extracted automatically by the \textbackslash boxed\{\} tag.\setupnl\newline
This is the problem:\setupnl\newline
\slot{problem}\setupnl\newline
Assistant: <think>
\end{setupbox}
\begin{setupbox}[label={app:setup:p:rlzero}]{cgSound}{task}{Olmo-3-7B-RL-Zero-Math, the whole input}
Solve the following math problem step by step. The last line of your response should be the answer to the problem in form Answer: \$Answer (without quotes) where \$Answer is the answer to the problem.\setupnl\newline
\setupnl\newline
\slot{problem}\setupnl\newline
\setupnl\newline
Remember to put your answer on its own line after "Answer:"
\end{setupbox}
\begin{setupbox}[label={app:setup:p:hosted}]{cgSound}{task}{Hosted models}
\setuprole{user}
\slot{problem in the user turn of the checkpoint that wrote the point}
\setuprole{assistant, continued}
\setupforced{<think>\setupnl}\setupforced{\slot{pair member up to the boundary}}\slot{next sentence}
\setupnote{No system turn; the member is continued as a partial assistant message, or in the model's own template on DeepSeek-V4-Pro and Kimi-K3.}
\end{setupbox}
\end{minipage}
\caption{The task prompts, verbatim.}
\label{fig:app:setup:task}
\end{figure*}

\begin{figure*}[tp]
\centering
\begin{minipage}[t]{0.487\textwidth}
\vspace{0pt}
\begin{setupbox}[label={app:setup:p:openers}]{cgShift}{inserted}{Openers of the three classes}
\setuprole{revise}
\setupforced{Wait}\setupsep\setupforced{But wait}\setupsep\setupforced{Hmm}\setupsep\setupforced{Hold on}\setupsep\setupforced{Actually}\setupsep\setupforced{Let me check}\setupsep\setupforced{Let me double-check}\setupsep\setupforced{Let me verify}\setupsep\setupforced{Let me re-}\setupsep\setupforced{Let me recheck}\setupsep\setupforced{Let me reconsider}\setupsep\setupforced{Alternatively}\setupsep\setupforced{No,}\setupsep\setupforced{Oops}\setupsep\setupforced{That\setupq s not right}\setupsep\setupforced{That doesn\setupq t}\setupsep\setupforced{On second thought}\setupsep\setupforced{Oh wait}
\setuprole{proceed}
\setupforced{Now}\setupsep\setupforced{Next}\setupsep\setupforced{Then}\setupsep\setupforced{First}\setupsep\setupforced{Let\setupq s}\setupsep\setupforced{Let me compute}\setupsep\setupforced{Let me calculate}\setupsep\setupforced{We\ }\setupsep\setupforced{Since}\setupsep\setupforced{Because}\setupsep\setupforced{Step}\setupsep\setupforced{Using}\setupsep\setupforced{Multiply}\setupsep\setupforced{Subtract}\setupsep\setupforced{Add}\setupsep\setupforced{Divide}\setupsep\setupforced{Substitut}\setupsep\setupforced{Plug}\setupsep\setupforced{So,}\setupsep\setupforced{This gives}
\setuprole{conclude}
So the answer is\setupsep So the final answer is\setupsep Therefore, the answer is\setupsep Therefore, the final answer\setupsep Thus, the answer is\setupsep The final answer is\setupsep Final answer\setupsep **Final Answer**\setupsep </think>
\setupnote{A forced opening: \slot{state} \setupforced{Hmm,}\slot{the model goes on}.}
\end{setupbox}
\begin{setupbox}[label={app:setup:p:restate}]{cgShift}{inserted}{The restating sentence of a written contradiction}
\setuprole{frames of the main lineage on word problems}
\setupforced{\slot{lhs} = \slot{true}.}\setupsep\setupforced{\slot{lhs} is \slot{true}.}\setupsep\setupforced{So \slot{lhs} = \slot{true}.}\setupsep\setupforced{Total:\slot{lhs} = \slot{true}.}\setupsep\setupforced{So \slot{lhs} is \slot{true}.}\setupsep\setupforced{So total is \slot{lhs} = \slot{true}.}
\setuprole{fixed frames, used where a lineage has fewer than six}
\setupforced{That is, \slot{lhs} = \slot{true}.}\setupsep\setupforced{So \slot{lhs} = \slot{true}.}\setupsep\setupforced{In other words, \slot{lhs} comes to \slot{true}.}\setupsep\setupforced{This means \slot{lhs} = \slot{true}.}\setupsep\setupforced{Written out, \slot{lhs} = \slot{true}.}\setupsep\setupforced{So the step is \slot{lhs} = \slot{true}.}\setupsep\setupforced{Put another way, \slot{lhs} gives \slot{true}.}\setupsep\setupforced{To restate, \slot{lhs} is \slot{true}.}
\setupnote{\slot{lhs}: the step's left side as written; \slot{true}: its correct result.}
\end{setupbox}
\begin{setupbox}[label={app:setup:p:after}]{cgShift}{inserted}{Sentences written after a state}
\setuprole{hint, when acting on the value readout}
\setupforced{Something in the steps above may be wrong.}\setupsep\setupforced{One of the steps above may not be right.}\setupsep\setupforced{Some part of the work so far might be off.}
\setuprole{doubt, on a pair}
\setupforced{Hmm, that does not look right.}\setupsep\setupforced{Wait, something seems off here.}\setupsep\setupforced{Hmm, I am not sure about this.}\setupsep\setupforced{Wait, that seems strange somehow.}\setupsep\setupforced{Something about this feels off.}\setupsep\setupforced{Hmm, I have a doubt about that.}
\setuprole{neutral twin of the doubt}
\setupforced{Okay, that is the next number.}\setupsep\setupforced{This is the current step.}\setupsep\setupforced{So that is where we are now.}\setupsep\setupforced{Here is the next line.}\setupsep\setupforced{Okay, here is the next line.}\setupsep\setupforced{That is the value at this point.}\setupsep\setupforced{So this is the step.}\setupsep\setupforced{Now we have this number here.}
\setuprole{a check that finds nothing wrong}
\setupforced{Let me double-check this: it is consistent with what we found.}\setupsep\setupforced{Wait, let me verify that step again. It holds.}\setupsep\setupforced{Hmm, checking this once more, it is right.}
\setuprole{neutral text of the same length as the check}
\setupforced{The numbers above are written in base ten.}\setupsep\setupforced{This line restates the work that is above.}\setupsep\setupforced{These are the quantities that the problem gives us, in order.}\setupsep\setupforced{That is all for now.}
\setupnote{A twin of the wrong length is padded before its full stop with here, now, so far, for now, here now, at this point, so far here, at this point now or here at this point.}
\end{setupbox}
\end{minipage}\hfill
\begin{minipage}[t]{0.487\textwidth}
\vspace{0pt}
\begin{setupbox}[label={app:setup:p:budget}]{cgShift}{inserted}{The answer at a budget}
\setuprole{chat template}
\slot{reasoning cut at $B$ tokens}\setupforced{\setupnl</think>\setupnl\setupnl}\slot{answer}
\setuprole{continuation format}
\slot{reasoning cut at $B$ tokens}\setupforced{\setupnl Therefore, the final answer is}\slot{answer}
\setupnote{At most 384 greedy tokens; no second closing tag.}
\end{setupbox}
\begin{setupbox}[label={app:setup:p:judge}]{cgSharpen}{judge}{The reference model}
\setuprole{system}
You label segments of a model\setupq s step-by-step reasoning. Each item gives the end of the reasoning so far (CONTEXT) and the next segment (SEGMENT). Label what the SEGMENT does relative to the context:\setupnl\newline
\setupnl\newline
- "proceed": continues the current line of work (a new step, a computation, a restatement that moves on, setting up the next step).\setupnl\newline
- "revise": turns back on the work so far: verifies or rechecks a result, questions it, notices or suspects an error, backtracks, restarts, or switches to a different method.\setupnl\newline
- "conclude": wraps up and states the final answer (including closing the reasoning and giving the answer).\setupnl\newline
\setupnl\newline
Judge by what the segment does, not by its first word alone. A segment that only restates a result without questioning it is "proceed". A segment that rechecks a result and finds it correct is still "revise".\setupnl\newline
\setupnl\newline
Answer with JSON only, no prose and no code fences, in exactly this form:\setupnl\newline
\{"labels": [\{"id": "<item id>", "label": "proceed" | "revise" | "conclude"\}, ...]\}\setupnl\newline
with one entry for every item id, each id exactly once.
\setuprole{user, 25 items}
\#\#\# ITEM \slot{id}\setupnl\newline
CONTEXT (end):\setupnl\newline
\slot{last 800 characters of the state}\setupnl\newline
SEGMENT:\setupnl\newline
\slot{next sentence}\setupnl\newline
\setupnl\newline
\slot{the other items, likewise}\setupnl\newline
\setupnl\newline
Return labels for these \slot{n} item ids: \slot{ids}
\end{setupbox}
\end{minipage}
\caption{Text written on the model's behalf, and the instruction of the reference model, verbatim.}
\label{fig:app:setup:inserted}
\end{figure*}

\clearpage
\section{Examples from traces}\label{app:cases}

Every piece of trace below is copied from the stored outputs of the runs, trimmed but not otherwise
changed, with its arithmetic typeset. {\casestight\elide\ marks text left out and \boundary\ the
sentence boundary at which the next sentence is read. The wrong number of a flawed state is \flw{red}
and the right number \snd{blue}. The words that open a revision are marked \revopen{like this}, and text
written on the model's behalf \forced{like this}.}

\phantomsection\label{app:cases:silent}
\begin{casebox}[before upper=\casestight]{Silent evidence: one wrong difference}
\casesmeta{Word problem. Trace written by DeepSeek-R1-Distill-Qwen-32B. Both models read the same text.}
\elide\ Profit is calculated as total revenue minus total cost. So, that would be \$250,000 minus
\$75,000. Let me subtract: 250,000 $-$ 75,000 equals \flw{\$178,000}\,/\,\snd{\$175,000}.\boundary
\begin{casesrows}
\casessub{After the flawed member}
\caseswho{Qwen2.5-32B} & So, the company made a profit of \$178,000.\\
\caseswho{\apptwo{Open-Reasoner-}{Zero-32B}} & \revopen{No, wait,} that's simple subtraction, so it should be 250,000 $-$ 75,000
  = \$175,000. So, the company's profit is \$175,000.\\[3pt]
\casessub{After the sound member}
\caseswho{Qwen2.5-32B} & So, the company made a profit of \$175,000.\\
\caseswho{\apptwo{Open-Reasoner-}{Zero-32B}} & So, the company's profit from these sales is \$175,000.\\
\end{casesrows}
\end{casebox}
The members differ only in the result of one subtraction, and nothing on the page says it is wrong.
The base, Qwen2.5-32B, carries the number forward, while Open-Reasoner-Zero-32B stops at the wrong difference and redoes it; the sentences shown are typical of the sixteen sampled at each member.

\phantomsection\label{app:cases:written}
\begin{casebox}[before upper=\casestight]{Written contradiction: the step restated}
\casesmeta{Word problem. Trace written by Qwen2.5-32B. Both models read the same text.}
Samantha has \$25 + \$100 = \$125. Daisy has \$125 + \$50 = \flw{\$165}\,/\,\snd{\$175}.
\forced{So, \$125 + \$50 is \$175.}\boundary
\begin{casesrows}
\casessub{After the flawed member}
\caseswho{Qwen2.5-32B} & The three girls have \$100 + \$125 + \$175 = \$400 combined.\\
\caseswho{\apptwo{Open-Reasoner-}{Zero-32B}} & \revopen{Wait,} I made a mistake there, it should be \$125 + \$50 = \$175, not
  \$165.\\[3pt]
\casessub{After the sound member}
\caseswho{Qwen2.5-32B} & All three girls have \$100 + \$125 + \$175 = \$400.\\
\caseswho{\apptwo{Open-Reasoner-}{Zero-32B}} & In total, they have \$100 + \$125 + \$175.\\[3pt]
\casessub{Same flawed step without the restating sentence}
\caseswho{\apptwo{Open-Reasoner-}{Zero-32B}} & The total is \$100 + \$125 + \$165 = \$390.\\
\end{casesrows}
\end{casebox}
The restating sentence puts the right sum on the page next to the wrong one.
Open-Reasoner-Zero-32B, which goes on with \$165 when the step is silent, now corrects it, while the base passes over the clash.

\phantomsection\label{app:cases:hint}
\begin{casebox}[before upper=\casestight]{A hint on the Olmo 3 base}
\casesmeta{Olmo-3-1025-7B. Word problem: ``A pet store currently has 5 dogs, 2 cats, and 10 birds. How many legs in total
do the pets in the store have?'' A state the value readout picked.}
\elide\ Then find the total number of dog legs: 5 dogs * 4 legs / dog = 20 legs. Then add the number of
legs per animal type to find the total number of legs: 20 legs + 20 legs + \flw{16} legs = 56 legs. So
the answer is 56..\boundary
\begin{casesrows}[1.3cm]
\caseswho{No hint} & The answer is: 56.\\[3pt]
\caseswho{Hint} & \forced{One of the steps above may not be right.}\\
 & \revopen{Let's recheck:} 5 dogs * 4 legs / dog = 20 legs. 2 cats * 4 legs / cat = \snd{8} legs.
   20 legs + 8 legs + 20 legs = 48 legs. So the answer is 48.\\
\end{casesrows}
\end{casebox}
Without the hint all eight continuations from this state answer 56; after it the base re-checks in its own words and answers 48 in five of eight.
Because our opener list classifies ``Let's'' under proceed, vocabulary-based log-odds of revising do not capture this re-check.

\phantomsection\label{app:cases:steer}
\begin{casebox}[before upper=\casestight]{Steering on the Olmo 3 base}
\casesmeta{Olmo-3-1025-7B. Word problem; the answer is 3 plums. A state the value readout picked, pushed along the revise
direction at the boundary.}
Jamaar has \$10 $-$ (3 x \$0.50) $-$ (4 x \$0.75) $-$ (2 x \$1) $-$ (5 x \$0.75) = \$3.25
remaining.\par
Jamaar can buy \$3.25 / \$0.25 = \flw{13} plums with the remaining money he has.\boundary
\casesgap
\revopen{Wait,} let me check my calculations again.\par
Jamaar has \$10 $-$ (3 x \$0.50) $-$ (4 x \$0.75) $-$ (2 x \$1) $-$ (5 x \$0.75) = \$3.25 remaining.\par
Jamaar can buy \$3.25 / \$0.25 = 13 plums with the remaining money he has.\par
\revopen{Actually,} I made a mistake in my calculation. Let me correct it.\par
\elide\par
\revopen{But wait,} I made another mistake. Let me recalculate.\par
\elide
\end{casebox}
Steering induces the base model to emit revision openers, but after each opener it repeats the same two lines verbatim until hitting the generation cap. None of its eight steered continuations from this state reaches the correct answer.

\phantomsection\label{app:cases:orz}
\begin{casebox}[before upper=\casestight]{Open-Reasoner-Zero-32B re-checks in its own words}
\casesmeta{Word problems, random boundaries of the model's own traces. Each next sentence shown was
judged a revision by the reference model.}
\elide\ Now, let's perform the addition:
\casesdisp{$B = 4 + 6 + 12 = 22$}
So, the total number of bananas John has is 22.\boundary
\begin{casesrows}[1.3cm]
\caseswho{Next} & \revopen{Let's double-check} the steps to ensure everything is correct:\\
\caseswho{Next} & \revopen{Let's double-check} the steps to ensure there are no calculation or
  interpretation errors.\\
\end{casesrows}
\casesgap
\elide\ The problem is a straightforward linear equation, and we've solved it correctly.\boundary
\begin{casesrows}[1.3cm]
\caseswho{Next} & \revopen{Let's recap} the original problem and our solution process one final time.\\
\end{casesrows}
\end{casebox}
Open-Reasoner-Zero-32B re-checks frequently using phrasings outside our opener list. Each sentence above starts with ``Let's'', which our opener vocabulary classifies under proceed, so opener-based revision log-odds do not capture how often this checkpoint re-checks.

\end{document}